\documentclass{article}
\usepackage{microtype}
\usepackage{graphicx}
\usepackage{booktabs}
\usepackage[hyperfootnotes=false]{hyperref}

\usepackage[preprint]{icml2026}
\usepackage[T1]{fontenc}
\usepackage[utf8]{inputenc}
\usepackage{amsmath,amssymb,mathtools,bm,amsthm}
\usepackage{tabularx,array,multirow,colortbl,xcolor}
\newcommand{\rev}[1]{{#1}}
\newcommand{\new}[1]{{#1}}%
\newcommand{\edit}[1]{#1}%
\usepackage{tikz,pgfplots}
\usepackage{capt-of}
\pgfplotsset{compat=1.18}
\usepgfplotslibrary{groupplots}
\usetikzlibrary{arrows.meta,positioning,calc}
\usepackage{algorithm,algorithmic}

\usepackage{float,placeins,wrapfig,enumitem}
\usepackage[capitalize,noabbrev]{cleveref}
\usepackage{thm-restate}
\usepackage{titletoc}
\DeclareRobustCommand{\proofref}[1]{ \textup{See Appendix~\ref{#1} for the proof.}}
\DeclareRobustCommand{\proofrefmore}[2]{ \textup{See Appendix~\ref{#1} for the proof and #2.}}
\newtheorem{theorem}{Theorem}
\newtheorem{proposition}{Proposition}

\theoremstyle{definition}
\newtheorem{definition}{Definition}
\newcommand{\C}{\mathcal C}

\newcommand{\E}{\mathbb E}
\newcommand{\Prob}{\mathbb P}
\newcommand{\KL}{\operatorname{KL}}

\newcommand{\ind}{\mathbf 1}
\newcommand{\mask}{\texttt{[M]}}

\newcommand{\pmv}[2]{\ensuremath{#1\!\pm\!#2}}
\definecolor{oursbg}{RGB}{229,239,250}
\newcommand{\ours}{\rowcolor{oursbg}}
\newcommand{\ctrl}[1]{\textcolor{black!48}{#1}}
\newcommand{\best}[1]{{\boldmath\textbf{#1}}}
\newcommand{\second}[1]{\underline{#1}}
\newcolumntype{Y}{>{\raggedright\arraybackslash}X}
\definecolor{oursblue}{HTML}{176B87}
\definecolor{maskred}{HTML}{BC4749}
\definecolor{pathgreen}{HTML}{588157}
\definecolor{pathpurple}{HTML}{7B5EA7}
\pgfplotsset{every axis/.append style={font=\small,tick label style={font=\scriptsize},label style={font=\small},grid=major,grid style={gray!18},mark size=1.7pt}}
\icmltitlerunning{Generalized Edit Flows Beyond Single-Token Edits}
\begin{document}
\twocolumn[
\icmltitle{Generalized Edit Flows Beyond Single-Token Edits}
\begin{icmlauthorlist}
\icmlauthor{Zhiqi Li}{gt}
\icmlauthor{Yuchen Zhu}{gt}
\icmlauthor{Fred Zhangzhi Peng}{duke}
\icmlauthor{Duowen Chen}{gt}
\icmlauthor{Molei Tao}{gt}
\icmlauthor{Bo Zhu}{gt}
\end{icmlauthorlist}
\icmlaffiliation{gt}{Georgia Institute of Technology}
\icmlaffiliation{duke}{Duke University}
\icmlcorrespondingauthor{Zhiqi Li}{zli3167@gatech.edu}
\vskip 0.3in
]
\printAffiliationsAndNotice{}
\raggedbottom
\begin{abstract}
Masked diffusion and Edit Flows operate on token sequences with single-token edits. Yet many natural units of generation, from matched parentheses to the children of a tree node, span multiple tokens. Splitting these units into separate edits complicates constraint preservation and discards their dependencies under independent parallel sampling. We introduce Generalized Edit Flows, a framework for discrete generative flows over arbitrary objects and operations. We derive closed-form conditional transition rates from shortest-path distances in the operation graph and establish exact conditional sampling at arbitrary step sizes whenever an alignment exists. Our framework recovers masked diffusion and Edit Flows as special cases. By operating directly on structured objects without serialization, edits can preserve structural constraints throughout generation. A single edit can also write multiple dependent tokens jointly, and we show that grouping decisions into a single edit reduces the minimum KL divergence to a factorized distribution over edits by exactly their total correlation. On MNIST quadtrees with four network calls, editing individual quadrants directly on the tree improves validity from $0.06\%$ to $32.1\%$, and jointly expanding all four quadrants further raises it to $65.9\%$. On QM9 with eight network calls, adding matched parentheses, ring closures and molecular fragments to Edit Flows improves SMILES validity from $57.9\%$ to $78.5\%$ under the same backbone and training budget.
\end{abstract}

\begin{figure}[t]
\centering
\resizebox{\columnwidth}{!}{\input{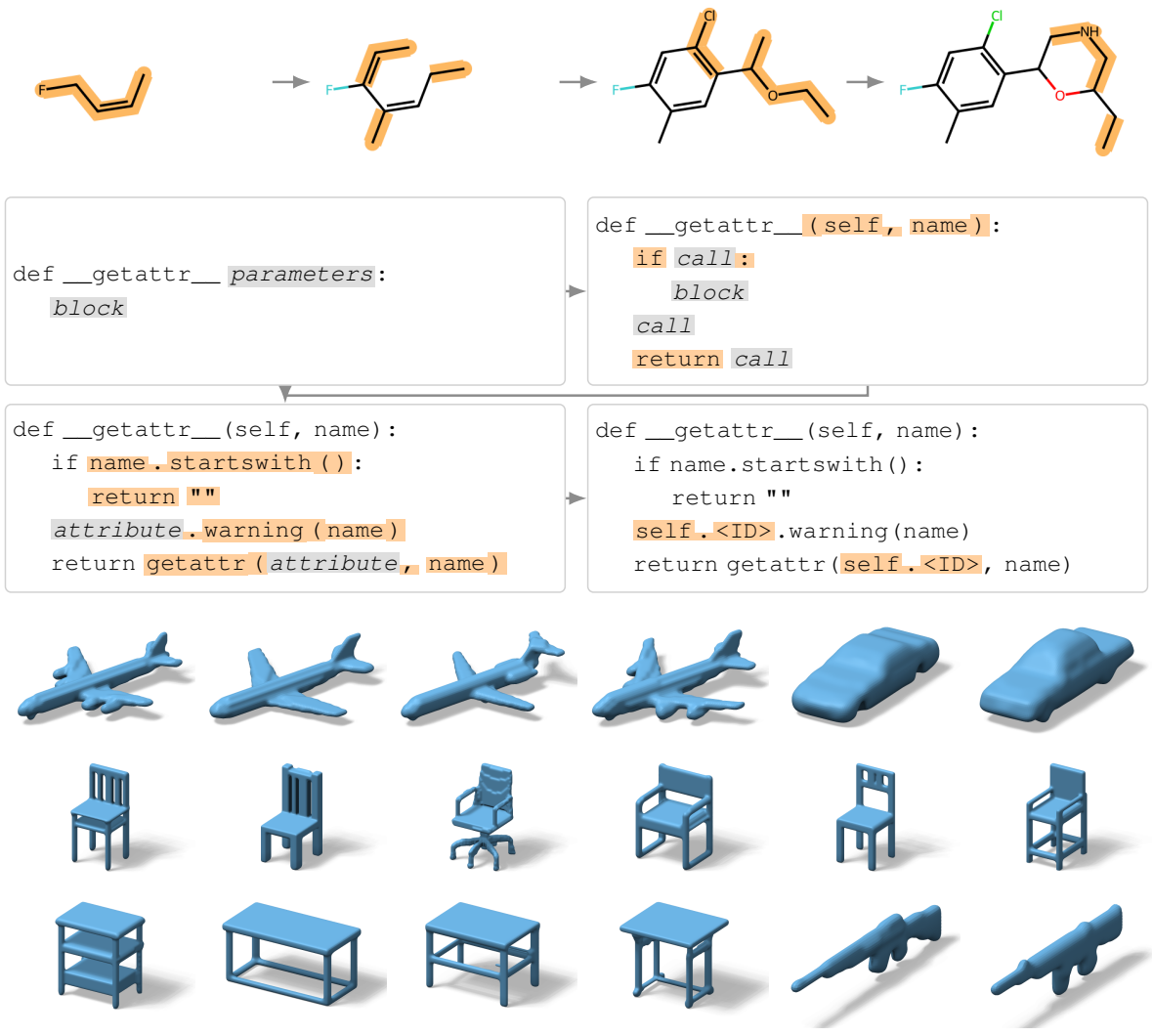}}
\caption{\textbf{Generalized Edit Flows edit the object itself.} Top: a molecule grows by edits of its graph, and every state is a valid molecule. Middle: a Python function grows by grammar productions (grey: nonterminals not yet rewritten). Orange marks what was written since the previous panel. Bottom: ShapeNet shapes at $64^3$, generated by expanding octree cells into eight children.}
\end{figure}
\section{Introduction}
\label{sec:intro}
\edit{Discrete diffusion and flow matching models, and their variable-length extension Edit Flows,} use token sequences as states and individual tokens as the units of editing. Masked diffusion and discrete flow matching with a masked source fill one masked position per edit \edit{\citep{austin2021d3pm,lou2024sedd,sahoo2024mdlm,shi2024md4,ou2025radd,gat2024dfm}}, and Edit Flows \citep{havasi2025editflows} further allow token insertions, deletions and substitutions, so that the length of the sequence can change during generation.

\begin{figure*}[t]
\centering
\resizebox{\textwidth}{!}{\begin{tikzpicture}[x=1cm,y=1cm,font=\sffamily\scriptsize,>={Latex[length=1.5mm]},
  cell/.style={draw=black!60,line width=.35pt,minimum width=.36cm,minimum height=.36cm,inner sep=0pt,font=\ttfamily\scriptsize},
  bad/.style={cell,draw=maskred,fill=maskred!14,text=maskred!85!black},
  good/.style={cell,draw=oursblue,fill=white},
  done/.style={cell,draw=oursblue,fill=oursblue!22},
  ttl/.style={font=\sffamily\footnotesize\bfseries,anchor=center},
  note/.style={font=\sffamily\fontsize{6}{7}\selectfont,text=black!60,align=center},
  lab/.style={font=\sffamily\fontsize{6}{7}\selectfont,text=oursblue,align=center},
  flow/.style={->,line width=.5pt,black!70}]
\newcommand{\cells}[4]{\foreach \st/\tk [count=\k from 0] in {#4}{\node[\st] (#1\k) at ($(#2,#3)+(\k*.36,0)$) {\tk};}}

\node[ttl] at (2.775,3.55) {(a) One token per edit};
\fill[black!4,rounded corners=6pt] (0,.42) rectangle (5.55,3.22);
\node[note,anchor=west,text=black!75] at (.1,3.0) {a ring closure, written by two edits};
\cells{ra}{.3}{2.55}{good/C,good/C}
\cells{rb}{1.5}{2.55}{good/C,bad/1,good/C,good/C}
\cells{rc}{3.42}{2.55}{good/C,good/1,good/C,good/C,good/C,good/1}
\draw[flow] (ra1.east)--(rb0.west); \draw[flow] (rb3.east)--(rc0.west);
\node[note,text=maskred] at (2.04,2.17) {ring not closed};
\node[note,anchor=west,text=black!75] at (.1,1.6) {a branch, written by two edits};
\cells{pa}{.3}{1.15}{good/C,good/C,good/C}
\cells{pb}{1.86}{1.15}{good/C,bad/(,good/C,good/C}
\cells{pc}{3.78}{1.15}{good/C,good/(,good/C,good/),good/C}
\draw[flow] (pa2.east)--(pb0.west); \draw[flow] (pb3.east)--(pc0.west);
\node[note,text=maskred] at (2.4,.77) {parenthesis not closed};
\node[note,text=black!75] at (2.775,.16) {between the two edits the string is not a molecule};

\node[ttl] at (8.675,3.55) {(b) One unit per edit};
\begin{scope}[shift={(5.9,0)}]
\fill[oursblue!7,rounded corners=6pt] (0,.42) rectangle (5.55,3.22);
\cells{qa}{.3}{2.72}{good/C,good/C,good/C}
\cells{qb}{2.62}{2.72}{good/C,done/(,good/C,done/),good/C}
\draw[flow,oursblue] (qa2.east)--node[lab,above=1.5pt]{matched pair}(qb0.west);
\cells{fa}{.3}{1.82}{good/C,good/C}
\cells{fb}{2.26}{1.82}{good/C,good/C,done/C,done/(,done/=,done/O,done/),done/O}
\draw[flow,oursblue] (fa1.east)--node[lab,above=1.5pt]{fragment}(fb0.west);
\cells{ga}{.3}{.92}{good/N}
\cells{gb}{2.26}{.92}{done/(,done/0,done/N,done/1,done/N,done/)}
\draw[flow,oursblue] (ga0.east)--node[lab,above=1.5pt]{production}(gb0.west);
\begin{scope}[shift={(4.6,.6)},scale=1.25]
\fill[white] (0,.26) rectangle (.26,.52); \fill[oursblue!22] (.26,.26) rectangle (.52,.52);
\fill[black!75] (0,0) rectangle (.26,.26); \fill[oursblue!22] (.26,0) rectangle (.52,.26);
\draw[oursblue,line width=.35pt] (0,0) rectangle (.52,.52) (0,.26)--(.52,.26) (.26,0)--(.26,.52);
\node[font=\ttfamily\fontsize{5}{6}\selectfont,text=oursblue] at (.39,.39) {N}; \node[font=\ttfamily\fontsize{5}{6}\selectfont,text=oursblue] at (.39,.13) {N};
\end{scope}
\node[note,text=black!75] at (2.775,.16) {tokens that depend on each other are written together};
\end{scope}

\node[ttl] at (14.575,3.55) {(c) More valid at every number of calls};
\begin{axis}[at={(12.72cm,.78cm)},anchor=south west,scale only axis,width=4.35cm,height=2.3cm,
  font=\sffamily\fontsize{6}{7}\selectfont,tick label style={font=\sffamily\fontsize{6}{7}\selectfont},label style={font=\sffamily\fontsize{6}{7}\selectfont},
  xmode=log,log basis x=10,xmin=3.2,xmax=650,ymin=-4,ymax=108,
  xtick={4,8,16,32,100,500},xticklabels={4,8,16,32,100,500},ytick={0,25,50,75,100},
  xlabel={network calls},ylabel={valid outputs (\%)},xlabel style={yshift=3pt},ylabel style={yshift=-4pt},
  grid=major,grid style={gray!18},mark size=1.1pt,line width=.6pt,axis line style={black!50},tick style={black!50},clip=false]
\addplot[oursblue,mark=*] coordinates {(4,65.9)(8,74.9)(16,90.6)(32,96.1)(100,99.0)(500,99.85)};
\addplot[maskred,mark=*] coordinates {(4,.06)(8,.15)(16,4.5)(32,16.2)(100,42.1)(500,71.6)};
\addplot[oursblue,dashed,mark=square*,mark options={solid}] coordinates {(14.8,92.8)(21.6,92.5)(31.1,94.5)(45.5,93.8)(63.7,93.8)};%
\addplot[maskred,dashed,mark=square*,mark options={solid}] coordinates {(7,22.6)(15,40.6)(31,54.5)(63,57.8)(127,67.8)(255,69.3)};%
\node[font=\sffamily\fontsize{5.5}{6.5}\selectfont,text=oursblue,anchor=south west] at (axis cs:140,81) {ours};
\node[font=\sffamily\fontsize{5.5}{6.5}\selectfont,text=maskred,anchor=west] at (axis cs:3.6,52) {Edit Flows};
\draw[black!55,line width=.6pt] (axis cs:105,17)--(axis cs:165,17); \node[font=\sffamily\fontsize{5.5}{6.5}\selectfont,text=black!65,anchor=west] at (axis cs:172,17) {quadtrees};
\draw[black!55,line width=.6pt,dashed] (axis cs:105,6)--(axis cs:165,6); \node[font=\sffamily\fontsize{5.5}{6.5}\selectfont,text=black!65,anchor=west] at (axis cs:172,6) {Python};
\end{axis}
\end{tikzpicture}}
\caption{\textbf{Edits that preserve structural constraints and write dependent tokens together.} (a) Masked diffusion and Edit Flows write one token per edit. The two halves of a unit are written by separate edits, and the state between them (red) is not a valid object. (b) In Generalized Edit Flows, one edit writes a matched pair, a fragment or the right-hand side of a grammar production, here the four quadrants of a quadtree cell. (c) With grammar productions, quadtree validity at eight calls (solid) and the Python compile rate at about $15$ calls (dashed) exceed those of single-token insertions with $500$ and $255$ calls.}
\label{fig:paths}
\end{figure*}
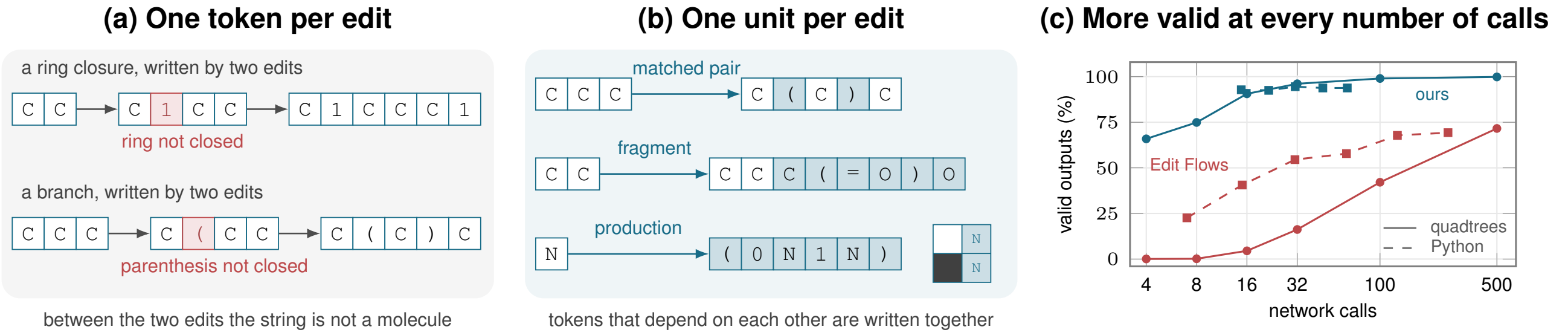

However, the natural units of many structured objects span multiple tokens, such as a pair of matched parentheses in a molecular string \citep{weininger1988smiles} or the four children of a quadtree cell\edit{, which recursively divides an image into four quadrants \citep{samet1984quadtree}}. Decomposing such a unit into individual token edits creates two problems. First, structural constraints become difficult to enforce. For example, the four children of a quadtree cell cannot all be leaves of the same color. Because Edit Flows insert the cell delimiters and the contents of each quadrant separately (\cref{fig:paths}a), satisfying this constraint requires coordination across multiple edits. Second, independent parallel sampling discards the dependencies among tokens \citep{benhamu2025eb,lavenant2025,parallelbench2025}. Even when every conditional marginal is predicted exactly, edits sampled independently in one network call do not follow their joint distribution.

These two problems point to two modeling choices in discrete generation: the state representation and the granularity of edits. Ideally, both reflect the structure of the data, so that an edit acts directly on a tree or a graph \citep{vignac2023digress,kapur2025tree} and writes a whole unit at once. However, existing conditional rates are derived for token positions \citep{campbell2024dfm,gat2024dfm} or string alignments \citep{havasi2025editflows}, and they do not extend to other kinds of objects or operations.

We therefore introduce \emph{Generalized Edit Flows}, a framework for discrete generative flows over arbitrary objects and operations. We represent the state space as a graph whose vertices are the objects and whose edges are the allowed operations. This representation yields the conditional transition rates in closed form from the shortest-path distance to the target (\cref{thm:shortest}). When the source and the target admit an alignment (\cref{def:system}), assigning independent activation times to the commuting edits of the alignment yields exact conditional sampling at any step size (\cref{thm:joint}). Our framework recovers masked diffusion and Edit Flows as special cases (\cref{sec:ops}).

By operating directly on structured objects, without serializing them into token sequences, edits can preserve \edit{throughout generation any structural constraint following from the operations, such as grammar derivability, molecular valences, and the connectivity and acyclicity of spanning trees (\cref{sec:opstruct})}. \edit{The other benefit comes from} the granularity of edits: a single edit can write multiple dependent tokens jointly. We quantify the effect of this grouping on the error of independent prediction. For a fixed joint distribution of the decisions in one step, grouping previously separate decisions into one edit reduces the minimum KL divergence to a factorized distribution over edits by exactly the total correlation among the grouped decisions (\cref{prop:grouping}).

\edit{On MNIST \citep{lecun1998mnist} quadtrees, controlled experiments isolate these two benefits: at four network calls, moving from token edits on the string to edits of individual quadrants on the tree, and then writing all four quadrants in one edit, each raise validity by more than $30$ percentage points (\cref{tab:grammar}, \cref{fig:paths}b).} \edit{The same grammar productions generate ShapeNet \citep{chang2015shapenet} shapes as octrees at resolution $64^3$ (\cref{fig:octree}) and Python functions as syntax trees. On Python, $92.8\%$ of the functions generated in about $15$ network calls compile, compared with $69.3\%$ for Edit Flows with $255$ calls (\cref{fig:paths}c). With an explicit alignment, our flow solves $48.9\%$ of hard Sudoku puzzles in one network call, compared with $14.4\%$ for the best published few-step model (\cref{sec:objects}).} Dependent tokens can also be grouped while the original string representation is retained: on QM9 \citep{ramakrishnan2014qm9} molecules, multi-token insertions improve the validity of Edit Flows at the same number of network calls, and controlled experiments confirm that the gain follows the dependence captured within each edit (\cref{sec:strings,sec:single}). Our contributions are as follows.
\begin{enumerate}[leftmargin=*,itemsep=0pt,topsep=2pt]
\item We introduce Generalized Edit Flows and derive closed-form conditional rates for flows over arbitrary objects and operations. When an alignment exists, we obtain exact conditional sampling at any step size.
\item We construct constraint-preserving edits and prove that grouping decisions into one edit reduces the minimum KL divergence to a factorized distribution over edits by exactly their total correlation.
\item We ablate the two design choices in controlled experiments and apply the framework to \edit{the generation of three-dimensional shapes as occupancy octrees, Python functions and molecules, and to reaction prediction and Sudoku}.
\end{enumerate}

\section{Flows over a Declared Operation Set}
\label{sec:theory}

\label{sec:background}
Discrete flow matching (DFM) generates samples from a target distribution $p_1$ by evolving a source distribution $p_0$ under a continuous-time Markov jump process. Given a coupling $\pi$ of $p_0$ and $p_1$, DFM constructs a conditional process between each pair $(x_0,x_1)\sim\pi$ with rates $u_t(x'\mid x;x_1)$. The model learns these rates averaged over the posterior of the target given the current state \citep{campbell2024dfm,gat2024dfm}:
\begin{equation}
\bar u_t(x'\mid x)=\E[u_t(x'\mid x;X_1)\mid X_t=x].
\label{eq:marginalrate}
\end{equation}
The Markov process with rates $\bar u_t$ has the same marginal distribution at each time as the mixture of the conditional processes \citep{holderrieth2025gm} and therefore ends at $p_1$.

Edit Flows \citep{havasi2025editflows} constructs the conditional process on an augmented space of string alignments. Marginalizing the alignment gives rates for inserting, deleting and substituting individual tokens, which the sampler uses to first order (\cref{app:editflows}). We seek a conditional process for a specified collection of operations on discrete objects.

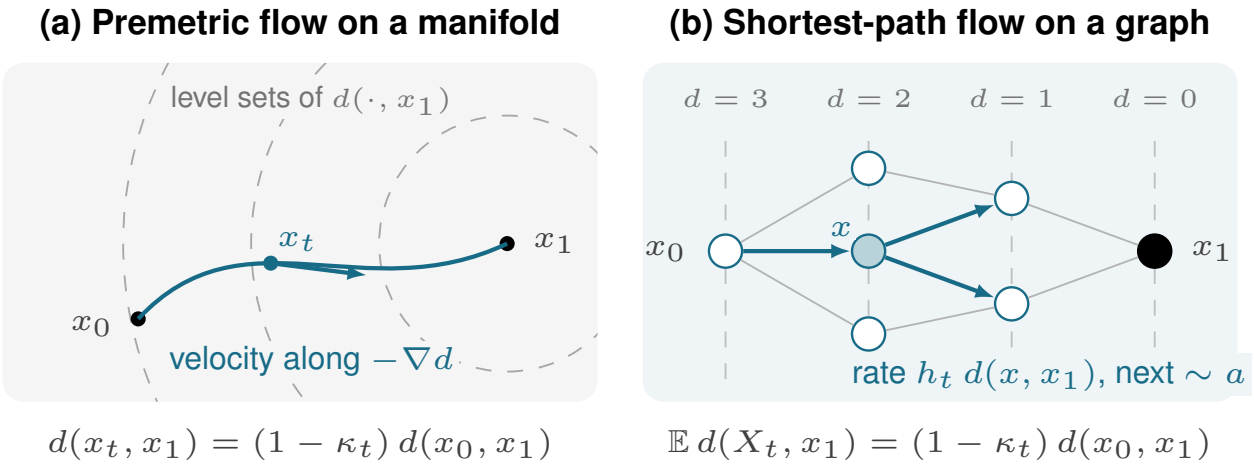
\begin{figure}[t]
\centering
\resizebox{\columnwidth}{!}{\begin{tikzpicture}[x=1cm,y=1cm,font=\sffamily\fontsize{6}{7}\selectfont,>={Latex[length=1.3mm]},
  ttl/.style={font=\sffamily\fontsize{6.5}{7.5}\selectfont\bfseries,anchor=center},
  note/.style={font=\sffamily\fontsize{6}{7}\selectfont,text=black!75,align=center},
  lvl/.style={font=\sffamily\fontsize{5.5}{6.5}\selectfont,text=black!55},
  vx/.style={circle,draw=oursblue,fill=white,line width=.45pt,minimum size=.22cm,inner sep=0pt},
  ed/.style={black!30,line width=.35pt}]
\useasboundingbox (0,0) rectangle (8.2,3.1);
\node[ttl] at (1.975,2.95) {(a) Premetric flow on a manifold};
\fill[black!4,rounded corners=4pt] (0,.45) rectangle (3.95,2.7);
\begin{scope}
\clip[rounded corners=4pt] (0,.45) rectangle (3.95,2.7);
\foreach \r in {.85,1.7,2.55}{\draw[black!35,line width=.35pt,dashed] (3.35,1.5) circle (\r);}
\end{scope}
\fill[black] (3.35,1.5) circle (.05); \node[note,anchor=west] at (3.4,1.5) {$x_1$};
\fill[black] (.9,1.0) circle (.05); \node[note,anchor=east] at (.86,.95) {$x_0$};
\draw[oursblue,line width=.8pt] (.9,1.0) .. controls (1.6,1.75) and (2.4,1.05) .. (3.35,1.5);
\fill[oursblue] (1.78,1.37) circle (.05);
\node[note,text=oursblue,anchor=south west,fill=black!4,inner sep=.6pt] at (1.8,1.42) {$x_t$};
\draw[->,oursblue,line width=.8pt] (1.78,1.37) -- (2.42,1.29);
\node[note,text=oursblue,fill=black!4,inner sep=1pt] at (2.05,.72) {velocity along $-\nabla d$};
\node[lvl,fill=black!4,inner sep=.6pt] at (2.05,2.45) {level sets of $d(\cdot,x_1)$};
\node[note] at (1.975,.17) {$d(x_t,x_1)=(1-\kappa_t)\,d(x_0,x_1)$};
\begin{scope}[shift={(4.25,0)}]
\node[ttl] at (1.975,2.95) {(b) Shortest-path flow on a graph};
\fill[oursblue!7,rounded corners=4pt] (0,.45) rectangle (3.95,2.7);
\foreach \x/\l in {.55/3,1.5/2,2.45/1,3.4/0}{\draw[black!25,line width=.35pt,dashed] (\x,.6)--(\x,2.28); \node[lvl] at (\x,2.47) {$d=\l$};}
\node[vx] (a1) at (.55,1.45) {};
\node[vx] (b1) at (1.5,2.0) {}; \node[vx,fill=oursblue!30] (b2) at (1.5,1.45) {}; \node[vx] (b3) at (1.5,.9) {};
\node[vx] (c1) at (2.45,1.8) {}; \node[vx] (c2) at (2.45,1.1) {};
\node[vx,fill=black,draw=black] (t) at (3.4,1.45) {};
\draw[ed] (a1)--(b1) (a1)--(b3) (b1)--(c1) (b3)--(c2) (c1)--(t) (c2)--(t);
\draw[->,oursblue,line width=.8pt] (a1)--(b2);
\draw[->,oursblue,line width=.8pt] (b2)--(c1); \draw[->,oursblue,line width=.8pt] (b2)--(c2);
\node[note,anchor=east] at (.42,1.45) {$x_0$}; \node[note,anchor=west] at (3.52,1.45) {$x_1$};
\node[note,text=oursblue,anchor=south east,fill=oursblue!7,inner sep=.6pt] at (1.42,1.52) {$x$};
\node[note,text=oursblue,fill=oursblue!7,inner sep=1pt] at (2.7,.63) {rate $h_t\,d(x,x_1)$, next $\sim a$};
\node[note] at (1.975,.17) {$\mathbb E\,d(X_t,x_1)=(1-\kappa_t)\,d(x_0,x_1)$};
\end{scope}
\end{tikzpicture}}
\caption{\textbf{From Riemannian flow matching to operation graphs.} (a) On a manifold, the flow of \citet{chen2024rfm} moves toward the target such that the distance decays as $d(x_t,x_1)=(1-\kappa_t)\,d(x_0,x_1)$. (b) On an operation graph, the level sets are the states at equal distance from the target. The process jumps one level at rate $h_t\,d(x,x_1)$ and picks a closer neighbor with distribution $a$, so the distance decays in the same way in expectation.}
\label{fig:premetric}
\end{figure}

\subsection{Conditional flows on operation graphs}
\label{sec:ops}
Let $\C$ be a finite set of objects. Each allowed operation maps an object of $\C$ to another object of $\C$ and has an inverse, so the operations define an undirected graph on $\C$. We write $x\sim x'$ when a single operation transforms $x$ into a distinct object $x'$, and $d(x,y)$ for the minimum number of operations required to reach $y$ from $x$.

Given a pair $(x_0,x_1)\sim\pi$, we need a conditional process that starts at $x_0$ and reaches $x_1$ at time one. Discrete flow matching and Edit Flows obtain it from a probability path that factorizes over token positions or over the positions of an alignment, and such a factorization is generally unavailable on operation graphs. Riemannian flow matching \citep{chen2024rfm} instead prescribes how the distance to the target evolves, without requiring the conditional path in closed form (\cref{fig:premetric}a). Given a scheduler $\kappa_t$ that increases from $\kappa_0=0$ to $\kappa_1=1$, its conditional trajectories satisfy $d(x_t,x_1)=(1-\kappa_t)\,d(x_0,x_1)$, and its vector field has the least norm among those that achieve this decay.

We apply the same principle to operation graphs by prescribing this decay in expectation, $\E[d(X_t,x_1)\mid x_0,x_1]=(1-\kappa_t)\,d(x_0,x_1)$ (\cref{fig:premetric}b). The graph distance is nonnegative and vanishes only at the target, so this decay alone guarantees $X_1=x_1$. To obtain rates, we require it from every state: the expected distance from $x$ decreases at rate $h_t\,d(x,x_1)$, where $h_t=\kappa'_t/(1-\kappa_t)$. One operation changes the distance by at most one, so the total jump rate at $x$ is at least $h_t\,d(x,x_1)$, with equality exactly when every jump moves to a neighbor one step closer to the target. The least jump intensity therefore fixes the total rate and confines the process to shortest paths, while the distribution over the closer neighbors remains free.
\begin{theorem}[Shortest-path conditional flow]
\label{thm:shortest}\label{def:path}
Let $a(\cdot\mid x,x_1)$ be any distribution on the neighbors of $x$ one step closer to $x_1$. \new{Draw $(x_0,x_1)\sim\pi$ with $d=d(x_0,x_1)$, a shortest path $\Gamma_0=x_0$, $\Gamma_{k+1}\sim a(\cdot\mid\Gamma_k,x_1)$ for $k<d$, and independently jump times $\tau_1,\dots,\tau_d$ i.i.d.\ with the scheduler $\kappa$ as CDF. Set $J_t=|\{i:\tau_i\le t\}|$ and $X_t=\Gamma_{J_t}$.}
\par\noindent\textup{(a)} \emph{Rate.} Given the endpoints, $X_t$ is Markov with rate
\begin{equation}
 u_t(x'\mid x;x_1)=h_t\,d(x,x_1)\,a(x'\mid x,x_1)
\label{eq:shortestrate}
\end{equation}
and zero for all other $x'\neq x$.
\par\noindent\textup{(b)} \emph{Distance decay.} For every choice of $a$, \new{$J_t\sim\mathrm{Binomial}(d,\kappa_t)$} and hence $\E[d(X_t,x_1)\mid x_0,x_1]=(1-\kappa_t)d$.\proofref{app:shortest}
\end{theorem}
\new{The choice of $a$ determines the path distribution without affecting the expected distance decay.} These flows are exactly the processes on the operation graph that keep the prescribed decay from every state with the least jump intensity (\cref{app:shortest}). Token replacements give the Hamming graph and, with a uniform choice among closer neighbors, recover coordinate-wise DFM. Insertions, deletions and substitutions give the Levenshtein graph and edit rates that require no string alignment. The same construction applies to operations that change several parts of an object. \new{In a quadtree, expanding a mixed cell is one operation, and each admissible configuration of its four children is one transition.}

\begin{table*}[t]
\caption{\textbf{Operations used in Generalized Edit Flows.} The third column gives the invariant that an edit preserves (structured objects, blue) or the quantities that it predicts jointly (sequences, orange), and the fourth column gives the form of the flow, which uses either predicted rates (\cref{sec:ops}) or an explicit alignment (\cref{sec:joint}).}
\label{tab:opsets}
\centering\small\setlength{\tabcolsep}{5.5pt}\renewcommand{\arraystretch}{1.12}
\definecolor{seqbg}{RGB}{253,240,226}
\begin{tabularx}{\textwidth}{lXlll}
\toprule
State & Operation & Invariant or joint prediction & Form & Data \\
\midrule
\rowcolor{oursbg} Sudoku grid & exchange two digits within a row & each row stays a permutation & alignment & Sudoku \\
\rowcolor{oursbg} Molecular graph & add an atom, add or raise a bond & valence constraints & rate & QM9, MOSES, ZINC \\
\rowcolor{oursbg} Molecular graph & rewire two half-edge pairs, set an element & exact valences & alignment & QM9, MOSES, ZINC \\
\rowcolor{oursbg} Reactant mixture & rewire two half-edge pairs & atoms and valences conserved & alignment & USPTO-MIT \\
\rowcolor{oursbg} Spanning tree & exchange an edge for a target edge & connectivity and acyclicity & alignment & Tree \\
\rowcolor{oursbg} Quadtree & expand a mixed cell into four quadrants & admissible subdivision & rate & MNIST \\
\rowcolor{oursbg} Syntax tree & apply a grammar production & grammatical derivation & rate & Python \\
\rowcolor{oursbg} Octree & expand a cell into eight children & at least one nonempty child & rate & ShapeNet \\
\midrule
\rowcolor{seqbg} SMILES string & insert two matching parentheses & parenthesis balance & rate & QM9, ZINC, MOSES \\
\rowcolor{seqbg} SMILES string & insert both ends of a ring closure & paired ring digits & rate & QM9, ZINC, MOSES \\
\rowcolor{seqbg} SMILES string & insert a bond bigram or a fragment & a recurring token sequence & rate & QM9, ZINC \\
\rowcolor{seqbg} Masked sequence & fill two adjacent positions & the two tokens jointly & alignment & QM9 \\
\bottomrule
\end{tabularx}
\end{table*}

\paragraph{Learning and sampling.} Training requires no simulation of the model. We draw $(x_0,x_1)\sim\pi$, a time $t$ and a state $X_t=\Gamma_{J_t}$ on a shortest path, and train a network $u_\theta(z\mid x,t)$ that predicts one rate for each operation available at $x$ against the conditional rate~\eqref{eq:shortestrate}:
\begin{equation}
 \mathcal L_{\mathrm{op}}(\theta)=\E\Big[\textstyle\sum_{z}\big(u_\theta(z)-u_t(z)\log u_\theta(z)\big)\Big],
\label{eq:oplossmain}
\end{equation}
with $u_\theta(z)=u_\theta(z\mid X_t,t)$ and $u_t(z)=u_t(z\mid X_t;X_1)$. Its minimizer is the marginal rate~\eqref{eq:marginalrate} (\cref{prop:oplearn}, \cref{alg:optrain}). Sampling takes Euler steps: in a step of size $\delta$, each available operation is selected with probability $\delta\,u_\theta$ and the selected operations are applied (\cref{alg:opsample}).

\paragraph{The operation set is the design choice.} Nothing in \cref{thm:shortest} refers to tokens or coordinates. The same network, loss and sampler apply to any operation set, and changing the set changes the graph: its vertices are the objects that the process can visit, and its distance is the number of edits that a sample requires. The next two subsections describe what this choice provides. \Cref{sec:steperror} explains why operations that preserve a constraint or write several dependent tokens improve generation, and \cref{sec:joint} gives the structure under which many edits are applied exactly in one step.

\begin{figure*}[t]
\centering
\begin{tikzpicture}
\node[inner sep=0pt,anchor=south west] (im) at (0,0) {\includegraphics[width=.972\textwidth,trim={42bp 0 0 0},clip]{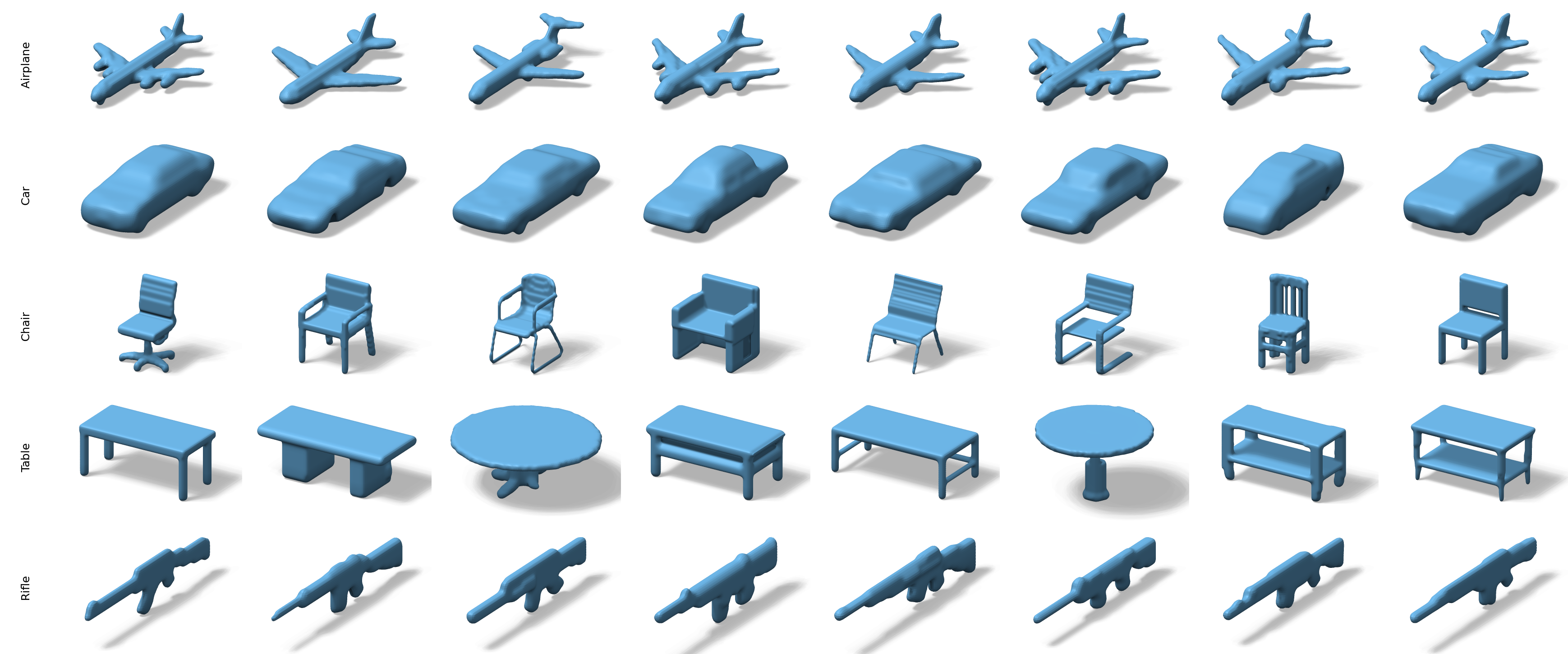}};
\foreach \nm [count=\k from 0] in {Airplane,Car,Chair,Table,Rifle}{\node[rotate=90,font=\sffamily\scriptsize] at ($(im.north west)!{(\k+.5)/5}!(im.south west)+(-.2,0)$) {\nm};}
\end{tikzpicture}
\caption{\textbf{One edit writes the eight children of an octree cell.} Shapes of five ShapeNet categories generated at $64^3$ with $512$ network calls and nucleus sampling ($p=0.9$), from one unconditional model per category. We show eight shapes per category.}
\label{fig:octree}
\end{figure*}

\subsection{Constraint preservation and multi-token edits}
\label{sec:steperror}
\paragraph{Constraint preservation.} Let $\mathcal V\subseteq\C$ be the set of valid objects. If every operation maps $\mathcal V$ to itself, every state of the conditional process and of the sampler that starts in $\mathcal V$ is valid, because the sampler applies only available operations. Structural constraints then hold by construction and require no correction. For example, exchanging two digits within a row keeps each row of a Sudoku grid a permutation, and expanding a nonterminal by a grammar production keeps a derivation tree grammatical at every step (\cref{tab:opsets}).

\paragraph{Multi-token edits.} Grouping several tokens into one edit has a computational and a statistical effect. Computationally, an operation that writes a unit of several tokens is one edge of the graph, so it can shorten the distance $d(x_0,x_1)$ and with it the number of jumps that a sample requires. For example, fragment insertions reduce the mean number of edits of a QM9 molecule from $15.0$ to $7.5$ (\cref{sec:strings}). Statistically, a joint edit captures dependencies that independent parallel predictions cannot represent. To quantify this effect, suppose one network call draws several decisions $Y=(Y_i)_i$, such as the tokens at several positions, independently from predictions $q_i$. Let $p$ be their joint posterior given the current state and $p_i$ its marginals. Then
\begin{equation}
 \KL\big(p\,\big\|\,\textstyle\prod_iq_i\big)=\mathrm{TC}(Y)+\textstyle\sum_i\KL(p_i\|q_i),
\label{eq:steperr}
\end{equation}
where $\mathrm{TC}(Y)=\sum_iH(p_i)-H(p)$ is the total correlation. The second term measures the error in learning the marginals. The first remains when every marginal prediction is exact. Consider two positions that hold the two digits of one ring closure in a SMILES string. Both must contain the same digit, and if the digit is uncertain, independent draws from the correct marginals can disagree.

A joint edit removes this error for the decisions it groups.
\begin{proposition}[Grouping decisions]
\label{prop:grouping}
Let $\mathcal G$ partition the indices into groups, and let one edit write the joint label $Y_g=(Y_i)_{i\in g}$ of each group. The minimum of $\KL\big(p\,\|\prod_{g\in\mathcal G}q_g\big)$ over distributions that factorize over the edits is $\mathrm{TC}\big((Y_g)_{g\in\mathcal G}\big)$, attained at the marginals of the groups. Compared with individual decisions, grouping reduces this minimum by exactly $\sum_{g\in\mathcal G}\mathrm{TC}(Y_g)$, the total correlation within the groups.
\end{proposition}
The first statement is \eqref{eq:steperr} applied to the joint labels, and the second follows from the chain rule of entropy,
\begin{equation}
 \mathrm{TC}(Y)=\mathrm{TC}\big((Y_g)_{g\in\mathcal G}\big)+\textstyle\sum_{g\in\mathcal G}\mathrm{TC}(Y_g).
\label{eq:grouping}
\end{equation}
In particular, grouping two labels $Y_i$ and $Y_j$ into one edit reduces the minimum divergence by exactly their mutual information $I(Y_i;Y_j)$. The gain is large for tokens that depend on each other and zero for independent ones, which we test with adjacent and distant pairs in \cref{sec:single}. In a rate model, the same grouping gives a paired insertion its own rate for writing both symbols, whereas separate insertions selected in the same Euler step cannot condition on each other's outcomes (\cref{sec:strings}).

\subsection{Few-step sampling through alignments}
\label{sec:joint}
The rate-based sampler applies several edits per call, but one edit can change the rates of the others, so it is only first-order accurate (\cref{prop:firing}). With an alignment, the conditional process can be sampled exactly at any step size.

Consider transforming the permutation $x_0=(2,3,1)$ into $x_1=(1,2,3)$ by transpositions. Exchanging positions $1$ and $2$, or positions $2$ and $3$, reduces the distance to the target by one, but in this order they give $(3,1,2)$, again two steps away. Operations that each advance toward the target can thus interfere when applied together. We instead associate with each position $i$ an edit $P_i$ that finds the target value of this position in the current permutation and swaps it into place. Applying $P_1$ and $P_2$ in either order gives the target:
\begin{align*}
 (2,3,1)&\xrightarrow{\,P_1\,}(1,3,2)\xrightarrow{\,P_2\,}(1,2,3),\\
 (2,3,1)&\xrightarrow{\,P_2\,}(3,2,1)\xrightarrow{\,P_1\,}(1,2,3).
\end{align*}
Although each transposition depends on the current permutation, the result depends only on the set of applied edits. We formalize this property as an alignment.
\begin{table*}[t]
\caption{\textbf{Grammar productions against single tokens.} \emph{Quadtrees}: valid outputs (\%) and MMD ($\times10^{3}$, $\downarrow$) between the decoded and the test images; a dash marks fewer than fifty valid outputs. Mean $\pm$ SD over three seeds, $10{,}000$ samples each. \emph{Python}: functions that compile (\%) for three model sizes, on $2{,}000$ held-out prompts. \emph{length} is the mean number of tokens in the function bodies generated by the largest model; the held-out bodies have $107$ on average. Our sampler stops when no nonterminal is left, so its mean number of calls is listed. The rows of a block share the backbone and training budget. Shaded: ours; one quadrant per edit changes only the state.}
\label{tab:grammar}
\centering\small\setlength{\tabcolsep}{3.2pt}\renewcommand{\arraystretch}{1.17}
\begin{tabularx}{\textwidth}{Xlrrrrrr}
\toprule
\multicolumn{2}{l}{\textbf{Quadtrees} (MNIST, $16\times16$, class-conditional)} & \multicolumn{6}{c}{network calls $K$} \\
\cmidrule(lr){3-8}
Operation set & metric & 4 & 8 & 16 & 32 & 100 & 500 \\
\midrule
single tokens (Edit Flows) & valid & \pmv{0.06}{0.04} & \pmv{0.15}{0.08} & \pmv{4.5}{0.2} & \pmv{16.2}{0.5} & \pmv{42.1}{0.6} & \pmv{71.6}{1.0} \\
 & MMD & --- & --- & \pmv{147.0}{3.9} & \pmv{23.6}{2.0} & \pmv{1.4}{0.3} & \pmv{0.6}{0.4} \\
\ours one quadrant per edit (ours) & valid & \pmv{32.1}{1.2} & \pmv{48.2}{1.6} & \pmv{73.2}{0.8} & \pmv{87.8}{0.8} & \pmv{94.7}{0.9} & \pmv{97.1}{0.3} \\
\ours  & MMD & \pmv{55.4}{5.1} & \pmv{9.8}{0.5} & \pmv{1.5}{0.5} & \pmv{0.5}{0.2} & \pmv{0.5}{0.5} & \best{\pmv{0.3}{0.4}} \\
\ours grammar productions (ours) & valid & \best{\pmv{65.9}{2.3}} & \best{\pmv{74.9}{0.6}} & \best{\pmv{90.6}{0.4}} & \best{\pmv{96.1}{0.3}} & \best{\pmv{99.0}{0.2}} & \best{\pmv{99.85}{0.02}} \\
\ours  & MMD & \best{\pmv{7.9}{1.2}} & \best{\pmv{1.0}{0.3}} & \best{\pmv{0.4}{0.1}} & \best{\pmv{0.3}{0.2}} & \best{\pmv{0.5}{0.3}} & \pmv{0.4}{0.1} \\
\bottomrule
\end{tabularx}

\vspace{8pt}
\setlength{\tabcolsep}{3.2pt}\newcolumntype{Y}{>{\raggedleft\arraybackslash\leavevmode}X}\begin{tabularx}{\textwidth}{p{4.6cm}lYYYYY}
\toprule
\multicolumn{7}{l}{\textbf{Python functions} ($21$M training functions, conditioned on signature and docstring)} \\
\midrule
single tokens (Edit Flows) & calls & 15 & 31 & 63 & 127 & 255 \\
 & 32M & 38.1 & 49.0 & 53.7 & 58.1 & 58.0 \\
 & 95M & 38.4 & 51.9 & 58.4 & 64.2 & 67.7 \\
 & 265M & 40.6 & 54.5 & 57.8 & 67.8 & 69.3 \\
 & length & 33 & 50 & 77 & 109 & 136 \\
\midrule
\ours grammar productions (ours) & calls & 15 & 22 & 31 & 45 & 63 \\
\ours  & 32M & \best{92.8} & \best{92.4} & \best{93.3} & \best{94.1} & \best{92.5} \\
\ours  & 95M & \best{92.5} & \best{94.0} & \best{92.6} & \best{93.1} & \best{94.9} \\
\ours  & 265M & \best{92.8} & \best{92.5} & \best{94.5} & \best{93.8} & \best{93.8} \\
\ours  & length & 113 & 111 & 113 & 109 & 109 \\
\bottomrule
\end{tabularx}
\end{table*}
\begin{definition}[Alignment]
\label{def:system}
An \emph{alignment} of $x,y\in\C$ consists of a finite set $I$ of \emph{sites} and an \emph{edit} $P_i:\C\to\C$ for each site. On every state reachable from $x$ by these edits, (P1) the edits commute and (P2) each edit is idempotent; (P3) each edit leaves the state unchanged or applies one operation that reduces its distance to $y$ by one; and (P4) applying all the edits to $x$, in any order, gives the target $y$.
\end{definition}
Write $\phi_S(x,y)$ for the result of applying the edits at $S\subseteq I$ to $x$. Site $i$ has the \emph{applied flag} $\ind\{i\in S\}$, and a site with flag $0$ is called \emph{pending}. By (P1) and (P2), the result depends only on the set of applied edits. The object alone, however, may not determine which edits have been applied. In the example, activating sites $1$ and $2$ already gives the target permutation, although site $3$ is still pending. We therefore augment the state with the set of applied sites and write $\tilde x_S=(\phi_S(x_0,x_1),S)$. An operation applies the edit at one pending site $i\notin S$ and moves from $\tilde x_S$ to $\tilde x_{S\cup\{i\}}$. The resulting graph is a hypercube with distance $|I\setminus S|$ to the target $\tilde x_I=(x_1,I)$ (\cref{app:placing}). Applying \cref{thm:shortest} to it with $a$ uniform gives the activation rate
\begin{equation*}
 u_t(\tilde x_{S\cup\{i\}}\mid\tilde x_S;\tilde x_I)=h_t\,|I\setminus S|\cdot\frac{1}{|I\setminus S|}=h_t.
\end{equation*}
\begin{theorem}[Exact conditional sampling with an alignment]
\label{thm:placing}\label{thm:joint}
Let $(I,P)$ be an alignment of $x_0$ and $x_1$. Draw independent activation times $T_i$ with CDF $\kappa$, and let $S_t=\{i:T_i\leq t\}$ and $X_t=\phi_{S_t}(x_0,x_1)$. Then $(X_t,S_t)$ is the shortest-path flow of \cref{thm:shortest} on the augmented graph with $a$ uniform over the pending sites. For $s<t$, activating each pending site independently with probability $(\kappa_t-\kappa_s)/(1-\kappa_s)$ and applying the selected edits in any order gives the exact law of $(X_t,S_t)$ given $(X_s,S_s)$ and the endpoints.\proofref{app:placing}
\end{theorem}
The conditional processes of masked diffusion and Edit Flows are alignments, and alignments also exist for permutations, matroid bases, half-edge matchings and syntax trees (\cref{prop:systems}, \cref{fig:instances}). Edit Flows leave the alignment \emph{implicit} and marginalize it into rates on strings (\cref{app:aux}).
\label{def:placing}

\paragraph{Learning edit labels.}\label{sec:learn}\label{sec:method} By \cref{thm:placing}, the scheduler determines when each site is activated, so the model only needs to predict what its edit writes. In general, suppose that the sites are common to all pairs of the coupling and that the edit at site $i$ is determined by the current state and a label $\tau_i(x_1)$. We then keep the applied flags as part of the state and call the alignment \emph{explicit}. The target labels remain unknown and are predicted by the model. For training (\cref{alg:training}), draw $(x_0,x_1)\sim\pi$ and $t\sim U[0,1]$, and apply each edit independently with probability $\kappa_t$ to obtain $S$ and $x_t=\phi_S(x_0,x_1)$. Given the object, its flags and an optional task input $c$, the model predicts the label of each pending site with the cross-entropy loss
\begin{equation}
 \mathcal L(\theta)=\E\!\left[-\sum_{i\notin S}\log q_{\theta,i}(\tau_i(x_1)\mid x_t,S,c)\right].
\label{eq:loss}
\end{equation}
The minimizers of~\eqref{eq:loss} are the posterior marginals of the labels, which are independent of $t$ and $\kappa$, so the model requires no time input (\cref{prop:objective}).

At inference, the target is unknown. Under the activation rule of \cref{thm:placing}, a step is exact when the labels of the activated sites are drawn from their joint posterior (\cref{thm:aux} in \cref{app:aux}). In practice, each step selects a fixed number of pending sites, uniformly or by confidence, and predicts their labels (\cref{alg:sampling}). Independent predictions can be incompatible: assigning the same value to two positions of a permutation produces edits that do not commute. We therefore decode the labels of a step jointly and keep only \emph{admissible} tuples, those that satisfy the constraints shared by all targets; on a permutation, the values are drawn without replacement. If the labels applied so far and those selected in the step are consistent with a common target, the edits are those of its alignment and therefore commute. Independent predictions incur the error~\eqref{eq:steperr} of \cref{sec:steperror}. \Cref{thm:error} quantifies how much of this error the restriction to admissible tuples removes and bounds the error of a sampler with $K$ steps by the sum of the expected errors of its steps. \Cref{app:details} isolates these errors with exact posteriors on permutations and Dyck words.

\section{Designing the Operation Set}
\label{sec:opsets}\label{sec:consequences}
Our operation sets follow two complementary design principles motivated by \cref{sec:steperror}: preserving structural constraints and grouping dependent decisions into a single edit. The two principles can be applied separately or combined in a single operation, as in grammar productions. \Cref{tab:opsets} lists the resulting operations, each implemented with predicted rates (\cref{sec:ops}) or an explicit alignment (\cref{sec:joint}).

\subsection{Constraint-preserving operations}
\label{sec:opstruct}\label{sec:graphs}
\begin{table*}[t]
\caption{\textbf{Edit flows on the structure of the object.} Our flow (shaded) next to published models, each with its number of network calls. Sudoku follows the published setting (\cref{tab:sudoku}). Every molecule generated by our flow is valid, compared with $83.9$ to $99.2\%$ for the baselines. Our results are the mean $\pm$ SD over three training seeds. Full results are given in \cref{tab:moses,tab:qm9,tab:zinc,tab:rxn,tab:tree}.}
\label{tab:overview}
\centering\small\setlength{\tabcolsep}{6pt}\renewcommand{\arraystretch}{1.08}
\begin{tabularx}{\textwidth}{>{\hsize=.8\hsize}X>{\hsize=1.1\hsize}X>{\hsize=1.1\hsize}X>{\hsize=1.0\hsize}Xrr >{\columncolor{oursbg}}r>{\columncolor{oursbg}}r}
\toprule
 & & & \multicolumn{3}{c}{Published model} & \multicolumn{2}{c}{\cellcolor{oursbg}Ours} \\
\cmidrule(lr){4-6}\cmidrule(lr){7-8}
Task & Benchmark & Metric & Model & Calls & Result & Calls & Result \\
\midrule
Puzzles & Sudoku, hard & solved (\%) $\uparrow$ & aFMLM & 1 & 14.4 & 1 & \best{\pmv{48.9}{1.8}} \\
 & & & DBTM & 16 & 97.5 & 16 & \best{\pmv{98.1}{0.3}} \\
\addlinespace[3pt]
Molecules & QM9 & FCD $\downarrow$ & DeFoG & 100 & 0.144 & 16 & \best{0.136} \\
 & MOSES & FCD $\downarrow$ & DeFoG & 50 & 1.87 & 50 & \best{1.17} \\
 & & & DiGress & 500 & 1.19 & 200 & \best{0.63} \\
 & ZINC250k & FCD $\downarrow$ & DeFoG & 50 & 2.12 & 50 & \best{1.30} \\
\addlinespace[3pt]
Reactions & USPTO-MIT & top-1 (\%) $\uparrow$ & Petri Flow & & 87.7 & 2 & \best{\pmv{88.81}{0.02}} \\
\addlinespace[3pt]
Graphs & Tree & V.U.N. (\%) $\uparrow$ & DeFoG & & \pmv{96.5}{2.6} & 1 & \best{\pmv{100.0}{0.0}} \\
\bottomrule
\end{tabularx}
\end{table*}

\paragraph{Grids and graphs.} Many structural constraints on grids and graphs can be preserved by suitably chosen local exchanges. Each row of a Sudoku grid is a permutation of the digits, so we use the edits of the permutation example of \cref{sec:joint} within each row. Each cell is a site whose label is the digit to place, and the edit swaps the content of the cell with that of the cell holding this digit in the same row.

The same principle applies to molecular graphs. \new{We represent the bonds of a molecule by a perfect matching of half-edges, and an edit rewires two matched pairs, as a chemical reaction rearranges bonds among conserved atoms, which preserves the valence of every atom. Reaction prediction is then the same flow started from the reactant mixture, and every edit conserves the atoms and their half-edges.} In the rate form, operations instead create an atom, attach a new atom by a bond, add a bond between two atoms or raise its order, each only when the valences permit it.

For a spanning tree, inserting a target edge creates a cycle, and removing another edge of that cycle restores the tree; \cref{prop:systems} gives the corresponding alignment between any two bases of a matroid, including spanning trees.

\paragraph{Grammar productions.} Grammar productions combine constraint preservation with multi-token edits. Starting from the start symbol, an operation replaces one occurrence of a nonterminal by the entire right-hand side of a production. One edit thus determines all the children of a node jointly, and the frontier of the tree remains a valid sentential form of the grammar after every edit.

Consider the quadtree example of \cref{sec:intro}. A mixed cell is represented by a single nonterminal \texttt{N}, with the productions \texttt{N}~$\to$~\texttt{(}$c_1c_2c_3c_4$\texttt{)}, $c_i\in\{\texttt{0},\texttt{1},\texttt{N}\}$, where \texttt{0} and \texttt{1} denote uniform cells. We exclude the two configurations of four equal leaves, and at the finest level we allow only terminal children. Every completed tree is therefore valid, and one production writes all four quadrants of a cell. For volumetric data, an expansion has eight children. We represent ShapeNet objects as octrees of occupancy on a $64^3$ grid, in which a child is empty or requires further subdivision and the configuration of eight empty children is excluded. For Python, the productions come from the syntax trees of the training programs: each internal node supplies a production whose right-hand side consists of its children.

For quadtrees and octrees, the network represents each subdivided cell by one token and predicts for each nonterminal occurrence the rate at which it is rewritten and a distribution over its productions. For Python, the network predicts only the production, and each network call expands the nonterminals of the state with a fixed probability, since every nonterminal must be expanded (\cref{app:python}). In both cases, one step can expand several nonterminals, and the children introduced by an expansion become available for expansion at the next network call.

\subsection{Multi-token edits on sequences}
\label{sec:opseq}
Multi-token edits can also be introduced without changing the representation. We enrich the operation set of an existing sequence model with operations that jointly write dependent tokens, which would otherwise be sampled independently.

\paragraph{Multi-token insertions in Edit Flows.} We retain the SMILES representation of Edit Flows and extend its operation set with multi-token insertions. A parenthesis insertion chooses two gaps and places an opening parenthesis in the first and a closing parenthesis in the second. A ring-closure insertion chooses two positions and writes the same ring digit at both. Starting from a balanced string, these operations preserve the corresponding balance constraints. We also insert contiguous sequences of tokens, chosen among the frequent bond bigrams and the recurring fragments of the training set. Each admissible insertion is a single transition of the operation graph, between strings that previously required several insertions to connect.

\begin{table*}[t]
\caption{\textbf{Only the operation set changes.} Valid molecules (\%) at $K$ network calls; every row uses the backbone, data, training budget and sampler of Edit Flows. \emph{edits}: mean number of edits per generated molecule at $K=100$. \emph{bal.}: outputs with balanced parentheses / matched ring digits at $K=8$, exactly $1$ when a pair is one edit. Shaded: the full operation set; grey: the control with random fragments. All values are the mean $\pm$ SD over three training seeds.}
\label{tab:ladder}
\centering\small\setlength{\tabcolsep}{5pt}
\begin{tabularx}{\textwidth}{lXrrrrrc}
\toprule
 & & & \multicolumn{4}{c}{valid (\%) at $K$ network calls} & bal.\ at $K=8$ \\
\cmidrule(lr){4-7}
Dataset & Operation set & edits & 8 & 32 & 100 & 500 & paren / ring \\
\midrule
QM9 & single tokens (Edit Flows) & \pmv{15.0}{0.0} & \pmv{57.9}{0.7} & \pmv{85.7}{0.4} & \pmv{91.3}{0.5} & \pmv{94.6}{0.3} & 0.910 / 0.793 \\
 & \quad + paired parentheses & \pmv{14.0}{0.0} & \pmv{62.0}{0.7} & \pmv{87.5}{0.5} & \pmv{92.6}{0.1} & \pmv{95.3}{0.2} & \best{1.000} / 0.795 \\
 & \quad + paired ring closures & \pmv{13.2}{0.0} & \pmv{70.1}{0.5} & \pmv{91.3}{0.5} & \pmv{95.3}{0.1} & \pmv{97.3}{0.1} & 0.912 / \best{1.000} \\
 & \quad + both & \pmv{12.3}{0.0} & \pmv{74.7}{0.4} & \pmv{92.9}{0.3} & \pmv{96.0}{0.2} & \pmv{97.7}{0.2} & \best{1.000} / \best{1.000} \\
 & \quad + both, bond bigrams & \pmv{11.4}{0.0} & \pmv{77.4}{1.0} & \pmv{93.5}{0.3} & \best{\pmv{96.5}{0.1}} & \best{\pmv{98.0}{0.2}} & \best{1.000} / \best{1.000} \\
\ours  & \quad + both, fragments & \best{\pmv{7.5}{0.0}} & \best{\pmv{78.5}{0.8}} & \best{\pmv{93.7}{0.2}} & \pmv{96.3}{0.1} & \pmv{97.6}{0.2} & \best{1.000} / \best{1.000} \\
 & \ctrl{\quad + both, random fragments} & \ctrl{\pmv{11.8}{0.0}} & \ctrl{\pmv{75.4}{1.1}} & \ctrl{\pmv{92.9}{0.5}} & \ctrl{\pmv{95.9}{0.0}} & \ctrl{\pmv{97.7}{0.2}} & \ctrl{{1.000} / {1.000}} \\
\midrule
ZINC250k & single tokens (Edit Flows) & \pmv{42.4}{0.1} & \pmv{37.2}{0.5} & \pmv{63.5}{0.6} & \pmv{75.5}{0.5} & \pmv{83.4}{0.2} & 0.770 / 0.769 \\
 & \quad + paired parentheses & \pmv{38.1}{0.1} & \pmv{31.9}{0.5} & \pmv{64.2}{0.1} & \pmv{77.9}{0.7} & \pmv{85.9}{0.2} & \best{1.000} / 0.694 \\
 & \quad + paired ring closures & \pmv{39.0}{0.1} & \pmv{33.7}{0.8} & \pmv{66.9}{0.9} & \pmv{80.4}{0.5} & \pmv{87.2}{0.1} & 0.731 / \best{1.000} \\
 & \quad + both & \pmv{34.7}{0.0} & \pmv{32.5}{0.2} & \pmv{68.6}{0.8} & \pmv{82.6}{0.7} & \pmv{89.6}{0.8} & \best{1.000} / \best{1.000} \\
 & \quad + both, bond bigrams & \pmv{32.6}{0.1} & \pmv{33.2}{0.7} & \pmv{69.9}{0.4} & \pmv{83.2}{0.5} & \best{\pmv{90.1}{0.5}} & \best{1.000} / \best{1.000} \\
\ours  & \quad + both, fragments & \best{\pmv{20.8}{0.1}} & \best{\pmv{42.7}{0.4}} & \best{\pmv{76.7}{0.4}} & \best{\pmv{85.3}{0.3}} & \pmv{88.8}{0.3} & \best{1.000} / \best{1.000} \\
 & \ctrl{\quad + both, random fragments} & \ctrl{\pmv{34.2}{0.0}} & \ctrl{\pmv{32.0}{0.6}} & \ctrl{\pmv{68.5}{1.2}} & \ctrl{\pmv{82.7}{0.7}} & \ctrl{\pmv{89.3}{0.4}} & \ctrl{{1.000} / {1.000}} \\
\midrule
MOSES & single tokens (Edit Flows) & \pmv{37.4}{0.1} & \pmv{23.8}{0.3} & \pmv{68.6}{0.1} & \pmv{82.7}{0.1} & \pmv{89.7}{0.3} & 0.737 / 0.695 \\
\ours  & \quad + both & \pmv{30.9}{0.1} & \best{\pmv{26.9}{0.5}} & \best{\pmv{70.3}{0.5}} & \best{\pmv{85.1}{0.3}} & \best{\pmv{92.4}{0.1}} & \best{1.000} / \best{1.000} \\
\bottomrule
\end{tabularx}
\end{table*}

\paragraph{Joint predictions in masked diffusion.} In a masked sequence, an edit ordinarily fills one position. We group the positions into disjoint adjacent pairs and take each pair as one site of the explicit alignment. Its label is the ordered pair of tokens, predicted by a joint head, and the two positions share an activation time. This edit implements the grouping of \cref{sec:steperror}: the dependence within a pair is carried by its label, and only the dependence between pairs is left to independent draws.

\section{Experiments}
\label{sec:experiments}
Our experiments answer three questions. First, how does editing structured objects directly affect generation (\cref{sec:objects})? Second, do multi-token edits improve generation when the sequence representation stays fixed (\cref{sec:strings})? Third, does grouping dependent tokens help even without structural constraints (\cref{sec:single})? Experimental details and additional results are given in \cref{app:tasks,app:strings}.

\subsection{Constraint preservation on structured objects}
\label{sec:objects}

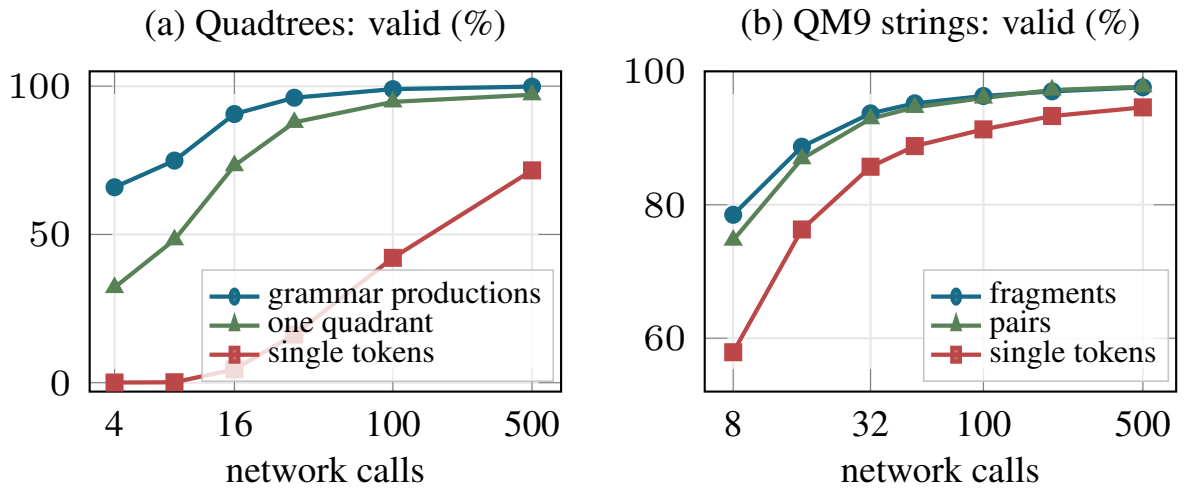
\begin{figure}[t]
\centering
\begin{tikzpicture}
\begin{groupplot}[group style={group size=2 by 1,horizontal sep=0.95cm},
  width=4.7cm,height=3.7cm,xmode=log,log basis x=2,
  tick label style={font=\scriptsize},label style={font=\scriptsize},title style={font=\scriptsize,yshift=-4pt},
  xlabel={network calls},xlabel style={yshift=3pt},
  every axis plot/.append style={line width=0.8pt,mark size=1.3pt},grid=major,grid style={gray!18}]
\nextgroupplot[title={(a) Quadtrees: valid (\%)},ymin=-3,ymax=105,xmin=3,xmax=700,xtick={4,16,100,500},xticklabels={4,16,100,500},
  legend cell align=left,legend image post style={xscale=0.55},legend style={at={(0.985,0.03)},anchor=south east,font=\tiny,fill=white,fill opacity=0.8,text opacity=1,draw opacity=1,draw=gray!45,line width=0.3pt,inner sep=1pt,row sep=-2.5pt,nodes={inner sep=1.2pt}}]
\addplot[oursblue,mark=*] coordinates {(4,65.9)(8,74.9)(16,90.6)(32,96.1)(100,99.0)(500,99.85)};\addlegendentry{grammar productions}
\addplot[pathgreen,mark=triangle*] coordinates {(4,32.1)(8,48.2)(16,73.2)(32,87.8)(100,94.7)(500,97.1)};\addlegendentry{one quadrant}
\addplot[maskred,mark=square*] coordinates {(4,0.06)(8,0.15)(16,4.5)(32,16.2)(100,42.1)(500,71.6)};\addlegendentry{single tokens}
\nextgroupplot[title={(b) QM9 strings: valid (\%)},ymin=52,ymax=100,xmin=6,xmax=700,xtick={8,32,100,500},xticklabels={8,32,100,500},
  legend cell align=left,legend image post style={xscale=0.55},legend style={at={(0.985,0.03)},anchor=south east,font=\tiny,fill=white,fill opacity=0.8,text opacity=1,draw opacity=1,draw=gray!45,line width=0.3pt,inner sep=1pt,row sep=-2.5pt,nodes={inner sep=1.2pt}}]
\addplot[oursblue,mark=*] coordinates {(8,78.5)(16,88.7)(32,93.7)(50,95.2)(100,96.3)(200,97.0)(500,97.6)};\addlegendentry{fragments}
\addplot[pathgreen,mark=triangle*] coordinates {(8,74.7)(16,86.9)(32,92.9)(50,94.6)(100,96.0)(200,97.2)(500,97.7)};\addlegendentry{pairs}
\addplot[maskred,mark=square*] coordinates {(8,57.9)(16,76.3)(32,85.7)(50,88.8)(100,91.3)(200,93.3)(500,94.6)};\addlegendentry{single tokens}
\end{groupplot}
\end{tikzpicture}
\caption{\textbf{Multi-token operations reach a given validity with fewer network calls.} (a) On MNIST quadtrees, grammar productions with eight calls produce more valid trees than single tokens with 500 calls. (b) On QM9 SMILES strings, pair and fragment insertions with 32 calls produce more valid molecules than single-token insertions with 100 calls.}
\label{fig:curves}
\end{figure}

\paragraph{Quadtrees and octrees.} On MNIST quadtrees \citep{lecun1998mnist}, we compare three models with the same backbone, training data and training steps (\cref{tab:grammar,fig:curves}). At four calls, moving from individual token insertions on the serialized tree to individual quadrant edits raises validity from $0.06\%$ to $32.1\%$, and expanding all four quadrants together (grammar productions) raises it to $65.9\%$. With individual quadrant edits, $48.5\%$ of samples are complete, but $16.4\%$ of all samples are complete trees containing four equal sibling leaves. Grammar productions rule out these configurations and raise completion by $17.4$ percentage points, so every completed tree is valid at every budget. With eight calls, grammar productions are valid more often than Edit Flows with $500$ calls ($74.9\%$ versus $71.6\%$).

The same construction extends from two-dimensional quadtrees to three-dimensional octrees. We represent ShapeNet shapes \citep{chang2015shapenet} as octrees of occupancy at resolution $64^3$ \citep{wei2025octgpt} (\cref{fig:octree}). Each grammar production expands a cell into eight children and excludes the configuration in which all of them are empty. At the finest level, this gives $255$ occupancy patterns for each $2\times2\times2$ block. We train one unconditional model for each of five categories and sample with $512$ network calls. Between $90.0\%$ and $98.6\%$ of the generated shapes form a single connected component (\cref{app:octrees}).

\paragraph{Python functions.} We train models with $32$M, $95$M and $265$M parameters on $21$ million Python functions \citep{tunstall2022nlp}, conditioned on their signatures and docstrings (\cref{tab:grammar}). At about $15$ network calls, $92.8\%$ of the functions generated by our largest model compile, compared with $40.6\%$ for Edit Flows. Even with $255$ calls, scaling Edit Flows from $32$M to $265$M parameters improves the compile rate from $58.0\%$ to $69.3\%$, well below the $92.8\%$ that our smallest model reaches in $15$ calls. The advantage grows with the length of the function: among the bodies of at least $256$ tokens generated by the $95$M models, $74\%$ compile with grammar productions at $15$ calls, compared with $34\%$ for Edit Flows at $255$ calls (\cref{tab:pylen}).

\begin{table*}[t]
\caption{\textbf{One more operation in a published masked model.} Valid molecules (\%) on QM9 by number of network calls $K$; mean $\pm$ SD over three training seeds, $10{,}000$ samples per seed. The first row is the masked model; in the other rows a pair of positions is written with one joint label. All rows share the backbone, scheduler, loss and training budget. Shaded: the pair edit; grey: controls.}
\label{tab:dropin}
\centering\small\setlength{\tabcolsep}{5pt}
\begin{tabularx}{\textwidth}{Xrrrrrrr}
\toprule
 & $K=1$ & 2 & 4 & 8 & 16 & 32 & 100 \\
\midrule
single positions (masked diffusion) & \pmv{0.5}{0.1} & \pmv{3.2}{0.2} & \pmv{17.1}{0.2} & \pmv{39.9}{0.3} & \pmv{60.7}{0.4} & \pmv{75.0}{0.5} & \pmv{86.3}{0.2} \\
adjacent pairs, joint label & \best{\pmv{0.8}{0.0}} & \pmv{6.2}{0.2} & \pmv{24.1}{0.4} & \pmv{47.2}{0.6} & \pmv{65.6}{0.2} & \pmv{76.8}{0.5} & \pmv{86.3}{0.3} \\
\ours \quad + shared activation in training & \best{\pmv{0.8}{0.1}} & \best{\pmv{6.8}{0.2}} & \best{\pmv{25.7}{0.4}} & \best{\pmv{49.0}{0.8}} & \best{\pmv{67.7}{0.3}} & \best{\pmv{79.4}{0.7}} & \best{\pmv{88.8}{0.4}} \\
\ctrl{\quad\quad tokens drawn independently} & \ctrl{\pmv{0.5}{0.1}} & \ctrl{\pmv{3.3}{0.2}} & \ctrl{\pmv{11.7}{0.5}} & \ctrl{\pmv{21.5}{0.3}} & \ctrl{\pmv{29.2}{0.2}} & \ctrl{\pmv{33.8}{0.9}} & \ctrl{\pmv{37.9}{1.0}} \\
\ctrl{distant pairs, joint label} & \ctrl{\pmv{0.7}{0.1}} & \ctrl{\pmv{3.6}{0.1}} & \ctrl{\pmv{17.9}{0.2}} & \ctrl{\pmv{39.2}{0.6}} & \ctrl{\pmv{58.0}{0.3}} & \ctrl{\pmv{72.0}{0.3}} & \ctrl{\pmv{81.4}{0.3}} \\
\bottomrule
\end{tabularx}
\end{table*}

\begin{table}[t]
\caption{\textbf{Token grouping without structural constraints.} Total variation from the source bigram distribution ($\downarrow$) at $K$ network calls, averaged over three seeds (SD at most $0.003$). A reference draw scores $0.0027$ against the test set. \Cref{tab:singlefull} gives the exact-string total variation at all budgets.}
\label{tab:single}
\centering\small\setlength{\tabcolsep}{4pt}
\begin{tabularx}{\columnwidth}{Xcccc}
\toprule
 & $K=1$ & $K=2$ & $K=4$ & $K=8$ \\
\midrule
Edit Flows, token-level & .5999 & .1781 & .0459 & .0157 \\
Explicit alignment, ours & .1658 & .1015 & .0554 & .0299 \\
\midrule
Masked diffusion & .1630 & .1011 & .0554 & .0304 \\
\ours \quad + a pair operator & \best{.0734} & \best{.0383} & \best{.0175} & \best{.0082} \\
\quad three adjacent pairs & .0739 & .0488 & .0283 & .0166 \\
\ctrl{\quad three distant pairs} & \ctrl{.1647} & \ctrl{.1002} & \ctrl{.0549} & \ctrl{.0290} \\
\bottomrule
\end{tabularx}
\end{table}

\paragraph{Graphs.} \Cref{tab:overview} compares our flows on molecular graphs, reactions and spanning trees with published models. Every molecule generated by our flow is valid, compared with $83.9\%$ to $99.2\%$ for the baselines. On QM9, our flow obtains a lower FCD than DeFoG \citep{qin2025defog} with $16$ network calls instead of $100$ ($0.136$ versus $0.144$; \cref{tab:qm9}). On USPTO-MIT reactions \citep{jin2017wln}, two calls reach a top-1 accuracy of $88.81\%$, against $87.7\%$ for Petri Flow.

\paragraph{Sudoku.} Under the published setting, in which the columns and boxes are not imposed, our flow solves $48.9\%$ of the hard puzzles in one call (\cref{tab:overview}). We further isolate the contribution of the decoder in an in-place setting, where the givens remain fixed and only the empty cells are generated. Applied to a masked diffusion model on the same network, restricting each step to jointly admissible digits raises the one-call solve rate from $11.1\%$ to $65.5\%$, and our full flow solves $77.1\%$ (\cref{tab:ablation}). Each puzzle has a unique solution, so the target labels have zero total correlation given the puzzle. Admissibility therefore reduces the effect of imperfect marginal predictions (\cref{thm:error}).

\subsection{Multi-token edits on sequences}
\label{sec:strings}
We add multi-token edits to Edit Flows and masked diffusion at a fixed representation, backbone and training budget.

\paragraph{Paired insertions in Edit Flows.} At eight network calls on QM9, single-token insertions produce balanced parentheses in $91.0\%$ of samples and matched ring digits in $79.3\%$ (\cref{tab:ladder}). Both properties hold in every sample when the two symbols are inserted by one edit. Chemical validity increases from $57.9\%$ to $62.0\%$ with paired parentheses, $70.1\%$ with paired ring closures and $74.7\%$ with both. On MOSES, the improvement persists at every sampling budget and reaches $92.4\%$ validity at $500$ calls, compared with $89.7\%$ for single-token insertions.

\paragraph{Fragment insertions in Edit Flows.} Inserting recurring fragments of two to four tokens roughly halves the number of edits per molecule. At $100$ network calls, the average drops from $15.0$ to $7.5$ on QM9 and from $42.4$ to $20.8$ on ZINC250k (\cref{tab:ladder}). On ZINC250k, adding fragments to the paired insertions improves validity by $10.2$, $8.1$ and $2.7$ percentage points at $8$, $32$ and $100$ calls, with no improvement at $500$ calls. The full operation set also has a lower FCD than single tokens at every budget, $4.49$ against $15.76$ at the smallest one (\cref{tab:fcdmatched}).

The choice of fragments also matters. On QM9 at eight calls, adding frequent bond bigrams improves validity from $74.7\%$ to $77.4\%$, and a dictionary of $32$ recurring fragments reaches $78.5\%$. Replacing these fragments by $32$ less frequent ones of the same lengths, drawn at random, gives only $75.4\%$ with the same head and parameter count. On ZINC250k at $32$ calls, the gap is larger ($76.7\%$ versus $68.5\%$).

\paragraph{Joint prediction in masked diffusion.} In masked discrete flow matching \citep{gat2024dfm}, we group adjacent positions into disjoint pairs (\cref{tab:dropin}). On QM9 at eight calls, predicting a joint label for positions that are filled together raises validity from $39.9\%$ to $47.2\%$. Sharing the activation time within each pair during training raises it further to $49.0\%$, and the FCD falls from $0.47$ to $0.27$. To test the importance of joint sampling, we keep the trained weights fixed and sample the two tokens of each pair independently from the marginals of the joint prediction. Validity drops from $49.0\%$ to $21.5\%$. Training the same joint head on positions eight places apart yields $39.2\%$ validity, close to the single-token baseline of $39.9\%$.

\subsection{Grouping without structural constraints}
\label{sec:single}
In molecular generation, the benefit of grouping may partly arise from satisfying structural constraints. To isolate the statistical effect predicted by \cref{prop:grouping}, we consider a setting in which every sequence is valid.

We generate strings from a first-order Markov chain over three symbols (\cref{tab:single}). We predict three disjoint pairs with the same head and the same number of network calls, and vary only which positions are paired. With all six positions pending, exact enumeration gives a minimum factorization error of $1.45$ nats for individual positions (\cref{eq:grouping}). Grouping adjacent positions reduces it to $0.65$ nats, whereas grouping positions three places apart leaves it at $1.43$ nats. At one network call, the total variation from the source distribution of symbol bigrams is $0.1630$ for individual positions, $0.0739$ for adjacent pairs and $0.1647$ for distant pairs, and the advantage of adjacent pairs persists at every budget up to eight calls. The reduction in empirical error thus mirrors the reduction in factorization error predicted by \cref{prop:grouping}. Grouping therefore helps when the grouped tokens are dependent, without relying on structural constraints.

\section{Related Work}
\label{sec:related}
\paragraph{Discrete generative flows.}
Many discrete diffusion and flow matching models generate sequences with continuous-time Markov chains whose rates factorize over the positions \edit{\citep{austin2021d3pm,lou2024sedd,sahoo2024mdlm,shi2024md4,ou2025radd,gat2024dfm}}. %
These constructions have been generalized to more general probability paths, Markov processes, and multimodalities \citep{shaul2025kinetic,holderrieth2025gm,rojas2025diffuse}. 
The idea of adding insertions and/or deletions for changing the length of the sequence was considered by Edit Flows \citep{havasi2025editflows} and other approaches \citep[e.g.,][]{kim2026any}. Variable length multimodal diffusion model has also been considered \citep{rojas2026variable}.

Few-step generation is also pursued with flow maps and transport models on a continuous relaxation of the tokens \citep{fmlmplus2026,dbtm2026,afmlm2026,roos2026cfm} and with closed-form source-target couplings \citep{park2026pairflow}. We treat the operation set as an explicit modeling choice and derive the conditional rates in closed form from the shortest-path distance of the graph it induces. The construction is inspired by Riemannian flow matching, where a premetric plays the role of this distance \citep{chen2024rfm}, and with uniform shortest paths its conditional path is the displacement interpolation along the geodesics of a graph \citep{gozlan2014displacement,leonard2016lazy}.

\paragraph{Structured and constraint-preserving generation.}
Constraints can be imposed at sampling time on a model of unconstrained states \citep{cdd2025}, or built into a generative process designed for one class of objects. ConStruct preserves properties of graphs such as planarity along a discrete diffusion \citep{madeira2024construct}, diffusion on syntax trees mutates programs while keeping them syntactically valid \citep{kapur2025tree}, and graphs are generated by degree-preserving edge swaps \citep{cocograph2025}. Permutations are modeled by riffle shuffles, reflected diffusion on ranks and rounded continuous flows \citep{zhang2025symdiff,softrank2026,permflow2026}. Earlier autoregressive and latent-variable models build valid structures from production rules of a grammar \citep{kusner2017grammar,yin2017syntactic} or from chemical substructures \citep{jin2018jtvae}. Generalized Edit Flows separate the design of valid operations from the construction of the flow: every operation set that preserves the constraints of a class of objects yields the conditional rates of \cref{thm:shortest} in closed form.

\paragraph{Dependencies in parallel generation.}
The error of sampling several positions independently in masked diffusion is characterized by total correlation and mutual information \citep{benhamu2025eb,lavenant2025,parallelbench2025,chencongli2025,licai2025}. Several remedies keep the single-token predictions of the model and act at sampling time: they introduce remasking operation heuristically \citep{wang2025remasking} or through a principle construction \citep{jeon2026vgb}, select positions that are nearly independent given the state \citep{azangulov2025punt,ringel2026demask}, or approximate the joint distribution with a learned copula or a light auxiliary sampler \citep{copuladiffusion2024,bansal2025adjust}. We address the same error through the granularity of edits. A multi-token edit is one edge of the operation graph, so its tokens are predicted jointly, and the distance, the conditional rates and the error change with it. \Cref{prop:grouping} shows that grouping decisions into one edit reduces the optimal factorization error by exactly the total correlation within the groups. Insertion-based sequence models predict each inserted token separately \citep{stern2019insertion,gu2019levenshtein}. Our multi-token insertions are operations on the unchanged token sequence, and they include units that are not contiguous, such as matched parentheses and ring closures.

\section{Conclusion}
\label{sec:endmain}
We introduced Generalized Edit Flows to allow discrete generative models to operate on the natural units of the data, even when these units span multiple tokens. Defining the flow on a graph of objects and operations gives us the flexibility to choose both the state representation and the granularity of edits within a common mathematical framework. Our results highlight two complementary benefits of this flexibility. Editing structured objects directly allows structural constraints to be preserved throughout generation, while joint edits capture dependencies that independent parallel predictions discard. Even in the absence of structural constraints, grouping strongly dependent tokens substantially reduces generation error, consistent with our theoretical characterization of the optimal factorization error in terms of total correlation.

\clearpage
\section*{Impact Statement}
This paper presents work whose goal is to advance the field of machine learning. There are many potential societal consequences of our work, none of which we feel must be specifically highlighted here.

\bibliographystyle{icml2026}
\bibliography{references}

@misc{havasi2025editflows,
  author        = {Havasi, Marton and Karrer, Brian and Gat, Itai and Chen, Ricky T. Q.},
  title         = {Edit Flows: Flow Matching with Edit Operations},
  year          = {2025},
  eprint        = {2506.09018},
  archivePrefix = {arXiv}
}

@inproceedings{gat2024dfm,
  author        = {Gat, Itai and Remez, Tal and Shaul, Neta and Kreuk, Felix and Chen, Ricky T. Q. and Synnaeve, Gabriel and Adi, Yossi and Lipman, Yaron},
  title         = {Discrete Flow Matching},
  booktitle     = {Advances in Neural Information Processing Systems},
  year          = {2024},
  eprint        = {2407.15595},
  archivePrefix = {arXiv}
}

@inproceedings{chen2024rfm,
  author        = {Chen, Ricky T. Q. and Lipman, Yaron},
  title         = {Flow Matching on General Geometries},
  booktitle     = {International Conference on Learning Representations},
  year          = {2024},
  eprint        = {2302.03660},
  archivePrefix = {arXiv}
}

@article{leonard2016lazy,
  author        = {L{\'e}onard, Christian},
  title         = {Lazy Random Walks and Optimal Transport on Graphs},
  journal       = {The Annals of Probability},
  volume        = {44},
  number        = {3},
  pages         = {1864--1915},
  year          = {2016},
  eprint        = {1308.0226},
  archivePrefix = {arXiv}
}

@article{gozlan2014displacement,
  author        = {Gozlan, Natha{\"e}l and Roberto, Cyril and Samson, Paul-Marie and Tetali, Prasad},
  title         = {Displacement Convexity of Entropy and Related Inequalities on Graphs},
  journal       = {Probability Theory and Related Fields},
  volume        = {160},
  number        = {1--2},
  pages         = {47--94},
  year          = {2014},
  doi           = {10.1007/s00440-013-0523-y},
  eprint        = {1207.5116},
  archivePrefix = {arXiv}
}

@inproceedings{sahoo2024mdlm,
  author        = {Sahoo, Subham Sekhar and Arriola, Marianne and Schiff, Yair and Gokaslan, Aaron and Marroquin, Edgar and Chiu, Justin T. and Rush, Alexander and Kuleshov, Volodymyr},
  title         = {Simple and Effective Masked Diffusion Language Models},
  booktitle     = {Advances in Neural Information Processing Systems},
  year          = {2024},
  eprint        = {2406.07524},
  archivePrefix = {arXiv}
}

@inproceedings{lou2024sedd,
  author        = {Lou, Aaron and Meng, Chenlin and Ermon, Stefano},
  title         = {Discrete Diffusion Modeling by Estimating the Ratios of the Data Distribution},
  booktitle     = {International Conference on Machine Learning},
  year          = {2024},
  eprint        = {2310.16834},
  archivePrefix = {arXiv}
}

@inproceedings{austin2021d3pm,
  author        = {Austin, Jacob and Johnson, Daniel D. and Ho, Jonathan and Tarlow, Daniel and van den Berg, Rianne},
  title         = {Structured Denoising Diffusion Models in Discrete State-Spaces},
  booktitle     = {Advances in Neural Information Processing Systems},
  year          = {2021},
  eprint        = {2107.03006},
  archivePrefix = {arXiv}
}

@inproceedings{campbell2024dfm,
  author        = {Campbell, Andrew and Yim, Jason and Barzilay, Regina and Rainforth, Tom and Jaakkola, Tommi},
  title         = {Generative Flows on Discrete State-Spaces: Enabling Multimodal Flows with Applications to Protein Co-Design},
  booktitle     = {International Conference on Machine Learning},
  year          = {2024},
  eprint        = {2402.04997},
  archivePrefix = {arXiv}
}

@inproceedings{holderrieth2025gm,
  author        = {Holderrieth, Peter and Havasi, Marton and Yim, Jason and Shaul, Neta and Gat, Itai and Jaakkola, Tommi and Karrer, Brian and Chen, Ricky T. Q. and Lipman, Yaron},
  title         = {Generator Matching: Generative Modeling with Arbitrary {M}arkov Processes},
  booktitle     = {International Conference on Learning Representations},
  year          = {2025},
  eprint        = {2410.20587},
  archivePrefix = {arXiv}
}

@inproceedings{shaul2025kinetic,
  author        = {Shaul, Neta and Gat, Itai and Havasi, Marton and Severo, Daniel and Sriram, Anuroop and Holderrieth, Peter and Karrer, Brian and Lipman, Yaron and Chen, Ricky T. Q.},
  title         = {Flow Matching with General Discrete Paths: A Kinetic-Optimal Perspective},
  booktitle     = {International Conference on Learning Representations},
  year          = {2025},
  eprint        = {2412.03487},
  archivePrefix = {arXiv}
}

@inproceedings{zhang2025symdiff,
  author        = {Zhang, Yongxing and Yang, Donglin and Liao, Renjie},
  title         = {{SymmetricDiffusers}: Learning Discrete Diffusion on Finite Symmetric Groups},
  booktitle     = {International Conference on Learning Representations},
  year          = {2025},
  eprint        = {2410.02942},
  archivePrefix = {arXiv}
}

@inproceedings{softrank2026,
  author        = {He, Sizhuang and Zhang, Yangtian and Zhang, Shiyang and van Dijk, David},
  title         = {Learning Permutation Distributions via Reflected Diffusion on Ranks},
  booktitle     = {International Conference on Machine Learning},
  year          = {2026},
  eprint        = {2603.17353},
  archivePrefix = {arXiv}
}

@inproceedings{qin2025defog,
  author        = {Qin, Yiming and Madeira, Manuel and Thanou, Dorina and Frossard, Pascal},
  title         = {{DeFoG}: Discrete Flow Matching for Graph Generation},
  booktitle     = {International Conference on Machine Learning},
  year          = {2025},
  eprint        = {2410.04263},
  archivePrefix = {arXiv}
}

@inproceedings{vignac2023digress,
  author        = {Vignac, Clement and Krawczuk, Igor and Siraudin, Antoine and Wang, Bohan and Cevher, Volkan and Frossard, Pascal},
  title         = {{DiGress}: Discrete Denoising Diffusion for Graph Generation},
  booktitle     = {International Conference on Learning Representations},
  year          = {2023},
  eprint        = {2209.14734},
  archivePrefix = {arXiv}
}

@article{cocograph2025,
  author        = {Ruiz-Botella, Manuel and Sales-Pardo, Marta and Guimer{\`a}, Roger},
  title         = {A Collaborative Constrained Graph Diffusion Model for the Generation of Realistic Synthetic Molecules},
  journal       = {Nature Machine Intelligence},
  volume        = {8},
  pages         = {749--763},
  year          = {2026},
  doi           = {10.1038/s42256-026-01229-5},
  eprint        = {2505.16365},
  archivePrefix = {arXiv}
}

@inproceedings{benhamu2025eb,
  author        = {Ben-Hamu, Heli and Gat, Itai and Severo, Daniel and Nolte, Niklas and Karrer, Brian},
  title         = {Accelerated Sampling from Masked Diffusion Models via Entropy Bounded Unmasking},
  booktitle     = {Advances in Neural Information Processing Systems},
  year          = {2025},
  eprint        = {2505.24857},
  archivePrefix = {arXiv}
}

@misc{fmlmplus2026,
  author        = {Agarwal, Manan and Shah, Sheel and Lee, Chanhyuk and Yoo, Jaehoon and Huang, Jerry and Hong, Seunghoon and Raghunathan, Aditi and Kim, Jinwoo and Boffi, Nicholas M.},
  title         = {Posterior Refinement: Few-Step Language Generation via Any-Order Flow Maps},
  year          = {2026},
  eprint        = {2606.24773},
  archivePrefix = {arXiv}
}

@misc{dbtm2026,
  author        = {Tang, Sophia and Wang, Shiyi},
  title         = {Discrete {B}eckmann Transport Models for One-Step Language Modeling and Reasoning},
  year          = {2026},
  eprint        = {2609.15903},
  archivePrefix = {arXiv}
}

@misc{afmlm2026,
  author        = {Lee, Chanhyuk and Kim, Wonjung and Pynadath, Patrick and Yoo, Jaehoon and Hayakawa, Satoshi and Zhang, Ruqi and Kim, Jinwoo and Hong, Seunghoon},
  title         = {Asynchronous Flow Map Language Models},
  year          = {2026},
  eprint        = {2610.42018},
  archivePrefix = {arXiv}
}

@inproceedings{cdd2025,
  author        = {Cardei, Michael and Christopher, Jacob K. and Hartvigsen, Thomas and Kailkhura, Bhavya and Fioretto, Ferdinando},
  title         = {Constrained Discrete Diffusion},
  booktitle     = {Advances in Neural Information Processing Systems},
  year          = {2025},
  eprint        = {2503.09790},
  archivePrefix = {arXiv}
}

@article{polykovskiy2020moses,
  author        = {Polykovskiy, Daniil and Zhebrak, Alexander and Sanchez-Lengeling, Benjamin and Golovanov, Sergey and Tatanov, Oktai and Belyaev, Stanislav and Kurbanov, Rauf and Artamonov, Aleksey and Aladinskiy, Vladimir and Veselov, Mark and Kadurin, Artur and Johansson, Simon and Chen, Hongming and Nikolenko, Sergey and Aspuru-Guzik, Al{\'a}n and Zhavoronkov, Alex},
  title         = {Molecular Sets ({MOSES}): A Benchmarking Platform for Molecular Generation Models},
  journal       = {Frontiers in Pharmacology},
  volume        = {11},
  pages         = {565644},
  year          = {2020},
  doi           = {10.3389/fphar.2020.565644},
  eprint        = {1811.12823},
  archivePrefix = {arXiv}
}

@article{ramakrishnan2014qm9,
  author        = {Ramakrishnan, Raghunathan and Dral, Pavlo O. and Rupp, Matthias and von Lilienfeld, O. Anatole},
  title         = {Quantum Chemistry Structures and Properties of 134 Kilo Molecules},
  journal       = {Scientific Data},
  volume        = {1},
  pages         = {140022},
  year          = {2014},
  doi           = {10.1038/sdata.2014.22}
}

@misc{permflow2026,
  author        = {Min, Yimeng and Gomes, Carla P.},
  title         = {Learning Unbiased Permutations via Flow Matching},
  year          = {2026},
  eprint        = {2605.16755},
  archivePrefix = {arXiv}
}

@article{maurer1973,
  author        = {Maurer, Stephen B.},
  title         = {Matroid Basis Graphs. {I}},
  journal       = {Journal of Combinatorial Theory, Series B},
  volume        = {14},
  number        = {3},
  pages         = {216--240},
  year          = {1973},
  doi           = {10.1016/0095-8956(73)90005-1}
}

@article{csiszar1975,
  author        = {Csisz{\'a}r, I.},
  title         = {{$I$}-Divergence Geometry of Probability Distributions and Minimization Problems},
  journal       = {The Annals of Probability},
  volume        = {3},
  number        = {1},
  pages         = {146--158},
  year          = {1975},
  doi           = {10.1214/aop/1176996454}
}

@article{jaynes1957,
  author        = {Jaynes, E. T.},
  title         = {Information Theory and Statistical Mechanics},
  journal       = {Physical Review},
  volume        = {106},
  number        = {4},
  pages         = {620--630},
  year          = {1957},
  doi           = {10.1103/PhysRev.106.620}
}

@article{valiant1979,
  author        = {Valiant, L. G.},
  title         = {The Complexity of Computing the Permanent},
  journal       = {Theoretical Computer Science},
  volume        = {8},
  number        = {2},
  pages         = {189--201},
  year          = {1979},
  doi           = {10.1016/0304-3975(79)90044-6}
}

@misc{lavenant2025,
  author        = {Lavenant, Hugo and Zanella, Giacomo},
  title         = {Error Bounds and Optimal Schedules for Masked Diffusions with Factorized Approximations},
  year          = {2025},
  eprint        = {2510.25544},
  archivePrefix = {arXiv}
}

@inproceedings{parallelbench2025,
  author        = {Kang, Wonjun and Galim, Kevin and Oh, Seunghyuk and Lee, Minjae and Zeng, Yuchen and Zhang, Shuibai and Hooper, Coleman and Hu, Yuezhou and Koo, Hyung Il and Cho, Nam Ik and Lee, Kangwook},
  title         = {{ParallelBench}: Understanding the Trade-offs of Parallel Decoding in Diffusion {LLMs}},
  booktitle     = {International Conference on Learning Representations},
  year          = {2026},
  eprint        = {2510.04767},
  archivePrefix = {arXiv}
}

@misc{chencongli2025,
  author        = {Chen, Sitan and Cong, Kevin and Li, Jerry},
  title         = {Optimal Inference Schedules for Masked Diffusion Models},
  year          = {2025},
  eprint        = {2511.04647},
  archivePrefix = {arXiv}
}

@inproceedings{licai2025,
  author        = {Li, Gen and Cai, Changxiao},
  title         = {Breaking {AR}'s Sampling Bottleneck: Provable Acceleration via Diffusion Language Models},
  booktitle     = {Advances in Neural Information Processing Systems},
  year          = {2025},
  eprint        = {2505.21400},
  archivePrefix = {arXiv}
}

@misc{copuladiffusion2024,
  author        = {Liu, Anji and Broadrick, Oliver and Niepert, Mathias and Van den Broeck, Guy},
  title         = {Discrete Copula Diffusion},
  year          = {2024},
  eprint        = {2410.01949},
  archivePrefix = {arXiv}
}

@article{weininger1988smiles,
  author        = {Weininger, David},
  title         = {{SMILES}, a Chemical Language and Information System. 1. Introduction to Methodology and Encoding Rules},
  journal       = {Journal of Chemical Information and Computer Sciences},
  volume        = {28},
  number        = {1},
  pages         = {31--36},
  year          = {1988},
  doi           = {10.1021/ci00057a005}
}

@article{roos2026cfm,
  title={Categorical Flow Maps},
  author={Roos, Daan and Davis, Oscar and Eijkelboom, Floor and Bronstein, Michael and Welling, Max and Ceylan, {\.I}smail {\.I}lkan and Ambrogioni, Luca and van de Meent, Jan-Willem},
  journal={arXiv preprint arXiv:2602.12233},
  year={2026}
}

@inproceedings{park2026pairflow,
  title={PairFlow: Closed-Form Source-Target Coupling for Few-Step Generation in Discrete Flow Models},
  author={Park, Mingue and Hwang, Jisung and Yoo, Seungwoo and Yeo, Kyeongmin and Sung, Minhyuk},
  booktitle={International Conference on Learning Representations},
  year={2026}
}

@inproceedings{jo2022gdss,
  author    = {Jo, Jaehyeong and Lee, Seul and Hwang, Sung Ju},
  title     = {Score-based Generative Modeling of Graphs via the System of Stochastic Differential Equations},
  booktitle = {International Conference on Machine Learning},
  year      = {2022}
}

@inproceedings{jo2024grum,
  author    = {Jo, Jaehyeong and Kim, Dongki and Hwang, Sung Ju},
  title     = {Graph Generation with Diffusion Mixture},
  booktitle = {International Conference on Machine Learning},
  year      = {2024}
}

@article{siraudin2024cometh,
  author  = {Siraudin, Antoine and Malliaros, Fragkiskos D. and Morris, Christopher},
  title   = {Cometh: A Continuous-Time Discrete-State Graph Diffusion Model},
  journal = {arXiv preprint arXiv:2406.06449},
  year    = {2024}
}

@inproceedings{jin2017wln,
  title={Predicting Organic Reaction Outcomes with {W}eisfeiler-{L}ehman Network},
  author={Jin, Wengong and Coley, Connor W. and Barzilay, Regina and Jaakkola, Tommi},
  booktitle={Advances in Neural Information Processing Systems},
  year={2017}
}

@article{schwaller2019moltransformer,
  title={Molecular {T}ransformer: A Model for Uncertainty-Calibrated Chemical Reaction Prediction},
  author={Schwaller, Philippe and Laino, Teodoro and Gaudin, Th{\'e}ophile and Bolgar, Peter and Hunter, Christopher A. and Bekas, Costas and Lee, Alpha A.},
  journal={ACS Central Science},
  volume={5},
  number={9},
  pages={1572--1583},
  year={2019}
}

@article{sacha2021megan,
  title={Molecule Edit Graph Attention Network: Modeling Chemical Reactions as Sequences of Graph Edits},
  author={Sacha, Miko{\l}aj and B{\l}a{\.z}, Miko{\l}aj and Byrski, Piotr and D{\k{a}}browski-Tuma{\'n}ski, Pawe{\l} and Chromi{\'n}ski, Miko{\l}aj and Loska, Rafa{\l} and W{\l}odarczyk-Pruszy{\'n}ski, Pawe{\l} and Jastrz{\k{e}}bski, Stanis{\l}aw},
  journal={Journal of Chemical Information and Modeling},
  volume={61},
  number={7},
  pages={3273--3284},
  year={2021}
}

@article{xuanvu2026maelle,
  title={Mechanistic Reaction Prediction via Discrete Flow Matching on Graph-Structured Electron Occupation},
  author={Xuan-Vu, Nguyen and Susanu, Octavian and Armstrong, Daniel and Schwaller, Philippe},
  journal={arXiv preprint arXiv:2608.27429},
  year={2026}
}

@article{escrig2026npf,
  title={Neural {P}etri Flows for Chemical Reactions},
  author={Escrig Molina, Jose Eduardo and Probst, Daniel},
  journal={arXiv preprint arXiv:2610.08750},
  year={2026}
}

@inproceedings{bergmeister2024hspectre,
  title={Efficient and Scalable Graph Generation through Iterative Local Expansion},
  author={Bergmeister, Andreas and Martinkus, Karolis and Perraudin, Nathana{\"e}l and Wattenhofer, Roger},
  booktitle={International Conference on Learning Representations},
  year={2024}
}

@inproceedings{madeira2024construct,
  title     = {Generative Modelling of Structurally Constrained Graphs},
  author    = {Madeira, Manuel and Vignac, Cl{\'e}ment and Thanou, Dorina and Frossard, Pascal},
  booktitle = {Advances in Neural Information Processing Systems},
  year      = {2024}
}

@inproceedings{kapur2025tree,
  title     = {Diffusion On Syntax Trees For Program Synthesis},
  author    = {Kapur, Shreyas and Jenner, Erik and Russell, Stuart},
  booktitle = {International Conference on Learning Representations},
  year      = {2025}
}

@article{tu2022graph2smiles,
  title   = {Permutation Invariant Graph-to-Sequence Model for Template-Free Retrosynthesis and Reaction Prediction},
  author  = {Tu, Zhengkai and Coley, Connor W.},
  journal = {Journal of Chemical Information and Modeling},
  volume  = {62},
  number  = {15},
  pages   = {3503--3513},
  year    = {2022}
}

@article{lecun1998mnist,
  title   = {Gradient-based learning applied to document recognition},
  author  = {LeCun, Yann and Bottou, L{\'e}on and Bengio, Yoshua and Haffner, Patrick},
  journal = {Proceedings of the IEEE},
  volume  = {86},
  number  = {11},
  pages   = {2278--2324},
  year    = {1998}
}

@article{chang2015shapenet,
  title={{ShapeNet}: An Information-Rich {3D} Model Repository},
  author={Chang, Angel X. and Funkhouser, Thomas and Guibas, Leonidas and Hanrahan, Pat and Huang, Qixing and Li, Zimo and Savarese, Silvio and Savva, Manolis and Song, Shuran and Su, Hao and Xiao, Jianxiong and Yi, Li and Yu, Fisher},
  journal={arXiv preprint arXiv:1512.03012},
  year={2015}
}

@inproceedings{wei2025octgpt,
  title={{OctGPT}: Octree-based Multiscale Autoregressive Models for {3D} Shape Generation},
  author={Wei, Si-Tong and Wang, Rui-Huan and Zhou, Chuan-Zhi and Chen, Baoquan and Wang, Peng-Shuai},
  booktitle={ACM SIGGRAPH Conference Papers},
  year={2025}
}

@inproceedings{kusner2017grammar,
  title     = {Grammar Variational Autoencoder},
  author    = {Kusner, Matt J. and Paige, Brooks and Hern{\'a}ndez-Lobato, Jos{\'e} Miguel},
  booktitle = {International Conference on Machine Learning},
  year      = {2017}
}

@inproceedings{yin2017syntactic,
  title     = {A Syntactic Neural Model for General-Purpose Code Generation},
  author    = {Yin, Pengcheng and Neubig, Graham},
  booktitle = {Annual Meeting of the Association for Computational Linguistics},
  year      = {2017}
}

@inproceedings{jin2018jtvae,
  title     = {Junction Tree Variational Autoencoder for Molecular Graph Generation},
  author    = {Jin, Wengong and Barzilay, Regina and Jaakkola, Tommi},
  booktitle = {International Conference on Machine Learning},
  year      = {2018}
}

@inproceedings{stern2019insertion,
  title     = {Insertion Transformer: Flexible Sequence Generation via Insertion Operations},
  author    = {Stern, Mitchell and Chan, William and Kiros, Jamie and Uszkoreit, Jakob},
  booktitle = {International Conference on Machine Learning},
  year      = {2019}
}

@inproceedings{gu2019levenshtein,
  title     = {Levenshtein Transformer},
  author    = {Gu, Jiatao and Wang, Changhan and Zhao, Junbo},
  booktitle = {Advances in Neural Information Processing Systems},
  year      = {2019}
}

@misc{azangulov2025punt,
  author        = {Azangulov, Iskander and Pandeva, Teodora and Prasad, Niranjani and Zazo, Javier and Karmalkar, Sushrut},
  title         = {Parallel Sampling from Masked Diffusion Models via Conditional Independence Testing},
  year          = {2025},
  eprint        = {2510.21961},
  archivePrefix = {arXiv}
}

@inproceedings{bansal2025adjust,
  title     = {Enabling Approximate Joint Sampling in Diffusion {LM}s},
  author    = {Bansal, Parikshit and Sanghavi, Sujay},
  booktitle = {Advances in Neural Information Processing Systems},
  year      = {2026}
}

@misc{ringel2026demask,
  author        = {Ringel, Liran and Ali, Ameen and Romano, Yaniv},
  title         = {Dependency-Guided Parallel Decoding in Discrete Diffusion Language Models},
  year          = {2026},
  eprint        = {2604.02560},
  archivePrefix = {arXiv}
}

@book{tunstall2022nlp,
  title={Natural Language Processing with Transformers},
  author={Tunstall, Lewis and von Werra, Leandro and Wolf, Thomas},
  publisher={O'Reilly Media},
  year={2022}
}

@article{chen2021codex,
  title={Evaluating Large Language Models Trained on Code},
  author={Chen, Mark and Tworek, Jerry and Jun, Heewoo and Yuan, Qiming and Pinto, Henrique Ponde de Oliveira and Kaplan, Jared and Edwards, Harri and Burda, Yuri and Joseph, Nicholas and Brockman, Greg and others},
  journal={arXiv preprint arXiv:2107.03374},
  year={2021}
}

@article{rojas2025diffuse,
  title={Diffuse everything: Multimodal diffusion models on arbitrary state spaces},
  author={Rojas, Kevin and Zhu, Yuchen and Zhu, Sichen and Ye, Felix X-F and Tao, Molei},
  journal={ICML},
  year={2025}
}

@inproceedings{kim2026any,
  title={Any-order flexible length masked diffusion},
  author={Kim, Jaeyeon and Kit, Lee and Domingo i Enrich, Carles and Du, Yilun and Kakade, Sham and Ngotiaoco, Timothy and Chen, Sitan and Albergo, Michael},
  booktitle={International Conference on Learning Representations},
  volume={2026},
  pages={40151--40183},
  year={2026}
}

@article{rojas2026variable,
  title={Variable Length Diffuse Everything: Arbitrary Length Generative Modeling on Arbitrary State Spaces},
  author={Rojas, Kevin and Ye, Felix X-F and Tao, Molei},
  journal={arXiv preprint arXiv:2611.23684},
  year={2026}
}

@article{jeon2026vgb,
  title={VGB for Masked Diffusion Model: Efficient Test-time Scaling for Reward Satisfaction and Sample Editing},
  author={Jeon, Kijung and Vuong, Thuy-Duong and Tao, Molei},
  journal={NeurIPS},
  year={2026}
}

@article{wang2025remasking,
  title={Remasking discrete diffusion models with inference-time scaling},
  author={Wang, Guanghan and Schiff, Yair and Sahoo, Subham and Kuleshov, Volodymyr},
  journal={NeurIPS},
  year={2025}
}

@inproceedings{shi2024md4,
  title={Simplified and Generalized Masked Diffusion for Discrete Data},
  author={Shi, Jiaxin and Han, Kehang and Wang, Zhe and Doucet, Arnaud and Titsias, Michalis K.},
  booktitle={Advances in Neural Information Processing Systems},
  year={2024}
}

@inproceedings{ou2025radd,
  title={Your Absorbing Discrete Diffusion Secretly Models the Conditional Distributions of Clean Data},
  author={Ou, Jingyang and Nie, Shen and Xue, Kaiwen and Zhu, Fengqi and Sun, Jiacheng and Li, Zhenguo and Li, Chongxuan},
  booktitle={International Conference on Learning Representations},
  year={2025}
}

@article{samet1984quadtree,
  title={The Quadtree and Related Hierarchical Data Structures},
  author={Samet, Hanan},
  journal={ACM Computing Surveys},
  volume={16},
  number={2},
  pages={187--260},
  year={1984}
}
\clearpage
\appendix
\DeclareRobustCommand{\proofref}[1]{}
\DeclareRobustCommand{\proofrefmore}[2]{}
\onecolumn\flushbottom
\setlength{\parskip}{3pt}
\setlength{\intextsep}{6pt plus 1pt minus 1pt}
\makeatletter\def\addcontentsline#1#2#3{\addtocontents{#1}{\protect\contentsline{#2}{#3}{\thepage}{\@currentHref}}}\makeatother%
\startcontents[appendix]
\section*{Appendix Contents}
{\small\printcontents[appendix]{l}{1}{\setcounter{tocdepth}{2}}}
\vspace{6pt}\hrule\vspace{4pt}
\section{Relationship to Existing Discrete Flows}
\label{app:editflows}
This section relates the shortest-path flow of \cref{thm:shortest} to coordinate-wise discrete flow matching and to Edit Flows, first with the string alignments of the original construction and then without them.

\subsection{Coordinate-wise discrete flow matching}
\begin{proposition}[Hamming graph]
\label{prop:hamming}
Let $\C=V^n$ with the replacement of one token as elementary operation, and let $x_0,x_1$ differ in $d$ positions. With a uniform choice among the neighbors one step closer to the target, the flow of Theorem~\ref{thm:shortest} sets each differing position to its target token independently at rate $h_t$, and its conditional marginal is the product over positions of $(1-\kappa_t)\delta_{x_0^i}+\kappa_t\delta_{x_1^i}$.
\end{proposition}
\begin{proof}
The distance is the Hamming distance, and the neighbors of $x$ one step closer to $x_1$ are the $d(x,x_1)$ states that set one differing position to its target. With $a=1/d(x,x_1)$ on them, the rate~\eqref{eq:shortestrate} is $h_t$ for each such step and zero otherwise. This choice also induces the uniform distribution over shortest paths, since each ordering of the $d$ replacements has probability $1/d!$. A shortest path sets the differing positions in some order, so $N(x,x_1)=d(x,x_1)!$. For a state $x$ on a shortest path with $j$ positions set, $N(x_0,x)N(x,x_1)/N(x_0,x_1)=j!(d-j)!/d!$, so~\eqref{eq:shortestmarginal} gives $\kappa_t^j(1-\kappa_t)^{d-j}$, the product law.
\end{proof}
\noindent This is the mixture path of discrete flow matching \citep{gat2024dfm,campbell2024dfm}, and masked diffusion when the source is the all-mask sequence.

\subsection{Edit Flows through string alignments}
Edit Flows \citep{havasi2025editflows} constructs its conditional process on aligned sequences. Given a source and a target string, an alignment introduces blanks so that each differing column is an insertion, a deletion or a substitution, and each column independently takes its target symbol with probability $\kappa_t$.

In our framework, the differing columns are the sites of an alignment, and the edit at a site sets its column to the target symbol. Removing the blanks can map different aligned states to the same string, so the string does not determine the applied flags. Edit Flows thus marginalizes the alignment and predicts rates on strings, and the simultaneous edits of its sampler are a first-order approximation (\cref{thm:aux}(a)). \Cref{prop:recovery} recovers its conditional path, marginal rates and training objective as a special case.

\subsection{A shortest-path flow directly on strings}
\label{app:alignmentfree}
\Cref{thm:shortest} also applies directly to the graph of strings connected by the insertion, deletion and substitution of one token, whose distance is the Levenshtein distance. With $a$ uniform on the neighboring strings one edit closer to the target, it gives a conditional flow on strings with no blank token, no aligned space and no auxiliary coordinate, and its path is drawn step by step from distances alone. This path differs from that of Edit Flows, which follows the columns of one sampled alignment.

\section{Algorithms}
\label{app:algs}
\Cref{alg:optrain,alg:opsample} give training and sampling with predicted rates (\cref{sec:ops}), and \cref{alg:training,alg:sampling} give training and sampling with an explicit alignment (\cref{sec:joint}).

\begin{algorithm}[H]
\caption{Training with a declared operation set}
\label{alg:optrain}
\begin{algorithmic}[1]
\REQUIRE Coupling $\pi$, scheduler $\kappa$, distribution $a$, learning rate $\eta$
\REPEAT
\STATE Draw $(x_0,x_1)\sim\pi$ and $t\sim U[0,1]$; $d\gets d(x_0,x_1)$
\STATE Draw $J\sim\mathrm{Binomial}(d,\kappa_t)$
\STATE $x\gets x_0$; repeat $J$ times: $x\gets x'\sim a(\cdot\mid x,x_1)$
\STATE $u^\star(x')\gets h_t\,(d-J)\,a(x'\mid x,x_1)$ \COMMENT{\eqref{eq:shortestrate}}
\STATE $\mathcal L\gets\sum_{x'}\big[u_\theta(x'\mid x,t)-u^\star(x')\log u_\theta(x'\mid x,t)\big]$ \COMMENT{\eqref{eq:oplossmain}}
\STATE $\theta\gets\theta-\eta\,\nabla_\theta\mathcal L$
\UNTIL{converged}
\end{algorithmic}
\end{algorithm}

\begin{algorithm}[H]
\caption{Sampling with a declared operation set}
\label{alg:opsample}
\begin{algorithmic}[1]
\REQUIRE Source state $x\sim p_0$, number of steps $K$
\FOR{$k=0,\ldots,K-1$}
\STATE $t\gets k/K$
\STATE $A\gets\{o:\ o\text{ is available at the current state }x\}$
\STATE $b_o\sim\mathrm{Bernoulli}\bigl(\min\{1,\,u_\theta(o(x)\mid x,t)/K\}\bigr)$ for all $o\in A$
\FOR{$o\in A$ with $b_o=1$, in random order}
\STATE \textbf{if} $o$ is available at $x$ \textbf{then} $x\gets o(x)$
\ENDFOR
\ENDFOR
\STATE \textbf{return} $x$
\end{algorithmic}
\end{algorithm}

\begin{algorithm}[H]
\caption{Training with an explicit alignment}
\label{alg:training}
\begin{algorithmic}[1]
\REQUIRE Coupling $\pi$, alignment with sites $I$ and labels $\tau_i$, scheduler $\kappa$, learning rate $\eta$
\REPEAT
\STATE Draw $(x_0,x_1)\sim\pi$, task input $c$, and $t\sim U[0,1]$
\STATE Put each site of $I$ in $S$ with probability $\kappa_t$
\STATE $x_t\gets\phi_S(x_0,x_1)$
\STATE $q\gets q_\theta(\cdot\mid x_t,\ind_S,c)$
\STATE $\mathcal L\gets-\sum_{i\notin S}\log q_i(\tau_i(x_1))$ \COMMENT{\eqref{eq:loss}}
\STATE $\theta\gets\theta-\eta\,\nabla_\theta\mathcal L$
\UNTIL{converged}
\end{algorithmic}
\end{algorithm}

\begin{algorithm}[!hb]
\caption{Sampling with a constrained decoder}
\label{alg:sampling}
\begin{algorithmic}[1]
\REQUIRE Task input $c$, number of steps $K$, valid source $x$, $\mathrm{mode}\in\{\mathrm{sample},\mathrm{solve}\}$, admissible labels $C_k$
\STATE $S\gets\varnothing$
\FOR{$k=0,\ldots,K-1$}
\STATE $q\gets q_\theta(\cdot\mid x,S,c)$
\STATE $r\gets |I\setminus S|$, $b\gets\lceil r/(K-k)\rceil$
\IF{$\mathrm{mode}=\mathrm{sample}$}
\STATE Draw $b$ pending sites $B$ uniformly
\STATE $y_B\sim r_k(y_B)\propto\ind_{C_k}(y_B)\prod_{i\in B}q_i(y_i)$
\ELSE
\STATE $y\gets\arg\max_{y\in C_k}\prod_{i\notin S}q_i(y_i)$
\STATE $B\gets$ the $b$ sites $i\notin S$ with the largest $q_i(y_i)$
\ENDIF
\FOR{$p\in B$}
\STATE Apply the edit at site $p$ with its selected label $y(p)$
\STATE $S\gets S\cup\{p\}$
\ENDFOR
\ENDFOR
\RETURN $x$
\end{algorithmic}
\end{algorithm}

\paragraph{Decoders.} The network predicts a label distribution $q_{\theta,i}$ for each pending site, and a decoder returns jointly admissible labels for the sites selected at the step (\cref{alg:sampling}). \Cref{thm:error}(iii) analyzes the decoder that samples from $r_k(y)\propto\ind_{C_k}(y)\prod_iq_{\theta,i}(y_i)$. The decoders of the experiments are specific to each task. For permutations, the decoder draws the labels sequentially without replacement. For Sudoku, it solves an assignment problem within each row, which returns the most likely admissible labels and not a sample; the in-place setting first normalizes the predictions over rows, columns and boxes, and in the published setting a confidence threshold determines the number of sites committed at each step (\cref{app:sudoku}). For molecules, it solves an integer programme. For spanning trees, it samples the maximum-entropy law with the predicted edge marginals (\cref{prop:maxent}).

\section{Shortest-Path Flows}
\label{app:proofs}
We use the finite simple operation graph $G$ defined in Section~\ref{sec:background}. A path is a sequence of adjacent vertices, and parallel descriptions of an edit do not multiply its path count. The coupling is supported on endpoint pairs joined by a path. The scheduler is absolutely continuous with $\kappa_t<1$ for $t<1$; statements about rates hold almost everywhere. These conditions make the independent jump times atomless and the displayed hazards well defined. Write $h_t=\kappa'_t/(1-\kappa_t)$.

\subsection{Proof of Theorem~\ref{thm:shortest}}
\label{app:shortest}
{\renewcommand{\thetheorem}{\ref{thm:shortest}}
\begin{theorem}[Shortest-path conditional flow, full statement]
Let $a(\cdot\mid x,x_1)$ be any distribution on the neighbors of $x$ that are one step closer to $x_1$; it may also depend on $x_0$. \new{Draw $(x_0,x_1)\sim\pi$ with $d=d(x_0,x_1)$, a shortest path $\Gamma_0=x_0$, $\Gamma_{k+1}\sim a(\cdot\mid\Gamma_k,x_1)$ for $k<d$, and independently jump times $\tau_1,\dots,\tau_d$ i.i.d.\ with the scheduler $\kappa$ as CDF. Set $J_t=|\{i:\tau_i\le t\}|$ and $X_t=\Gamma_{J_t}$.}
\par\noindent\textup{(a)} \emph{Rate.} Conditional on the endpoints, $X_t$ is Markov with rate
\begin{equation}
 u_t(x'\mid x;x_1)=h_t\,d(x,x_1)\,a(x'\mid x,x_1)
\tag{\ref{eq:shortestrate}}
\end{equation}
and zero for all other $x'\neq x$.
\par\noindent\textup{(b)} \emph{Pace.} For every $a$, \new{$J_t\sim\mathrm{Binomial}(d,\kappa_t)$} and $\E[d(X_t,x_1)\mid x_0,x_1]=(1-\kappa_t)d$.
\par\noindent\textup{(c)} \emph{Converse.} Let a Markov jump process with target $x_1$ move only to neighbors one step closer to $x_1$. If, started from every state $x$ at every time $s<1$, it satisfies $\E[d(X_t,x_1)\mid X_s=x]=\frac{1-\kappa_t}{1-\kappa_s}\,d(x,x_1)$ for all $t>s$, then for almost every $t$ its rate is $h_t\,d(x,x_1)\,a_t(x'\mid x,x_1)$ for a distribution $a_t$ on these neighbors, and the construction above has this rate when the step taken at a jump time $t$ is drawn from $a_t$.
\end{theorem}
\addtocounter{theorem}{-1}}
\emph{Full statement of (b).} For every $a$, with $j=d(x_0,x_1)-d(x,x_1)$,
\begin{equation}
 p_t(x\mid x_0,x_1)=\binom dj\kappa_t^j(1-\kappa_t)^{d-j}\,\Prob(\Gamma_j=x\mid x_0,x_1),
\label{eq:generalmarginal}
\end{equation}
and $\E[d(X_t,x_1)\mid x_0,x_1]=(1-\kappa_t)d$.

\begin{proof}
\textbf{(a) The jump chain and its holding times.}
Fix the endpoints. If $m=d(x,x_1)>0$, the possible next states are
\[
 D(x)=\{x':x'\sim x,\ d(x',x_1)=m-1\},
\]
a nonempty set, and $a(\cdot\mid x,x_1)$ is a distribution on it. Each step of $\Gamma$ reduces the distance to $x_1$ by one, so $\Gamma$ reaches $x_1$ after exactly $d$ steps and is a shortest path. By construction the jump chain is Markov and its next-step distribution depends only on the current state and target.

The jump times are independent of the jump chain. Given that $j$ of the $d$ jump times have occurred by time $t$, the remaining $m=d-j$ jump times have the original jump-time law conditioned on exceeding $t$. Their conditional survival probability up to $s>t$ is $(1-\kappa_s)/(1-\kappa_t)$. Consequently the probability of no further jump before $s$ is
\[
 \left(\frac{1-\kappa_s}{1-\kappa_t}\right)^m.
\]
At a differentiability point of $\kappa$, its hazard at $s=t$ is $m h_t$. The previously observed jump times do not change the conditional law of the remaining jump times; the observed path prefix does not change the law of the next step. Multiplying this hazard by $a(x'\mid x,x_1)$ gives~\eqref{eq:shortestrate}. If $m=0$, the state is absorbing. Hence the process is Markov and depends on $x_0$ only through $a$.

\textbf{(b) Step count and expected remaining distance.}
The count $J_t$ of jump times up to $t$ is binomial with mass $\binom dj\kappa_t^j(1-\kappa_t)^{d-j}$ and is independent of $\Gamma$, which gives~\eqref{eq:generalmarginal}; the index $j$ is determined by $x$ because $d(\Gamma_j,x_1)=d-j$. Along every sampled path, $d(X_t,x_1)=d-J_t$, so taking expectations gives $d-d\kappa_t=(1-\kappa_t)d$. With the usual empty-path conventions, the same formulas cover the case $d=0$.

\textbf{(c) The converse.}
The process is a jump process specified by rates $u_t(x'\mid x)$ at every state, supported on $D(x)$, with total rate $\lambda_t(x)=\sum_{x'\in D(x)}u_t(x'\mid x)$ locally integrable in $t$ on $[0,1)$, and the assumption is read on its transition kernel from every state $x$ at every time $s$. Every jump reduces the distance to $x_1$ by exactly one, so $d(x,x_1)-d(X_t,x_1)$ is the number of jumps in $(s,t]$ when $X_s=x$, and the compensator identity gives
\[
 d(x,x_1)-\E[d(X_t,x_1)\mid X_s=x]=\int_s^t\E[\lambda_r(X_r)\mid X_s=x]\,dr .
\]
By assumption the left-hand side is $d(x,x_1)(\kappa_t-\kappa_s)/(1-\kappa_s)$. Dividing by $t-s$ and letting $t\downarrow s$ gives $\lambda_s(x)=h_s\,d(x,x_1)$ at every $s$ that is a differentiability point of $\kappa$ and a Lebesgue point of the rates, hence for almost every $s$; to see that the right-hand side converges to $\lambda_s(x)$, write the integrand as $\sum_y\Prob(X_r=y\mid X_s=x)\lambda_r(y)$: the term $y=x$ has $\Prob(X_r=x\mid X_s=x)\to1$ uniformly on $(s,t]$ as $t\downarrow s$, and for $y\ne x$ the average over $(s,t]$ is at most $\sup_{r\le t}\Prob(X_r=y\mid X_s=x)$ times the average of $\lambda_r(y)$, which converges to the finite value $\lambda_s(y)$ while the supremum tends to zero. Setting $a_s(x'\mid x,x_1)=u_s(x'\mid x)/\lambda_s(x)$ for $x\neq x_1$, and arbitrarily where $\lambda_s(x)=0$, gives the claimed form. In the forward direction the same identity, applied to the rate of part (a) restarted at $(s,x)$, gives the decay $\frac{1-\kappa_t}{1-\kappa_s}d(x,x_1)$ by part (b) with the scheduler $(\kappa_u-\kappa_s)/(1-\kappa_s)$. Finally, let the step taken at a jump time $t$ be drawn from $a_t(\cdot\mid x,x_1)$, with $x$ the state just before $t$. The jump times are as in part (a), so with $m$ remaining jump times the hazard at $t$ is $m\,h_t$ and $m=d(x,x_1)$; the step depends on the past only through $x$ and $t$. The process is therefore Markov with rate $h_t\,d(x,x_1)\,a_t(x'\mid x,x_1)$. The binomial step count and the expected distance of part (b) hold without change. The path now depends on the jump times, so in~\eqref{eq:generalmarginal} the factor $\Prob(\Gamma_j=x\mid x_0,x_1)$ becomes $\Prob(\Gamma_j=x\mid J_t=j,x_0,x_1)$.
\end{proof}
\noindent\emph{Directed operation graphs.} The three parts use one property of $d(\cdot,x_1)$ only: it is a nonnegative integer that vanishes at $x_1$ alone, and every other state from which $x_1$ can be reached has an admissible operation that lowers it by exactly one; in (c), every state means every such state. Neither symmetry nor the triangle inequality enters their proofs. They therefore hold when the operations are not reversible, with $d(x,x_1)$ the length of a shortest directed path from $x$ to $x_1$.

\noindent\emph{Least intensity.} Part (c) restricts the process to steps that move closer. Without this restriction, for reversible operations, let a Markov jump process on the operation graph with locally integrable rates keep the pace of (c) from every state at every time. A jump changes $d(\cdot,x_1)$ by $-1$, $0$ or $+1$; let $\lambda^-_s(x)$, $\lambda^0_s(x)$ and $\lambda^+_s(x)$ be the total rates of the three kinds of jumps at $x$. The compensator of $d(X_t,x_1)$ is now $\int(\lambda^+_r-\lambda^-_r)(X_r)\,dr$, and the argument of (c) gives $\lambda^-_s(x)-\lambda^+_s(x)=h_s\,d(x,x_1)$ for almost every $s$. Hence
\[
 \lambda^-_s(x)+\lambda^0_s(x)+\lambda^+_s(x)\ \ge\ h_s\,d(x,x_1),
\]
with equality if and only if $\lambda^0_s(x)=\lambda^+_s(x)=0$. The flows of Theorem~\ref{thm:shortest} are therefore exactly the processes that keep the pace of the scheduler with the least jump intensity at every state: moving only closer is a consequence of this optimality and need not be imposed. This is the counterpart on a graph of the velocity of least norm that Riemannian flow matching selects among those that decrease the premetric at the prescribed pace \citep{chen2024rfm}.

\noindent The flows of Theorem~\ref{thm:shortest} have two further properties: with uniform shortest paths, their conditional marginals have a closed form, and with an optimal coupling, they transport $p_0$ to $p_1$ with the fewest jumps.

\begin{proposition}[Uniform shortest paths and transport cost]
\label{prop:transport}
In the setting of Theorem~\ref{thm:shortest}:
\begin{enumerate}
\setlength{\itemsep}{1pt}
\item[(a)] \emph{Uniform shortest paths.} The uniform law on shortest paths is the choice $a(x'\mid x,x_1)=N(x',x_1)/N(x,x_1)$, where $N$ counts shortest paths. For $x$ on a shortest path, with $j=d(x_0,x)$,
\begin{equation}
 p_t(x\mid x_0,x_1)=\binom dj\kappa_t^j(1-\kappa_t)^{d-j}\frac{N(x_0,x)N(x,x_1)}{N(x_0,x_1)},
\label{eq:shortestmarginal}
\end{equation}
and it is zero elsewhere.
\item[(b)] \emph{Fewest jumps.} Conditional paths make exactly $d$ jumps; the marginal Markov process has the one-time marginals of the mixture of conditional processes and makes $\E_\pi d(X_0,X_1)$ jumps in expectation. Every process moving along graph edges and transporting $p_0$ to $p_1$ uses at least $W_1(p_0,p_1)$ expected jumps, with equality here for an optimal coupling.
\end{enumerate}
\end{proposition}
\noindent The marginals~\eqref{eq:shortestmarginal} are the binomial interpolation of \citet{gozlan2014displacement}; we include the proof for completeness.

\begin{proof}
\textbf{(a) Uniform shortest paths.}
Under the uniform law on shortest paths from $x_0$ to $x_1$, fix a prefix ending at $x$ with $m=d(x,x_1)>0$. Every completion of the prefix is a shortest path from $x$ to $x_1$ and all completions have the same probability. Partitioning them by their first edge gives
\[
 N(x,x_1)=\sum_{x'\in D(x)}N(x',x_1),\qquad
 \Prob(\Gamma_{j+1}=x'\mid\Gamma_0,\ldots,\Gamma_j=x)
 =\frac{N(x',x_1)}{N(x,x_1)},
\]
so the uniform law is the construction with $a(x'\mid x,x_1)=N(x',x_1)/N(x,x_1)$. For $x$ lying on a shortest path, let $j=d(x_0,x)$. Concatenating a shortest path from $x_0$ to $x$ and one from $x$ to $x_1$ gives a shortest path from $x_0$ to $x_1$, and every path passing through $x$ has a unique such decomposition. The fraction of shortest paths with $\Gamma_j=x$ is therefore
\[
 \frac{N(x_0,x)N(x,x_1)}{N(x_0,x_1)}.
\]
Substituting into~\eqref{eq:generalmarginal} yields~\eqref{eq:shortestmarginal}. A vertex off all shortest paths is never visited.

\textbf{(b) Jump count, marginalization, and the transport lower bound.}
Every conditional path uses exactly its $d$ edges. Its total jump rate when at $x$ is $h_t d(x,x_1)$, since $a(\cdot\mid x,x_1)$ sums to one. Let $p_t$ be the mixture marginal under $\pi$, and set the averaged rate arbitrarily, for example to zero, at states with $p_t(x)=0$. Averaging the finite conditional forward equations shows that $p_t$ solves the forward equation with rate~\eqref{eq:marginalrate}.

On every compact interval before time one, the rates are bounded by $\operatorname{diam}(G)h_t$ within each relevant component and are integrable in time, so the corresponding time-inhomogeneous Markov chain is well defined there. Its forward equation is a linear system with integrable coefficients and therefore has a unique solution, so the one-time marginals of this chain are $p_t$. Its expected cumulative jump intensity satisfies, by nonnegativity and conditional expectation,
\begin{align*}
 \int_0^1\sum_xp_t(x)\sum_{x'\ne x}\bar u_t(x'\mid x)\,dt
 &=\E_\pi\int_0^1 h_t\,\E[d(X_t,X_1)\mid X_0,X_1]\,dt\\
 &=\E_\pi[d(X_0,X_1)]\int_0^1 h_t(1-\kappa_t)\,dt\\
 &=\E_\pi[d(X_0,X_1)].
\end{align*}
The last equality uses absolute continuity and $\int_0^1\kappa'_t\,dt=1$. Finiteness implies that this chain makes finitely many jumps almost surely up to the endpoint, so it extends to time one. Its endpoint marginal is $p_1$. The compensator identity for a jump count identifies the displayed integral with its expected number of jumps.

Finally, take any process on $G$ whose paths are piecewise constant and move along edges with endpoint marginals $p_0,p_1$. If its number of jumps $J$ is infinite, the desired lower bound is automatic. Otherwise its realized vertex sequence is a path, so $J\geq d(X_0,X_1)$ pathwise. Its endpoint law $\gamma$ is a coupling, whence
\[
 \E J\geq \E_\gamma d(X_0,X_1)
 \geq\inf_{\eta\in\Pi(p_0,p_1)}\E_\eta d(X_0,X_1)
 =W_1(p_0,p_1).
\]
Using a minimizing coupling in our construction makes its expected jump count equal to this lower bound.

\end{proof}

\subsection{Learning and sampling on operation graphs}
\label{app:oplearn}\label{app:operations}
Write $\mathcal D(x,y)=\{z\sim x:d(z,y)=d(x,y)-1\}$ for the neighbors of $x$ that are one step closer to $y$. The rate of Theorem~\ref{thm:shortest}(a) factorizes into a total rate and a distribution over the next operation,
\begin{equation}
 u_t(z\mid x;y)=\lambda_t(x,y)\,a(z\mid x,y),\qquad \lambda_t(x,y)=h_t\,d(x,y),\qquad a(z\mid x,y)\ \text{supported on}\ \mathcal D(x,y),
\label{eq:ratefactor}
\end{equation}
with $a(z\mid x,y)=N(z,y)/N(x,y)$ for uniform shortest paths.
\begin{proposition}[Learning without an alignment]
\label{prop:oplearn}
Let the model predict a rate $u_\theta(z\mid x,t)$ for every neighbor $z$ of $x$, and write $u_\theta(z\mid x,t)=\lambda_\theta(x,t)\,q_\theta(z\mid x,t)$, where $\lambda_\theta(x,t)=\sum_zu_\theta(z\mid x,t)$ is its total rate and $q_\theta(\cdot\mid x,t)$ is its normalized distribution over the neighbors. The Bregman rate-matching loss for $\phi(u)=\sum_zu_z\log u_z$ is, up to a constant,
\begin{equation}
 \mathcal L(\theta)=\E\Big[\lambda_\theta(X_t,t)-\lambda_t\log\lambda_\theta(X_t,t)-\lambda_t\sum_{z}a(z\mid X_t,X_1)\log q_\theta(z\mid X_t,t)\Big],\qquad \lambda_t=h_t\,d(X_t,X_1),
\label{eq:oploss}
\end{equation}
a regression of the total rate plus a cross-entropy on the next operation, and its minimizer is the marginal rate~\eqref{eq:marginalrate}. If $X_t=\Gamma_{J_t}$ is drawn as in Theorem~\ref{thm:shortest} and $J_t<d$, then $-\lambda_t\log q_\theta(\Gamma_{J_t+1}\mid X_t,t)$ is an unbiased estimate of the last term of~\eqref{eq:oploss} given $(X_t,X_1)$ (given $(X_0,X_t,X_1)$ when $a$ depends on $x_0$), and $d(X_t,X_1)=d-J_t$, with the convention that the last term of~\eqref{eq:oploss} is zero when $X_t=X_1$ (then $\lambda_t=0$).
\end{proposition}
\begin{proof}
Substituting $u_\theta=\lambda_\theta q_\theta$ and~\eqref{eq:ratefactor} into~\eqref{eq:oplossmain} gives~\eqref{eq:oploss}, since $q_\theta$ and $a$ each sum to one. At each $(x,t)$, the conditional expected loss is minimized by
\[
 \lambda_\theta^\star(x,t)=\E[\lambda_t\mid X_t=x],\qquad
 q_\theta^\star(z\mid x,t)=\frac{\E[\lambda_t\,a(z\mid x,X_1)\mid X_t=x]}{\E[\lambda_t\mid X_t=x]},
\]
and their product is the marginal rate~\eqref{eq:marginalrate}. When the optimal total rate is zero, the choice of $q_\theta$ is immaterial.

For the estimate, recall that the jump times of Theorem~\ref{thm:shortest} are independent of the path given the endpoints. For $J_t<d$, the next state $\Gamma_{J_t+1}$ therefore has the distribution $a(\cdot\mid X_t,X_1)$, and
\[
 \E\big[-\log q_\theta(\Gamma_{J_t+1}\mid X_t,t)\,\big|\,X_t,X_1\big]=-\sum_za(z\mid X_t,X_1)\log q_\theta(z\mid X_t,t).
\]
Multiplying by $\lambda_t=h_t\,(d-J_t)$ gives an unbiased estimate of the last term of~\eqref{eq:oploss}. If $a$ also depends on $X_0$, the same argument holds conditionally on $X_0$.
\end{proof}
\noindent As written, the loss~\eqref{eq:oploss} evaluates $a(z\mid X_t,X_1)$ for every neighbor $z$, which for uniform shortest paths is the ratio $N(z,X_1)/N(X_t,X_1)$ of shortest-path counts. When these counts are not at hand, the estimator avoids them: it replaces the sum over $z$ with one further step $\Gamma_{J_t+1}$ of the path that produced $X_t$, so training requires only a path sampled according to $a$. When $a$ is uniform on the closer neighbors $\mathcal D(x,y)$, drawing this path requires only the distances that identify them.

\noindent\emph{Finite-time transitions.} Given the target, restarting the process at $X_s$ amounts to applying Theorem~\ref{thm:shortest} with the rescaled scheduler $(\kappa_u-\kappa_s)/(1-\kappa_s)$, $u\ge s$. On a general operation graph, the resulting transition need not decompose into independently activated edits. \Cref{sec:joint} gives a sufficient condition for such a decomposition.

\begin{proposition}[Independent selection and Euler steps are first-order accurate]
\label{prop:firing}
Let $u_t(z\mid x)$ be the rates of a Markov jump process on $\C$, with total rate at most $\Lambda$ at every state and every time of the interval considered.
\begin{enumerate}
\setlength{\itemsep}{1pt}
\item[(a)] \emph{One step.} From $X_s=x$, let every operation $z$ be selected independently with probability $1-\exp(-\int_s^{s+\delta}u_r(z\mid x)\,dr)$, leave the state unchanged if none is selected, apply the selected operation if exactly one is selected, and apply any rule if several are selected. The law of the result is within total variation $(\Lambda\delta)^2$ of the law of $X_{s+\delta}$. If $\sum_z|u_r(z\mid x)-u_s(z\mid x)|\le L\,|r-s|$, the Euler step, which selects with the probabilities $\delta\,u_s(z\mid x)\le1$, is within $(\tfrac32\Lambda^2+\tfrac12L)\,\delta^2$ of the same law.
\item[(b)] \emph{$K$ steps.} Starting from the same initial distribution and under the respective assumptions of (a), over a partition of $[0,1-\epsilon]$ with steps of length at most $\delta$, the law at time $1-\epsilon$ of either scheme is within total variation $C\,(1-\epsilon)\,\delta$ of the law of $X_{1-\epsilon}$, with $C=\Lambda^2$ for the independent selection of (a) and $C=\tfrac32\Lambda^2+\tfrac12L$ for the Euler step.
\end{enumerate}
\end{proposition}
\begin{proof}
\textbf{(a)} Attach to every operation $z$ an independent clock with intensity $u_r(z\mid x)$ on $[s,s+\delta]$. Until its first jump the process started at $x$ has these rates, so it can be run with the same clocks: it stays at $x$ if no clock rings and makes its first jump to $z$ when the clock of $z$ rings first. The two results agree unless at least two clocks ring or the process jumps at least twice. The number of rings and the number of jumps are each dominated by a Poisson variable of mean $\Lambda\delta$, so each event has probability at most $(\Lambda\delta)^2/2$. For the Euler step, write $m_z=\int_s^{s+\delta}u_r(z\mid x)\,dr$. Its selection probabilities differ from those above by
\[
 \sum_z\big|1-e^{-m_z}-\delta\,u_s(z\mid x)\big|\le\sum_z\tfrac12m_z^2+\int_s^{s+\delta}\sum_z|u_r(z\mid x)-u_s(z\mid x)|\,dr\le\tfrac12(\Lambda\delta)^2+\tfrac12L\delta^2,
\]
which bounds the total variation between the two sets of independent selections.

\textbf{(b)} A Markov kernel does not increase total variation, so the error at time $1-\epsilon$ is at most the sum of the one-step errors. With steps $\delta_k\le\delta$,
\[
 \sum_kC\,\delta_k^2\le C\,\delta\sum_k\delta_k=C\,(1-\epsilon)\,\delta.\qedhere
\]
\end{proof}
\noindent The bound is stated on $[0,1-\epsilon]$ because $h_t$ may diverge as $t\to1$. Edit Flows and our rate-based samplers use Euler steps. Their error has one source: even when the selected edits commute, applying one edit can change the rates of the others.

\label{app:beyond}An alignment removes this error. With an explicit alignment and known labels, independent activation gives the exact conditional transition at any step size (Theorem~\ref{thm:placing}(c)), and Theorem~\ref{thm:error} quantifies the error introduced by predicting the labels. Not every pair of objects admits an alignment, however. Consider $\C=\{0,1,2\}$ with unit increments and decrements. An alignment of $(0,2)$ in the sense of Definition~\ref{def:system} would require edits $P_i$ and $P_j$ with $P_i0=1$ and $P_j1=2$. Idempotence gives $P_i1=1$, and $P_j0\in\{0,1\}$, so $P_iP_j0=1$, which contradicts $P_jP_i0=2$. The same argument applies whenever the shortest paths from $x$ to $y$ form a single path of length at least two. For such pairs, the flow of Theorem~\ref{thm:shortest} with the rate-based sampler remains available. The next section treats the pairs that admit an alignment.

\section{Alignments and Parallel Sampling}
\label{app:alignments}
\subsection{Proof of Theorem~\ref{thm:placing}}
\label{app:placing}
{\renewcommand{\thetheorem}{\ref{thm:placing}}
\begin{theorem}[Exact conditional sampling with an alignment, full statement]

Let $(I,P)$ be an alignment of $x_0$ and $x_1$. Activate each site independently with probability $\kappa_t$: let the $T_i$ be independent activation times with $\Prob(T_i\le t)=\kappa_t$, and set $S_t=\{i:T_i\leq t\}$, $X_t=\phi_{S_t}(x_0,x_1)$.
\begin{enumerate}
\setlength{\itemsep}{1pt}
\item[(a)] Every ordering of $I$ traces a shortest path after unchanged states are omitted; exactly $d(x_0,x_1)$ edits change the state.
\item[(b)] Conditional on the endpoints, $(X_t,S_t)$ is a continuous-time Markov chain on $\C\times\{0,1\}^I$. Its only transitions apply the edit at a pending site $i$, each at rate $h_t$.
\item[(c)] For $s<t$, given $(X_s,S_s)$ and the endpoints, independently apply the edit at each $i\notin S_s$ with probability $(\kappa_t-\kappa_s)/(1-\kappa_s)$, in any order. This gives exactly the conditional law of $(X_t,S_t)$.
\item[(d)] Suppose the alignments share $I$ and are \emph{local}: $P_i^y(z)=F_i(z,\tau_i(y))$ for labels $\tau_i(y)$ in finite sets. The marginal Markov process on $\C\times\{0,1\}^I$ applies the edit at site $i\notin S$ with label $v$ at rate
\begin{equation}
 \bar u_t(i,v\mid z,S)=h_t\Prob(\tau_i(X_1)=v\mid z,S).
\label{eq:placingrate}
\end{equation}
This rate is learned with a cross-entropy loss on the label of each site (Proposition~\ref{prop:objective}).
\end{enumerate}
\end{theorem}
\addtocounter{theorem}{-1}}
\begin{proof}
\textbf{(a) Path length.}
Adjacent interchanges of maps in a word preserve its value by (P1), and (P2) deletes repeated sites, so $\phi_S$ depends only on $S$. By (P3), every state-changing edit is an edge of $G$ and lowers distance to $x_1$ by exactly one. By (P4), a word containing all sites ends at $x_1$. Telescoping distances shows that exactly $d(x_0,x_1)$ of its edits change the state. Removing the other edits gives a shortest path.

\textbf{(b) Conditional rates.}
Fix the endpoints. The augmented states $(\phi_S,S)$, $S\subseteq I$, form the hypercube of the flags, with one edge towards more flags for each pending site; an edit with $P_iz=z$ still sets its flag. By (P4) the target is $(x_1,I)$, at distance $|I\setminus S|$, and Theorem~\ref{thm:shortest} applies to directed graphs (Appendix~\ref{app:shortest}). With $a$ uniform on the pending sites, it gives each pending site the rate
\[
 h_t\,|I\setminus S|\cdot\frac{1}{|I\setminus S|}=h_t,
\]
as on the Hamming graph (Proposition~\ref{prop:hamming}). A uniformly random order of the sites with independent ordered jump times assigns each site an independent activation time with CDF $\kappa$, so this flow is the process $(X_t,S_t)$. The argument uses (P1) and (P4) only, so it also covers the columns of list-valued children of a syntax tree.

\textbf{(c) Exact parallel transition.}
For $i\notin S_s$,
\[
 \Prob(T_i\leq t\mid T_i>s)=\frac{\kappa_t-\kappa_s}{1-\kappa_s}.
\]
Conditional on the endpoints and $(X_s,S_s)$, the activation times of the pending sites remain independent, each conditioned on $T_i>s$, because the state is determined by the endpoints and $S_s$. Their set is exactly the set of sites activated during $(s,t]$. By (P1), applying this set in any order gives the same state as the chronological order. Its union with $S_s$ gives the flags, proving the joint transition law. If the maps depend only on the target and are valid for each source, conditioning on the source can be dropped, since the law of $(X_t,S_t)$ given $(X_0,X_1,S_s)$ is then a function of $(X_s,S_s,X_1)$ alone in (b) and (c).

\textbf{(d) Marginalization and training.}
For a common site set and local maps, the conditional marked rate for $(i,v)$ is $h_t\ind\{\tau_i(Y)=v\}$ at a pending site. Averaging this rate conditional on $(X_t,S_t)=(z,S)$ gives~\eqref{eq:placingrate}. Summing over labels producing the same next state gives its transition rate. Averaging the finite forward equations shows that these rates define a Markov process with the mixture's one-time marginals (the forward equation is linear with coefficients bounded by $|I|h_t$, integrable before time one, hence uniquely solvable); the mixture of full histories need not itself be Markov. Proposition~\ref{prop:objective} shows that minimizing~\eqref{eq:loss} recovers the label marginals of this rate. The rate of its object-changing transitions is the conditional expectation of the conditional one and the one-time marginals agree, so by the compensator identity the marginal process makes $\E_\pi d(X_0,X_1)$ object-changing transitions in expectation, by part (a).
\end{proof}

\subsection{Alignments on the original operation graph}
\label{app:tight}
By Theorem~\ref{thm:placing}, every alignment process is the flow of Theorem~\ref{thm:shortest} on the augmented graph, which is the process used in training and sampling. Discarding the flags gives a process on the original graph. We now characterize when this process happens to be a flow of Theorem~\ref{thm:shortest} on the original graph as well.

Let $(I,P)$ be an alignment of $x_0$ and $x_1$. A site with $P_ix_0=x_0$ never changes the state, because $P_i\phi_S=\phi_S$ follows from $P_ix_0=x_0$ by (P1); we remove such sites, which changes neither $X_t$ nor $d(x_0,x_1)$. Call the alignment \emph{tight} if the number of remaining sites is $d(x_0,x_1)$.
\begin{proposition}[Alignments and the family of Theorem~\ref{thm:shortest}]
\label{prop:tight}
Let $X_t=\phi_{S_t}(x_0,x_1)$ be the path of Theorem~\ref{thm:placing}.
\begin{enumerate}
\setlength{\itemsep}{1pt}
\item[(a)] $\E[d(X_t,x_1)\mid x_0,x_1]\le(1-\kappa_t)\,d(x_0,x_1)$ for all $t$, with equality for some $t$ with $0<\kappa_t<1$ if and only if the alignment is tight.
\item[(b)] If the alignment is tight, every pending site changes the state, $d(X_t,x_1)$ is the number of pending sites, and $X_t$ has the one-time marginals~\eqref{eq:generalmarginal} of Theorem~\ref{thm:shortest} with $a(x'\mid x,x_1)=\Prob(\Gamma_{j+1}=x'\mid\Gamma_j=x)$, $j=d(x_0,x)$, where $\Gamma$ applies the edits in a uniformly random order. Moreover $S\mapsto\phi_S$ is injective and the two processes have the same law.
\end{enumerate}
\end{proposition}
\begin{proof}
Let $k=|I|$ after the removal. By (P1), if $P_i\phi_S=\phi_S$ then $P_i\phi_{S'}=\phi_{S'}$ for every $S'\supseteq S$ with $i\notin S'$: a site that does not change the state never changes it later. By Theorem~\ref{thm:placing}(a) every ordering of $I$ changes the state exactly $d=d(x_0,x_1)$ times, each change reduces the distance to $x_1$ by one (P3), and $k\ge d$.

Order the sites by their activation times; the order $\sigma$ is uniform and independent of $J_t=|S_t|\sim\mathrm{Binomial}(k,\kappa_t)$. Let $c(j)$ be the number of changes among the first $j$ sites of $\sigma$, so that $d(X_t,x_1)=d-c(J_t)$, $c(0)=0$ and $c(k)=d$. The probability $\pi_j$ that the $j$-th site changes the state is the probability that a uniformly random site outside a uniformly random set $S$ of $j-1$ sites changes $\phi_S$. Exchanging the sites at positions $j$ and $j+1$ of the uniform order gives a uniform order again, and the site at position $j+1$ changes the state only if it would also change it at position $j$, where one site fewer has been applied; so $\pi_{j+1}\le\pi_j$, and $\pi_1=1$ after the removal. Hence $\bar c(j)=\E c(j)=\sum_{l\le j}\pi_l$ is concave with $\bar c(0)=0$ and $\bar c(k)=d$, so $\bar c(j)\ge jd/k$ and $\E c(J_t)\ge\kappa_td$, which is the inequality. If $k=d$ every site changes the state, $c(j)=j$, and equality holds. If $k>d$ then $\bar c(k)<k$, so some $\pi_l<1=\pi_1$, $\bar c$ is not linear, $\bar c(j)>jd/k$ for some $0<j<k$, and the inequality is strict whenever $0<\kappa_t<1$ because $J_t$ then charges every $j$. This proves (a).

For (b), $k=d$ and every ordering makes $d$ changes, so every site changes the state when applied and $d(\phi_S,x_1)=d-|S|$. Given $|S_t|=j$ the set $S_t$ is uniform among the sets of size $j$, so $X_t=\Gamma_{J_t}$ with $\Gamma$ independent of $J_t\sim\mathrm{Binomial}(d,\kappa_t)$. The Markov chain started at $x_0$ whose step from $x$ has the law of $\Gamma_{j+1}$ given $\Gamma_j=x$ has the one-time marginals of $\Gamma$, by induction on $j$, and~\eqref{eq:generalmarginal} depends on the path only through these marginals. The map $S\mapsto\phi_S$ is injective: if $\phi_S=\phi_{S'}$ and $i\in S\setminus S'$, then $P_i\phi_{S'}=P_i\phi_S=\phi_S=\phi_{S'}$ by (P2), so the pending site $i$ does not change $\phi_{S'}$, a contradiction. Hence $\Gamma_j$ determines the set of applied sites, $\Gamma$ is itself this Markov chain, and the two constructions coincide.
\end{proof}
\noindent Tight alignments include those of masked diffusion and of the Hamming graph (the differing positions) and of matroid bases (the elements of $B_1\setminus B_0$). The alignment of Edit Flows acts on the aligned space rather than on strings; for an optimal alignment the Levenshtein distance of the string after the columns $S$ is $d-|S|$, so (a) holds with equality and the strings have the one-time marginals and the marginal rate of a member of the family. The alignment of permutations (Proposition~\ref{prop:systems}(iii)) is not tight: a cycle of length $\ell$ of $x_1^{-1}x_0$ has $\ell$ sites and is resolved by any $\ell-1$ of them. The additional sites make the flow of the alignment reach the target earlier than the flows of Theorem~\ref{thm:shortest} under the same scheduler.

\noindent After the removal of the sites that do not change $x_0$, tightness is the case in which the distance on the augmented states (Appendix~\ref{app:placing}) equals the distance on the objects, $|I\setminus S|=d(\phi_S,x_1)$; the map $S\mapsto\phi_S$ is then injective and the flow on the augmented states is a flow on the objects.

\subsection{The alignment of Edit Flows}
\label{app:recovery}
We now recover Edit Flows \citep{havasi2025editflows} as a special case of our framework. The alignment is defined on the aligned sequences, while the model sees only the strings obtained by removing the blanks.
\begin{proposition}[The alignment of Edit Flows] \label{prop:recovery}
Let $Z=(T\cup\{\varepsilon\})^N$ be the aligned sequences of Edit Flows and $f$ the map that removes blanks. For an aligned pair $(z_0,z_1)$ let the sites be the columns with $z_0^i\ne z_1^i$, let $P_i$ set column $i$ to $z_1^i$, and give the sites independent activation times with CDF $\kappa$. Then: (a) the $P_i$ commute, are idempotent and reach $z_1$, and each changes $f(z)$ by one insertion, deletion or substitution; (b) the law of the aligned state is the conditional path of Edit Flows and its rate is their conditional rate; (c) after marginalizing the string alignment, the rate from $x$ to $x'$ is $h_t\,\mathbb E[N_{x'}\mid X_t=x]$, where $N_{x'}$ counts the pending sites whose edit yields $x'$, which is the marginal rate of Edit Flows, and their Bregman loss is minimized by it; (d) every order of edits is a shortest path in the string-operation graph if and only if the number of sites equals the Levenshtein distance between $f(z_0)$ and $f(z_1)$.
\end{proposition}
\begin{proof}
Fix $(z_0,z_1)$ and put $I=\{i:z_0^i\ne z_1^i\}$, $S_t=\{i\in I:T_i\leq t\}$, $Z_t=P_{S_t}z_0$, and $X_t=f(Z_t)$.

\textbf{(a) Maps and projection.} Each $P_i$ overwrites a distinct coordinate with a constant. Thus $P_iP_j=P_jP_i$, $P_i^2=P_i$, and $P_Iz_0=z_1$, since coordinates outside $I$ already agree. Moreover
\[
 S=\{i\in I:(P_Sz_0)^i=z_1^i\},
\]
so $S\mapsto P_Sz_0$ is injective on the aligned space. A pending column still contains $z_0^i\ne z_1^i$. Changing a blank to a token inserts one token in $f(Z)$; changing a token to a blank deletes one; changing one token to another substitutes one. In aligned coordinates, each such change lowers the Hamming distance to $z_1$ by one. This proves all alignment axioms on $Z$.

\textbf{(b) Conditional path and rate.} Independence of the activation times gives
\[
 \Prob(Z_t=z\mid z_0,z_1)
 =\prod_{i=1}^N\big[(1-\kappa_t)\ind\{z^i=z_0^i\}
                  +\kappa_t\ind\{z^i=z_1^i\}\big].
\]
Multiplying by $\ind\{x=f(z)\}$ is exactly the aligned conditional path of Edit Flows. The current aligned state determines $S_t$ by (a). Given it, each remaining activation time is independently conditioned on $T_i>t$, and its instantaneous hazard is $h_t$. The rate of $z\to P_i z$, $i\notin S_t$, is therefore $h_t$; the diagonal rate is $-h_t|I\setminus S_t|$. Equivalently the aligned generator is
\[
 u_t(z'\mid z;z_0,z_1)
 =h_t\sum_i\big(\ind\{z'^i=z_1^i\}-\ind\{z'^i=z^i\}\big)
                 \ind\{z'^{\neg i}=z^{\neg i}\},
\]
which is the conditional rate of Edit Flows. Columns with $z^i=z_1^i$, equal or already applied, cancel in this expression.

\textbf{(c) Marginalization and loss.} For $x'\ne x=f(z)$ the negative term above forces $z'=z$, so its contribution to the transition to $x'$ vanishes. Summing the remaining terms over $z'$ with $f(z')=x'$ gives
\[
 h_t\sum_{i\in I\setminus S_t}\ind\{f(P_i z)=x'\}=h_tN_{x'}.
\]
Average over the posterior of $(z_0,z_1,Z_t)$ given $X_t=x$. The forward-equation argument in Proposition~\ref{prop:transport}(b) proves that $h_t\E[N_{x'}\mid X_t=x]$ generates the projected one-time marginals and is precisely the Edit Flows marginal rate. Multiple sites can lead to the same string, so their rates add.

The Bregman loss associated with $\varphi(u)=\sum_{x'\ne x}u(x')\log u(x')$, up to terms independent of the predicted rates, is
\[
 \E\left[\sum_{x'\ne X_t}u^\theta_t(x'\mid X_t)
       -h_t\sum_{i\in I\setminus S_t}\log u^\theta_t(f(P_i Z_t)\mid X_t)\right].
\]
Conditioning on $(t,X_t=x)$ and grouping sites by their resulting strings makes this
\[
 \sum_{x'\ne x}\left[u^\theta_t(x'\mid x)
       -h_t\E[N_{x'}\mid X_t=x]\log u^\theta_t(x'\mid x)\right].
\]
The loss is minimized term by term, as in Proposition~\ref{prop:oplearn}, so the minimizing rates are the displayed marginal rates.

\textbf{(d) Shortest paths.} Let $m=|I|$, the alignment's edit cost, and $x_j=f(z_j)$. Each edit order projects to $m$ individual edits, so $m\geq d(x_0,x_1)$. For any subset $S$,
\[
 d(x_0,f(P_Sz_0))\leq |S|,\qquad
 d(f(P_Sz_0),x_1)\leq m-|S|.
\]
If $m=d(x_0,x_1)$, the triangle inequality forces equality in both bounds. Every ordering is then shortest. Conversely, every ordering has $m$ edges, so if $m>d(x_0,x_1)$ no ordering is shortest. For example $z_0=(a,\varepsilon)$, $z_1=(\varepsilon,a)$ project to the same string $a$, but deleting the first column moves to the empty string at distance one from the target.
\end{proof}

The alignment cannot generally be recovered from the string: with $z_0=(\varepsilon,\varepsilon)$ and $z_1=(a,a)$, either singleton applied set gives the string $a$, and at the empty string $N_a=2$. The aligned target supplies the labels; the unaligned target alone does not identify the columns.

\subsection{Explicit and implicit alignments}
\label{app:aux}\label{app:deferred}
An alignment is \emph{explicit} when its sites are common to all pairs of the coupling, their applied flags are part of the state, and the edit at site $i$ is determined by the current state and a label $\tau_i(x_1)$ (\cref{sec:learn}). Otherwise it is \emph{implicit}: the model sees the object alone, and the alignment is marginalized. Part (b) of the following theorem is the statement used in \cref{sec:joint}.
\begin{theorem}[Sampling with an explicit or an implicit alignment]
\label{thm:aux}
Fix an alignment for every pair in the support of the coupling, on the objects or on an augmented space projecting to them (aligned sequences), and activate the sites of each pair as in Theorem~\ref{thm:placing}.
\begin{enumerate}
\setlength{\itemsep}{1pt}
\item[(a)] \emph{Implicit.} The object $X_t$ alone has the one-time marginals of the Markov process with rate $\bar u_t(x'\mid x)=h_t\,\mathbb E[N_{x'}\mid X_t=x]$, where $N_{x'}$ counts the pending sites whose edit moves the object to $x'$. The model predicts a rate for every edit, and an Euler step, which selects edits independently over a step $\delta$, matches the transition of the process up to $o(\delta)$ in total variation.
\item[(b)] \emph{Explicit.} If the sites are common to all pairs and the alignments are local, the marginal process of Theorem~\ref{thm:placing}(d) has the one-time marginals of $(X_t,S_t)$. Select the pending sites independently as in Theorem~\ref{thm:placing}(c) and draw their labels jointly from the posterior given $(X_s,S_s)$. One step then reproduces the law of $(X_t,S_t)$ given $(X_s,S_s)$ for every $s<t$, so no error term depends on the step size.
\end{enumerate}
\end{theorem}
\emph{Part (c) of the full statement.} Summed over the sites and labels that give the same transition of the object, the rate in (b) has conditional expectation given $X_t$ equal to the rate in (a).

\begin{proof}
\textbf{(a)} Retain the endpoint pair and its entire auxiliary coordinate. Conditional on them, the instantaneous rate at which a pending site is activated is $h_t$. For $x'\ne x$, sum these intensities over sites whose maps send $x$ to $x'$, giving $h_tN_{x'}$. If site sets or maps depend on the pair, keep that dependence in this count. Averaging the finite conditional forward equations gives
\[
 \partial_t p_t(x)=\sum_{z\ne x}p_t(z)\bar u_t(x\mid z)
                 -p_t(x)\sum_{z\ne x}\bar u_t(z\mid x),
 \qquad \bar u_t(x'\mid x)=h_t\E[N_{x'}\mid X_t=x].
\]
For finite alignments the number of sites is bounded over the finite endpoint support; if an additional string alignment is randomized, assume a finite string alignment space as in Proposition~\ref{prop:recovery}. The coefficients are bounded by that bound times $h_t$, integrable on each compact subinterval of $[0,1)$. Uniqueness of the forward equation gives the claimed Markov process with marginals $p_t$. The expected number of firings is bounded, so it extends to the endpoint as in Proposition~\ref{prop:transport}(b).

At a Lebesgue point $t<1$ of $s\mapsto h_s$ and of $s\mapsto\bar u_s$ the process leaves $x$ for $x'$ during $[t,t+\delta]$ with probability $\delta\bar u_t(x'\mid x)+o(\delta)$ and makes two jumps with probability $O(\delta^2)$, since every total rate is at most a constant times $h_s$ and $\int_t^{t+\delta}h_s\,ds=\delta h_t+o(\delta)$; an Euler step, which applies each edit independently with its rate at time $t$ times $\delta$, selects exactly one edit leading to $x'$ with probability $\delta\bar u_t(x'\mid x)+O(\delta^2)$ and two or more with probability $O(\delta^2)$. The two kernels therefore differ by $o(\delta)$ in total variation, not uniformly as $t\to1$, where $h_t$ is unbounded. The Euler step omits within-step changes of state and posterior, and therefore has no finite-step exactness guarantee; Proposition~\ref{prop:firing} bounds its error.

\textbf{(b)} With common $I$ and target-local maps $P_i^y(z)=F_i(z,\tau_i(y))$, the marked conditional intensity at a pending site is
\[
 h_t\ind\{\tau_i(y)=v\}.
\]
Averaging it given $(X_t,S_t)=(z,S)$ yields $h_t\Prob(\tau_i(X_1)=v\mid z,S)$. The same forward-equation argument defines a Markov process on the state with its flags with these marginals and rates. Given the target and current state, the remaining activation times are independent, with activation probability $(\kappa_t-\kappa_s)/(1-\kappa_s)$ on $(s,t]$. Locality removes dependence of each edit on the source, and commutation removes dependence on the order of application, proving exact conditional parallel updates. The conditional transition given $(X_s,S_s,X_1)$ does not depend on $X_0$, so averaging it over the posterior of $X_1$ given $(X_s,S_s)$ is the two-time law of the mixture: selecting pending sites independently and drawing their labels jointly from this posterior reproduces the law of $(X_t,S_t)$ given $(X_s,S_s)$ for every $s<t$.

\emph{Sites read from the state.} The hypothesis of common sites can be weakened. Let $\mathcal J$ be a finite set of site names, let every object $z$ carry candidate sites $J(z)\subseteq\mathcal J$ with edits $F_j(z,v)$, $v$ in a finite label set, and let the alignment of every pair $(x_0,y)$ in the support have $I\subseteq\mathcal J$. Assume that for every $S\subseteq I$ and $z=\phi_S(x_0,y)$: (i) $I\setminus S\subseteq J(z)$; (ii) there is a function $\tau_j(z,y)$ with values in the labels or $\varnothing$ such that $\tau_j(z,y)\ne\varnothing$ exactly for $j\in I\setminus S$, and then $P_jz=F_j(z,\tau_j(z,y))$; (iii) $\tau_j(P_kz,y)=\tau_j(z,y)$ for distinct $j,k\in I\setminus S$. Conditional on the endpoints, the transition $(z,S)\to(F_j(z,v),S\cup\{j\})$ has intensity $h_t\ind\{\tau_j(z,y)=v\}$, and averaging given $(X_t,S_t)=(z,S)$ gives the rate $h_t\Prob(\tau_j(z,X_1)=v\mid z,S)$; by the forward-equation argument the Markov process on $\C\times2^{\mathcal J}$ with these rates has the one-time marginals of $(X_t,S_t)$. Given $(X_s,S_s,X_1)=(z,S,y)$, selecting every $j$ with $\tau_j(z,y)\ne\varnothing$ independently with probability $(\kappa_t-\kappa_s)/(1-\kappa_s)$ and applying $F_j(\cdot,\tau_j(z,y))$ for the selected sites in any order has the law of $(X_t,S_t)$: by (ii) the pending set and its labels do not depend on the source, and by (iii) and (P1) the labels read at $z$ remain the labels at every intermediate state. The model therefore predicts, for every candidate site, whether it is pending and its label. Condition (ii) excludes edits that change only a flag. Condition (iii) is needed: on $S_3$ take as sites the positions of each cycle of the relative permutation except its largest, with labels read as the position that currently holds the target value. Then (i) and (ii) hold, and two pending swaps applied with the labels read before either is applied need not reach the target.

For subtree replacement with nodes identified with their sequences of child indices, $J(z)$ is the set of positions of $z$ and $\tau_j(z,y)$ is the subtree of $y$ at $j$ when $j$ is a topmost position at which $z$ and $y$ apply different productions. Pending positions lie in disjoint subtrees, which gives (i)--(iii). For list-valued fields the sites are the columns of the alignment of the two child lists (Proposition~\ref{prop:systems}(ii)); they are common sites of the aligned trees, where the same statement holds given the aligned target.

\textbf{(c)} Under the common-site hypotheses, define the object-transition rate of the explicit alignment for $x'\ne x$ by
\[
 u_t^{\rm expl}(x'\mid x,S)
 =h_t\sum_{i\notin S}\sum_v
    \ind\{F_i(x,v)=x'\}\Prob(\tau_i(X_1)=v\mid X_t=x,S_t=S).
\]
Conditional expectation over $S_t$ given $X_t=x$ and the tower property give
\[
 \E[u_t^{\rm expl}(x'\mid x,S_t)\mid X_t=x]
 =h_t\E\left[\sum_{i\notin S_t}\ind\{F_i(x,\tau_i(X_1))=x'\}\,\middle|\,X_t=x\right]
 =h_t\E[N_{x'}\mid X_t=x].
\]
Flag-only events drop out since $x'\ne x$. This proves the rate identity with its required aggregation.
\end{proof}

\subsection{Operations admitting alignments}
\label{app:systems}
\begin{restatable}[Which operations admit alignments]{proposition}{propsystems}
\label{prop:systems}
The constructions of Figure~\ref{fig:instances} are alignments: (i)--(iv) for every pair of objects \citep{gat2024dfm,campbell2024dfm,havasi2025editflows}; (v) for every pair of bases of every matroid (Proposition~\ref{prop:greedy}); and (vi) with (P3) for the weighted distance in which a replacement costs the node counts of the removed and inserted subtrees. Perfect matchings of half-edges, one per unit of degree, represent graphs with prescribed degrees.
\end{restatable}
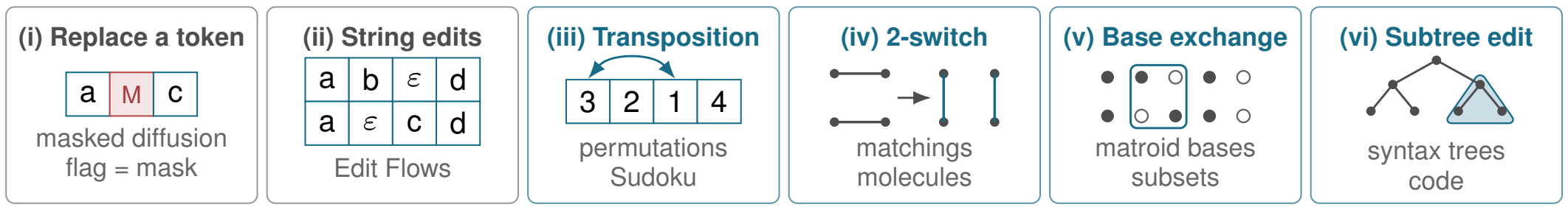
\begin{figure}[H]
\centering
\resizebox{.82\textwidth}{!}{\begin{tikzpicture}[x=1cm,y=1cm,font=\sffamily\scriptsize,>={Latex[length=1.5mm]},
  cell/.style={draw=black!60,line width=.35pt,minimum width=.36cm,minimum height=.36cm,inner sep=0pt,font=\sffamily\scriptsize},
  bad/.style={cell,draw=maskred,fill=maskred!14,text=maskred!85!black},
  good/.style={cell,draw=oursblue,fill=white},
  done/.style={cell,draw=oursblue,fill=oursblue!22},
  ttl/.style={font=\sffamily\footnotesize\bfseries,anchor=west},
  note/.style={font=\sffamily\fontsize{6}{7}\selectfont,text=black!60,align=center},
  flow/.style={->,line width=.5pt,black!70},
  card/.style={draw=black!25,line width=.35pt,rounded corners=2pt,fill=white}]
\newcommand{\cells}[4]{\foreach \st/\tk [count=\k from 0] in {#4}{\node[\st] (#1\k) at ($(#2,#3)+(\k*.36,0)$) {\tk};}}

\begin{scope}[shift={(0,0)}]
\def\cw{2.07}\def\ch{1.62}
\foreach \i/\col in {0/black!40,1/black!40,2/oursblue!70,3/oursblue!70,4/oursblue!70,5/oursblue!70}{
  \draw[card,draw=\col] (\i*2.15,-.1) rectangle ++(\cw,\ch);}
\newcommand{\cardlabel}[4]{\node[font=\sffamily\fontsize{6}{7}\selectfont\bfseries,anchor=north,text=#4,align=center] at (#1,#2) {#3};}
\begin{scope}[shift={(0.175,.02)}]
 \cardlabel{.86}{1.46}{(i) Replace a token}{black!70}
 \cells{p}{.5}{.78}{good/a,bad/\textsc{m},good/c}
 \node[note] at (.86,.28) {masked diffusion\\flag = mask};
\end{scope}
\begin{scope}[shift={(2.325,.02)}]
 \cardlabel{.86}{1.46}{(ii) String edits}{black!70}
 \cells{q}{.32}{.9}{good/a,good/b,good/$\varepsilon$,good/d}
 \cells{r}{.32}{.54}{good/a,good/$\varepsilon$,good/c,good/d}
 \node[note] at (.86,.17) {Edit Flows};
\end{scope}
\begin{scope}[shift={(4.475,.02)}]
 \cardlabel{.86}{1.46}{(iii) Transposition}{oursblue}
 \cells{w}{.32}{.72}{good/3,good/2,good/1,good/4}
 \draw[<->,oursblue,line width=.5pt] (w0.north) to[out=50,in=130] (w2.north);
 \node[note] at (.86,.22) {permutations\\Sudoku};
\end{scope}
\begin{scope}[shift={(6.625,.02)}]
 \cardlabel{.86}{1.46}{(iv) 2-switch}{oursblue}
 \foreach \x/\y/\n in {.2/.95/a,.62/.95/b,.2/.55/c,.62/.55/d}{\fill[black!70] (\x,\y) circle (1.1pt) coordinate (A\n);}
 \draw[line width=.6pt,black!70] (Aa)--(Ab) (Ac)--(Ad);
 \foreach \x/\y/\n in {1.1/.95/a,1.52/.95/b,1.1/.55/c,1.52/.55/d}{\fill[black!70] (\x,\y) circle (1.1pt) coordinate (B\n);}
 \draw[line width=.6pt,oursblue] (Ba)--(Bc) (Bb)--(Bd);
 \draw[flow] (.72,.75)--(1.0,.75);
 \node[note] at (.86,.22) {matchings\\molecules};
\end{scope}
\begin{scope}[shift={(8.775,.02)}]
 \cardlabel{.86}{1.46}{(v) Base exchange}{oursblue}
 \foreach \k/\f in {0/1,1/1,2/0,3/1,4/0}{\ifnum\f=1 \fill[black!70] (.3+\k*.28,.92) circle (1.5pt);\else \draw[black!60,line width=.4pt] (.3+\k*.28,.92) circle (1.5pt);\fi}
 \foreach \k/\f in {0/1,1/0,2/1,3/1,4/0}{\ifnum\f=1 \fill[black!70] (.3+\k*.28,.6) circle (1.5pt);\else \draw[black!60,line width=.4pt] (.3+\k*.28,.6) circle (1.5pt);\fi}
 \draw[oursblue,line width=.5pt,rounded corners=1.5pt] (.49,.5) rectangle (.95,1.02);
 \node[note] at (.86,.22) {matroid bases\\subsets};
\end{scope}
\begin{scope}[shift={(10.925,.02)}]
 \cardlabel{.86}{1.46}{(vi) Subtree edit}{oursblue}
 \coordinate (r) at (.86,1.06); \coordinate (l) at (.5,.86); \coordinate (m) at (1.22,.86);
 \coordinate (l1) at (.32,.64); \coordinate (l2) at (.68,.64); \coordinate (m1) at (1.04,.64); \coordinate (m2) at (1.4,.64);
 \fill[oursblue!22,draw=oursblue,line width=.4pt,rounded corners=2pt] (.92,.54)--(1.22,.97)--(1.52,.54)--cycle;
 \draw[line width=.5pt,black!70] (r)--(l) (r)--(m) (l)--(l1) (l)--(l2) (m)--(m1) (m)--(m2);
 \foreach \c in {r,l,m,l1,l2,m1,m2}{\fill[black!70] (\c) circle (1.1pt);}
 \node[note] at (.86,.19) {syntax trees\\code};
\end{scope}
\end{scope}
\end{tikzpicture}}
\caption{\textbf{Edits of an alignment.} Gray: masked diffusion and Edit Flows (\cref{prop:recovery}). Blue: introduced here.}
\label{fig:instances}
\end{figure}

\begin{proof}
\textbf{(i) Single-token replacement.} On $(V\cup\{\mask\})^n$ or $V^n$, sites are positions and $P_i$ sets position $i$ to $y_i$ \citep{gat2024dfm,campbell2024dfm}. From an all-mask source to a mask-free target, the mask token records the flag; uniform-source replacement uses explicit flags.

Setting distinct coordinates commutes, and setting one twice is idempotent; each change lowers Hamming distance to $y$ by one, and setting all gives $y$.

\textbf{(ii) Insertion, deletion, substitution.} Given a string alignment, the sites are its differing columns and $P_i$ sets column $i$ to its target symbol or gap \citep{havasi2025editflows}. This is (i) on the aligned sequences; Proposition~\ref{prop:recovery} establishes the alignment and characterizes when its projection is a shortest path on strings.

\textbf{(iii) Transpositions.} Sites are positions, and applying edit $p$ swaps that position with the position holding $y(p)$. This is an alignment for every pair in $S_n$, local with $\tau_p(y)=y(p)$.

Fix $y$ and encode $z$ by the relative permutation $f(p)=y^{-1}(z(p))$. Position $p$ is correct iff $f(p)=p$, and the position holding $y(p)$ is $q=f^{-1}(p)$. If $q\ne p$, applying edit $p$ gives
\[
 f'(p)=p,\qquad f'(q)=f(p),\qquad f'(r)=f(r)\quad(r\notin\{p,q\}).
\]
Thus $p$ is removed from its directed cycle, its predecessor is linked to its successor, and $p$ becomes a fixed point. For any subset of positions removed from an initial cycle, each remaining position points to the first remaining position encountered after it in the original cyclic order. A sole remaining position points to itself; if no positions remain, all are fixed. Induction on the removed subset proves this description, since one further edit just skips one additional position. It depends only on the subset, giving (P1), and removed positions remain fixed, giving (P2).

A nontrivial edit splits a cycle into a singleton and the cycle on its remaining positions. The number of cycles increases by one, including when the original cycle has length two. Since transposition distance is $n$ minus the cycle count, as proved above, this gives (P3). Applying the edit at every position fixes every position, proving (P4). Finally the map reads the target only through $y(p)$, so $F_p(z,v)$ is the swap with the position holding $v$, establishing locality.

\textbf{(iv) 2-switches.} On perfect matchings of $K_{2m}$ or $K_{m,m}$, sites are target edges. For $e=\{i,j\}$ absent from $z$, $P_e$ replaces $\{i,a\},\{j,b\}$ by $\{i,j\},\{a,b\}$; if $e$ is present, it does nothing. This gives an alignment for every pair. Pairing labeled half-edges also represents graphs with prescribed degrees, allowing loops and parallel edges.

Overlay a current matching $M$ and target matching $Y$, keeping two copies of each common edge and coloring edges by matching. Each vertex has one edge of each color, so the overlay is a disjoint union of alternating cycles, including doubled common edges. Write $c(M,Y)$ for their number; a cycle with $r$ target edges uses $2r$ vertices.

If $e=\{i,j\}\in Y\setminus M$, let $\{i,a\},\{j,b\}\in M$. All four vertices are distinct. Replacing these two current edges by $\{i,j\},\{a,b\}$ produces another perfect matching. On $K_{m,m}$, $i,b$ belong to one side and $j,a$ to the other, so both new edges remain bipartite. In the overlay, $i,j$ and $e$ are removed from their alternating cycle and become a doubled common edge; the residual cycle is closed by $\{a,b\}$. A cycle with $r>1$ target edges thus becomes a doubled edge and a cycle with $r-1$.

More explicitly, after applying edits at any proper subset of target edges of an initial alternating cycle, those target edges are doubled and isolated. Its pending target edges retain their original cyclic order, with current edges joining consecutive retained pieces. This follows by induction from the preceding removal edit: a newly removed target edge and its endpoints are bypassed by joining their two current neighbors. A single retained target edge is itself doubled; if all are applied, every edge is a target edge. This description depends only on the subset of target edges. It proves (P1) for every reachable matching, including the cases of a singleton residual cycle or a whole cycle removed. An applied target edge is untouched by any other target-edge edit, so (P2) follows, and applying all edits gives $Y$, proving (P4).

To prove (P3) in the full operation graph, first establish
\[
 d(M,Y)=m-c(M,Y).
\]
A 2-switch cuts two current edges and reconnects their four ends. If they belong to distinct overlay cycles, the reconnection merges those cycles; if they belong to the same cycle, it either splits it into two or leaves one cycle. Thus any switch increases $c$ by at most one. Since $c(Y,Y)=m$, at least $m-c(M,Y)$ switches are needed. Repeated target-edge edits on a cycle with $r$ target edges use $r-1$ nontrivial switches and finish that cycle, attaining this bound after summing over cycles. Each nontrivial edit increases $c$ by one, so it reduces this distance by exactly one.

The target-edge sites above depend on $Y$. A common-site explicit version uses all vertices: at vertex $i$, the target-local label is its partner $Y(i)$, and its map applies the edit for the edge $\{i,Y(i)\}$. The two endpoints of a target edge then have identical idempotent maps; maps for different target edges commute by the preceding proof. In bipartite matchings, using vertices on one fixed side avoids duplicate sites.

For a prescribed degree sequence, attach the prescribed number of distinct half-edges to each vertex. A perfect matching of all half-edges pairs them into graph edges; a switch preserves the number attached to each vertex. This proves the claim in the half-edge representation, including valence constraints represented by half-edge counts.

\textbf{(v) Single-element exchange.} For matroid bases $B_0,B_1$, the sites are the elements of $B_1\setminus B_0$. The edit at a site inserts its element and removes one element of the resulting circuit that is not in $B_1$ (Proposition~\ref{prop:greedy}).

A matroid is a finite independence system with the augmentation property; its bases are its maximal independent sets. The basis exchange property gives
\[
 d(B_0,B_1)=|B_0\setminus B_1|
\]
in the graph of single-element exchanges \citep{maurer1973}: one exchange removes at most one element outside $B_1$, giving the lower bound, and repeated basis exchange replaces such an element by one in $B_1$ until reaching $B_1$, giving the upper bound.

The alignment is constructed in Proposition~\ref{prop:greedy}.
\end{proof}

\paragraph{Matroid bases.}
Definition~\ref{def:system} allows the exchange made at a site to depend on the current state, and then every pair of bases of a matroid admits an alignment.
\begin{proposition}[Every pair of bases admits an alignment]
\label{prop:greedy}
Let $B_0,B_1$ be bases of a matroid, $d=|B_0\setminus B_1|$, and fix an order $f_1,\dots,f_d$ of $B_0\setminus B_1$. For $S\subseteq B_1\setminus B_0$ let $\phi(S)$ be the set obtained by keeping $A_S=(B_0\cap B_1)\cup S$ and then scanning $f_1,\dots,f_d$, keeping each element that is independent of those kept so far. Then:
\begin{enumerate}
\setlength{\itemsep}{0pt}
\item[(a)] $\phi(S)$ is a base with $\phi(S)\cap(B_1\setminus B_0)=S$ and $|\phi(S)\setminus B_1|=d-|S|$; $\phi(\varnothing)=B_0$ and $\phi(B_1\setminus B_0)=B_1$;
\item[(b)] for $g\in B_1\setminus(B_0\cup S)$, $\phi(S\cup\{g\})=\phi(S)+g-e$, where $e$ is the last element, in the fixed order, of the circuit of $\phi(S)+g$ that is not in $B_1$;
\item[(c)] the sites $g\in B_1\setminus B_0$ with edits $P_g\phi(S)=\phi(S\cup\{g\})$ form an alignment of $(B_0,B_1)$ in the graph of single exchanges.
\end{enumerate}
\end{proposition}
\begin{proof}
(a) $A_S\subseteq B_1$ is independent, and the scan completes it to a maximal independent subset of $B_0\cup S$, which has full rank because it contains $B_0$. The scan adds only elements of $B_0\setminus B_1$, so the trace on $B_1\setminus B_0$ is $S$ and $|\phi(S)\setminus B_1|=d-|S|$. For $S=\varnothing$ the scan keeps all of $B_0$, and for $S=B_1\setminus B_0$ the set $A_S=B_1$ is already a base.
(b) The scan keeps $f_j$ exactly when $f_j\notin\mathrm{span}(A_S\cup\{f_1,\dots,f_{j-1}\})$, because the kept elements among $A_S\cup\{f_1,\dots,f_{j-1}\}$ span that set. Adding $g$ to $A_S$ enlarges these spans, so the elements kept for $S\cup\{g\}$ are among those kept for $S$, and by (a) exactly one, $e$, is dropped. Let $C$ be the circuit of $\phi(S)+g$; it meets $B_0\setminus B_1$ because $A_S+g\subseteq B_1$ is independent. Its last element $f_j$ in the fixed order lies in the span of $C-f_j\subseteq A_S\cup\{g\}\cup\{f_1,\dots,f_{j-1}\}$, so $f_j$ is not kept for $S\cup\{g\}$ and $e=f_j$.
(c) The reachable states are the bases $\phi(S)$. The maps commute and are idempotent because $\phi(S)$ depends on the set $S$ only, each state-changing edit is a single exchange that lowers $|\,\cdot\setminus B_1|$, the distance to $B_1$, by one, and applying all edits gives $B_1$.
\end{proof}
\noindent For spanning trees the edit at a target edge inserts it and removes the lowest-priority edge of its cycle that is not in the target (the last in the fixed order of the proposition), the update rule of a minimum spanning tree. The exchange made at a site depends on which elements of its circuit belong to the target, so the label of a site is not a function of the target at that site alone: parts (b) and (c) of Theorem~\ref{thm:placing} apply, and a sampler applies the edits of a jointly predicted target base.

\paragraph{(vi) Subtree replacement.} On the syntax trees of a grammar, the sites are the topmost nodes at which $x$ and $y$ apply different productions, and $P_i$ replaces the subtree at site $i$ by that of $y$. The sites lie in disjoint subtrees, which gives (P1), (P2) and (P4). Any two trees are one replacement apart, so (P3) is stated for the weighted distance $d_w$ in which a replacement costs the numbers of nodes of the removed and of the inserted subtree: $d_w(P_iz,y)=d_w(z,y)-w(z,P_iz)$.

Let $\C$ be the derivation trees of a context-free grammar, a node being identified with its position (the sequence of child indices from the root). An edit replaces the subtree at a position by another derivation tree of the same nonterminal and costs $|T|+|T'|$, the numbers of nodes of the removed and of the inserted subtree; $d_w$ is the resulting weighted distance. For $x,y\in\C$ let $I$ be the positions $v$ present in both trees at which the productions differ while they agree at every proper ancestor of $v$, and let $x_v,y_v$ be the subtrees at $v$. No site is an ancestor of another, so the maps $P_v$, which set the subtree at $v$ to $y_v$, act on disjoint sets of positions: they commute and are idempotent. Outside the subtrees of the sites the two trees agree, hence applying all edits gives $y$, and every state $z=\phi_S(x,y)$ is a derivation tree because each replacement preserves the nonterminal at $v$.

For the weighted form of (P3) we show $d_w(z,y)=\sum_{v\notin S}(|x_v|+|y_v|)$. Applying the pending edits attains this cost. Conversely, take any sequence of edits from $z$ to $y$ and a pending site $v$. The production at $v$ must change, and only an edit at $v$ or at an ancestor changes it; by the time of the first such edit every node of $x_v$ has been removed, by that edit or by an earlier one below $v$. After it, no node of $z$ remains below $v$, so every node of $y_v$ in the final tree was inserted by some edit. The removed nodes of $x_v$ and the inserted nodes of $y_v$ are distinct for distinct sites, because the sites have disjoint sets of positions, which gives the lower bound. Applying edit $v$ therefore lowers $d_w(\cdot,y)$ by exactly its cost, and every ordering of the sites is a minimum-cost path. For list-valued children we use the columns of an alignment of the two child lists as sites; (P1), (P2) and (P4) hold on the aligned lists as in (ii).

\subsection{Training objective}
\label{app:objective}
\begin{proposition}[Training objective]
\label{prop:objective}
For local alignments on common sites $I$, the posterior of the labels given $(X_t,S_t)=(z,S)$ does not depend on $t$ or on the scheduler $\kappa$, and its per-site marginals minimize~\eqref{eq:loss}.
\end{proposition}

\begin{proof}
For a target $y$ and a set $S$, the joint law of $(X_1,X_t,S_t)$ is
\[
 \Prob(X_1=y,X_t=z,S_t=S)=\kappa_t^{|S|}(1-\kappa_t)^{|I|-|S|}\sum_{x_0}\pi(x_0,y)\ind\{\phi_S(x_0,y)=z\},
\]
because the activation times are independent of the endpoints. The factor in front does not depend on $y$, so it cancels in the posterior of $X_1$, and hence of the labels $\tau_i(X_1)$, given $(X_t,S_t)=(z,S)$: the posterior depends on $(z,S)$ only. The loss~\eqref{eq:loss} is a sum over pending sites of cross-entropies between the conditional law of the label and $q_{\theta,i}$, each minimized exactly by that conditional law.
\end{proof}

\subsection{Error of a $K$-step sampler}
\label{app:error}
\newcommand{\errorsetup}{Let the alignments be local on common sites. The reference process draws $(X_0,X_1)\sim\pi$. Let $(Z_k,S_k)$ be the state and flags before step $k$. At step $k$, the reference process selects pending sites $U_k$ by a rule that depends only on $(Z_k,S_k)$ and applies their edits with the labels $\tau_{U_k}(X_1)$. A $K$-step sampler starts from the same $X_0$, uses the same rule and draws the labels from $r_k$. Both processes apply every site by step $K$. Let $p_k$ be the posterior of $\tau_{U_k}(X_1)$ given $(Z_k,S_k,U_k)$ under the reference process and $m_k$ the product of its marginals. Let $C_k$ be a set of label tuples with $p_k(C_k)=1$, the jointly valid ones. Let $\widehat p$ be the output law of the sampler, which is compared with the target law $p_{\mathrm{data}}=p_1$. The transcript of a run consists of its source, selected sites and labels. Expectations are under the reference process.}
\noindent\emph{Setting.} \errorsetup
\begin{theorem}[Error of a $K$-step sampler]
\label{thm:error}
\begin{enumerate}
\setlength{\itemsep}{1pt}
\item[(i)] The output error satisfies
\begin{equation}
 \KL(p_{\mathrm{data}}\|\widehat p)\leq\sum_{k=0}^{K-1}\E\,\KL(p_k\|r_k).
\label{eq:error}
\end{equation}
When the right side is finite, equality holds if and only if the transcript given the output has the same law under both processes, as when the output determines the transcript.
\item[(ii)] For $r_k=\prod_iq_i$, the term is $\mathrm{TC}_k+\sum_i\KL(p_{k,i}\|q_i)$, where $p_{k,i}$ are the marginals of $p_k$ and $\mathrm{TC}_k=\sum_iH(p_{k,i})-H(p_k)$ is the total correlation of the selected labels.
\item[(iii)] If $r_k=m_k(\cdot\mid C_k)$, the term is
\begin{equation}
 \KL(p_k\|r_k)=\mathrm{TC}_k-\log\frac1{m_k(C_k)}.
\label{eq:conditioning}
\end{equation}
For learned predictions, conditioning $q=\prod_iq_i$ on $C_k$ subtracts $\log(1/q(C_k))$ from the term in (ii) when $q(C_k)>0$.
\end{enumerate}
\end{theorem}
\begin{proposition}[Maximum entropy on the constraint]
\label{prop:maxent}
In the setting of Theorem~\ref{thm:error}, let $p_k^*$ maximize entropy on $C_k$ with the marginals of $p_k$. Then $\KL(p_k\|p_k^*)=H(p_k^*)-H(p_k)$, which is at most $\mathrm{TC}_k-\log(1/m_k(C_k))$.
It minimizes forward KL among constrained products $q(v)\propto\ind_{C_k}(v)\prod_iw_i(v_i)$ and their limits.
\end{proposition}
\begin{proof}[Proof of Theorem~\ref{thm:error} and Proposition~\ref{prop:maxent}]
\textbf{(i) Reference marginals and chain rule.}
Let $a_k(U\mid z,S)$ be the common selection kernel. In the reference retaining $Y$, the next augmented state is the deterministic result of applying the labels $\tau_U(Y)$ to $(z,S)$ in the prescribed order. By locality it depends on $Y$ only through these labels. Conditional on $(z,S,U)$, their law is $p_k$. Therefore the Markov chain which starts from the same initial law and uses $a_k$ followed by $p_k$ has the same one-step transitions conditional on the current state, and induction gives the same state marginal at each step as the retained-target reference. The latter ends at $Y$ by exhaustion and (P4), so both have terminal distribution $p_1$.

Let $P$ be this Markov reference's transcript law, including the initial state, selections and sampled labels, and $Q$ the corresponding sampler law. Subsequent states are deterministic functions of this transcript. The initial and selection factors agree, leaving the likelihood ratio
\[
 \frac{P(\omega)}{Q(\omega)}
 =\prod_{k=0}^{K-1}
 \frac{p_k(v_k\mid z_k,S_k,U_k)}{r_k(v_k\mid z_k,S_k,U_k)}.
\]
The chain rule gives
\[
 \KL(P\|Q)=\sum_k\E_P\KL(p_k\|r_k).
\]
Since these conditional divergences depend only on the current state and selection, expectations agree with the original reference marginals. The identity remains valid with infinite values if absolute continuity fails. Data processing under the output map gives~\eqref{eq:error}. More precisely, for finite divergence the chain rule disintegrated over the output $O$ gives
\[
 \KL(P\|Q)=\KL(p_{\mathrm{data}}\|\widehat p)
   +\E_{O\sim p_1}\KL(P(\cdot\mid O)\|Q(\cdot\mid O)).
\]
Thus, when the transcript divergence is finite, equality holds exactly when the conditional transcript laws agree, equivalently when the likelihood ratio is a function of the output almost surely under the sampler law. Recoverability of the transcript from the output is a sufficient condition.

\emph{Selection that does not read the state.} If the rule depends on $(k,S_k)$ and independent randomness only, then $(S_0,\dots,S_k,U_k)$ is independent of $(X_0,X_1)$ and $Z_k=\phi_{S_k}(X_0,X_1)$. The reference posterior $p_k$ is then the training posterior of Proposition~\ref{prop:objective}, and part (i) with $r_k=p_k$ gives the output law $p_1$. This covers the selection of a fixed number of pending sites uniformly at random in Algorithm~\ref{alg:sampling}, in addition to the independent selection of Theorem~\ref{thm:aux}(b).

\textbf{(ii) Total correlation.}
Suppress the step and state indices. If $m=\prod_i p_i$, then $p(v)>0$ implies $m(v)>0$, and
\[
 \KL(p\|m)
 =\sum_v p(v)\log p(v)-\sum_i\sum_{v_i}p_i(v_i)\log p_i(v_i)
 =\sum_i H(p_i)-H(p).
\]
This proves the claimed per-step contribution, with the empty-batch value zero.

For per-site predictions $q_i$ , expanding the logarithm gives
\[
 \KL\Big(p_k\,\Big\|\,\prod_{i\in U_k}q_i\Big)=\KL(p_k\|m_k)+\sum_{i\in U_k}\KL(p_{k,i}\|q_i),
\]
because $\E_{p_k}\log(p_{k,i}/q_i)$ depends on the $i$-th marginal only. This is the form stated in (ii).

\textbf{(iii) Conditioning.}
For any $q$ with $q(C)>0$ and $p(C)=1$,
\[
 \KL(p\|q(\cdot\mid C))
 =\sum_{v\in C}p(v)\log\frac{p(v)q(C)}{q(v)}
 =\KL(p\|q)+\log q(C).
\]
If $q$ vanishes where $p$ is positive, both divergences are infinite and the finite subtraction remains valid. For $q=m$, positive mass of any atom of $p$ ensures $m(C)>0$. Combining with (ii) proves~\eqref{eq:conditioning}.

\textbf{Proposition~\ref{prop:maxent}: maximum entropy and constrained products.}
Let $\mathcal L$ be the nonempty compact convex set of laws on $C$ with the specified marginals, and let $A$ be the union of their supports. Strict concavity of entropy gives a unique maximizer $p^*$. It is positive on $A$: otherwise mixing it with a feasible law positive at a missing atom increases entropy by a positive term of order $-\varepsilon\log\varepsilon$, which dominates the order-$\varepsilon$ changes at its positive atoms. On $A$, the optimizer is in the relative interior. Stationarity along the linear constraints therefore gives
\[
 \log p^*(v)=\alpha+\sum_i\lambda_i(v_i),\qquad v\in A.
\]
This holds even with linearly dependent constraints: the orthogonal complement of their common null space is their row span. Any $p\in\mathcal L$ has the same expectation of this expression, hence
\[
 \sum_v p(v)\log p^*(v)=\sum_v p^*(v)\log p^*(v)=-H(p^*),
 \qquad \KL(p\|p^*)=H(p^*)-H(p).
\]
For any positive constrained product $q(v)\propto\ind_C(v)\prod_iw_i(v_i)$, its log density also is a sum of per-site functions plus a constant. Moment matching yields
\begin{equation}
 \KL(p\|q)=\KL(p\|p^*)+\KL(p^*\|q),\qquad p\in\mathcal L.
 \label{eq:pythagorean}
\end{equation}
The same identity holds for limits of such products, by continuity on the finite alphabet with the extended divergence convention. The maximum-entropy law belongs to this closure: the feasible mean lies in the relative interior of a face of the convex hull of the label-indicator vectors, and $A$ consists of the atoms on this face. A linear functional exposing the face, added with coefficient tending to infinity to the finite potentials above, suppresses all atoms outside $A$. This constructs the required product limit. These are the finite linear-family identities of \citet{csiszar1975}, and the entropy characterization is that of \citet{jaynes1957}.

Equation~\eqref{eq:pythagorean} proves simultaneous optimality for every $p\in\mathcal L$, and consequently worst-case optimality within the constrained-product closure. Apply it to $q=m(\cdot\mid C)$, omitting labels of zero marginal mass or taking their limit, to obtain the inequality of the proposition and the exact improvement $\KL(p^*\|m(\cdot\mid C))$ over (iii). On permutations the per-site indicators are $\ind\{\sigma(i)=j\}$, so exponentiating the potentials gives $p^*(\sigma)\propto\prod_iw_{i,\sigma(i)}$ (or a boundary limit). Its partition function is $\sum_{\sigma\in S_n}\prod_iw_{i,\sigma(i)}$, the permanent \citep{valiant1979}.
\end{proof}

\begin{proposition}[Sequential decoding]
\label{prop:seqdec}
In the setting of Theorem~\ref{thm:error}, suppress the step index, let $q=\prod_iq_i$ be per-site predictions and $C$ the set of jointly valid label tuples. A sequential decoder visits the selected sites in an order drawn independently of the labels and draws the label of each site from $q_i$ restricted to the labels that are admissible given the earlier draws and renormalized, where every prefix of a tuple of $C$ is admissible and every completed tuple lies in $C$. Its law $r$ satisfies $r(v)\ge q(v)$ for every $v\in C$, and
\[
 \KL(p\|r)\ \le\ \mathrm{TC}+\sum_i\KL(p_i\|q_i)-\E_{p}\,\E\sum_j\log\frac1{A_j},
\]
where $A_j\le1$ is the mass that $q$ gives to the admissible labels at the $j$-th draw and the inner expectation is over the order. The error of the sequential decoder is thus at most that of independent prediction, part (ii) of the theorem, and the gain is the mass of the labels that the constraint excludes, as in part (iii).
\end{proposition}
\begin{proof}
For a fixed order the probability of $v\in C$ is $\prod_jq_{i_j}(v_{i_j})/A_j$, which is at least $q(v)$ and gives $\KL(p\|r)=\KL(p\|q)-\E_p\sum_j\log(1/A_j)$ because $p(C)=1$; part (ii) evaluates $\KL(p\|q)$. For a random order $r$ is the mixture of these laws, and the bound follows from the convexity of the divergence in its second argument.
\end{proof}
\noindent Sequential draws without replacement on permutations are the case where the admissible labels are the unused values.

\section{Numerical Studies with Exact Posteriors}
\label{app:details}
All posteriors and rates in this section are computed exactly, so the experiments test the conditional processes and the samplers of \cref{sec:theory} without a learned model. Mean $\pm$ SD is taken over the stated target instances, and budgets count evaluations of the exact predictor or rate.

\subsection{Exact computations on permutations}
\label{app:exact}
On $S_n$ the source is uniform over the permutations. Masked diffusion starts from the all-mask state and uses its exact per-position posterior, and our flow uses the exact per-position posterior of its labels.

The targets are mixtures of three Mallows components in the Kendall-tau distance with $\beta=1.5$, with three independently generated instances, and uniform distributions on ten permutations drawn at random, also with three instances. The $W_1$-optimal source coupling minimizes the expected transposition distance between source and target by a linear program. Total variation compares the output law with $p_1$, which has no mass outside $S_n$, so invalid outputs of the masked diffusion model count as error (\cref{tab:attribution}).

\begin{table}[!ht]
\caption{Few steps on $S_5$: TV to the target ($\downarrow$) with exact posteriors, mean $\pm$ SD over three targets. Entries are exact output laws; within a step the positions are drawn sequentially in a uniformly random order. A masked diffusion model draws the positions of a step independently; our flow stays in the constraint set, and a coupled source makes a single step nearly exact.}
\label{tab:attribution}
\centering\setlength{\tabcolsep}{3.5pt}
\small
\begin{tabular}{@{}lrccc@{}}
\toprule
Target & $K$ & \shortstack{Masked\\diffusion} & Ours & \shortstack{Ours, $W_1$-optimal\\source coupling} \\
\midrule
Mallows & 1 & \pmv{0.942}{0.010} & \second{\pmv{0.324}{0.078}} & \best{\pmv{0.038}{0.005}} \\
  & 2 & \pmv{0.686}{0.017} & \second{\pmv{0.205}{0.054}} & \best{\pmv{0.025}{0.003}} \\
  & 4 & \pmv{0.412}{0.011} & \second{\pmv{0.113}{0.030}} & \best{\pmv{0.014}{0.001}} \\
  & 8 & \pmv{0.226}{0.006} & \second{\pmv{0.059}{0.016}} & \best{\pmv{0.008}{0.000}} \\
  & 16 & \pmv{0.118}{0.003} & \second{\pmv{0.030}{0.008}} & \best{\pmv{0.004}{0.000}} \\
\midrule
Uniform on 10 & 1 & \pmv{0.990}{0.004} & \second{\pmv{0.826}{0.054}} & \best{\pmv{0.000}{0.000}} \\
  & 2 & \pmv{0.768}{0.009} & \second{\pmv{0.580}{0.047}} & \best{\pmv{0.007}{0.007}} \\
  & 4 & \pmv{0.481}{0.007} & \second{\pmv{0.343}{0.030}} & \best{\pmv{0.009}{0.007}} \\
  & 8 & \pmv{0.268}{0.004} & \second{\pmv{0.186}{0.016}} & \best{\pmv{0.006}{0.005}} \\
  & 16 & \pmv{0.141}{0.002} & \second{\pmv{0.096}{0.009}} & \best{\pmv{0.003}{0.003}} \\
\bottomrule
\end{tabular}
\end{table}
\paragraph{Dependence due to the constraint.}
For the same targets on $S_5$ and $S_6$, we enumerate the permutations and compute the total correlation of the labels and the valid mass $m(S_n)=\sum_{\sigma\in S_n}\prod_i\mu_{i,\sigma(i)}$ of the product of the per-position marginals $\mu$. The total correlation lies between $3.19$ and $7.48$ nats and $\log(1/m(S_n))$ between $2.86$ and $4.04$ nats, so the hard constraint accounts for 54--90\% of the dependence among the labels.

\subsection{\texorpdfstring{Explicit and implicit}{Explicit and implicit} alignments on Dyck words}
\label{app:dyck}
This experiment compares the explicit and the implicit form of one alignment, both with exact per-slot posterior marginals (\cref{tab:dyck}). A Dyck word is a balanced bracket sequence. An edit inserts a matched pair around a balanced factor, or deletes such a pair and promotes its children. An alignment is a common ordered forest whose nodes are retained, deleted or inserted, and a site is one deleted or inserted node. Distinct sets of applied sites can give the same word: from the empty word to $(())$, either node alone gives $()$. The flags therefore identify sites that the word does not reveal.

\begin{table}[!ht]
\caption{Dyck words of semilength $\leq4$: 23 targets including the empty word; empty source, exact per-slot posterior marginals, 400,000 samples, mean $\pm$ SD over three target distributions. Both node-edit variants have 100\% Dyck-valid outputs and intermediate states. TV also penalizes words beyond the size cap. Token-level validity is reported in percent.}
\label{tab:dyck}
\centering\setlength{\tabcolsep}{3pt}
\small
\begin{tabular}{@{}lrccccc@{}}
\toprule
& & \shortstack{Explicit\\coordinate (ours)} & \shortstack{Implicit\\coordinate} & \multicolumn{3}{c}{Token-level Edit Flows} \\
\cmidrule(l){5-7}
Target & $K$ & TV $\downarrow$ & TV $\downarrow$ & TV $\downarrow$ & Valid outputs & Valid states \\
\midrule
Mallows-like & 1 & \best{\pmv{0.185}{0.027}} & \second{\pmv{0.972}{0.020}} & \pmv{1.000}{0.000} & 0.0 & --- \\
  & 4 & \best{\pmv{0.062}{0.012}} & \second{\pmv{0.326}{0.051}} & \pmv{0.692}{0.008} & \pmv{31.8}{1.3} & \pmv{17.8}{2.5} \\
  & 16 & \best{\pmv{0.016}{0.003}} & \second{\pmv{0.102}{0.027}} & \pmv{0.316}{0.034} & \pmv{68.4}{3.4} & \pmv{35.9}{5.5} \\
\midrule
Uniform, few words & 1 & \best{\pmv{0.351}{0.171}} & \second{\pmv{1.000}{0.000}} & \second{\pmv{1.000}{0.000}} & 0.0 & --- \\
  & 4 & \best{\pmv{0.103}{0.039}} & \second{\pmv{0.527}{0.128}} & \pmv{0.781}{0.074} & \pmv{30.6}{5.5} & \pmv{15.2}{3.7} \\
  & 16 & \best{\pmv{0.026}{0.010}} & \second{\pmv{0.231}{0.073}} & \pmv{0.345}{0.091} & \pmv{68.2}{8.4} & \pmv{31.4}{2.4} \\
\bottomrule
\end{tabular}
\end{table}

The explicit sampler starts from the empty word with $N$ slots in preorder. The label of a slot is the opening and closing position of its node in the target, or absence, and the state keeps the labels of the applied slots. Restricting an ordered forest to a subset of its nodes commutes with further restriction, so the insertions commute, and every order uses as many edits as the target has pairs. The selected slots are labeled one at a time in a uniformly random order. Each label is drawn from the exact posterior marginal of its slot, computed at the start of the step and renormalized over the labels that remain compatible with the labels already drawn.

The implicit sampler sees only the word, averages the counts of insertions and deletions, and takes Euler steps. The token-level reference averages over all minimum-cost string alignments and uses the Euler sampler of Edit Flows. From the empty source, one step of the token-level reference writes a single token, and the implicit sampler inserts one pair.

The targets are mixtures of three centers with weights proportional to $\sum_c\exp[-1.5\,d_{\rm node}(\cdot,c)]$, and uniform distributions on four words drawn at random.

\section{Experiments on Structured Objects}
\label{app:tasks}
This section gives the construction, decoder, setting and additional results of each task in \cref{sec:objects}, in the order quadtrees, octrees, Python, molecular graphs, reactions, spanning trees and Sudoku. Mean $\pm$ SD is taken over training seeds, and budgets count network calls. In all tables, the best result is in bold and the second best is underlined.

\subsection{Quadtrees}
\label{app:quadtrees}
The data are the class-conditional MNIST digits at $16\times16$, binarized and stored as quadtrees of depth at most four. The three operation sets of \cref{tab:grammar} share the model size ($7.4$M parameters), $150{,}000$ training steps and three seeds. A quadtree is valid when it is complete and no cell has four equal leaves.

\subsection{ShapeNet octrees}
\label{app:octrees}
Every ShapeNet mesh is normalized to the unit cube and converted to occupancy at $64^3$: a shell of half-thickness $1.2$ voxels around the surface for airplane, chair, table and rifle, and the solid for car ($2{,}074$ closed training meshes). Each child of a cell is empty or subdivided, a nonempty child at the finest level is one of the $255$ occupancy patterns of a $2\times2\times2$ block, and eight empty children are excluded. One unconditional model per category is trained for $200{,}000$ steps, with $165$M parameters for airplane, chair and table and $59$M for car and rifle. Sampling uses $512$ Euler steps (\cref{alg:opsample}) with nucleus sampling ($p=0.9$) on the labels. Over $500$ samples per category, $93.8\%$ (airplane), $91.4\%$ (car), $90.6\%$ (chair), $90.0\%$ (table) and $98.6\%$ (rifle) form a single connected component. The shapes of \cref{fig:octree} are rendered from the Gaussian-smoothed occupancy.

\subsection{Python syntax trees}
\label{app:python}
\paragraph{Setting.} The functions come from the codeparrot-clean corpus \citep{tunstall2022nlp}. We hold out $0.25\%$ of the repositories and train on the $21.0$M functions of the others. The prompt is the source of a function from \texttt{def} to the end of its docstring, and the model generates the body, which has between $16$ and $512$ tokens. We parse each body with tree-sitter. A grammar production holds the structural tokens of a node, a typed nonterminal for each child, and a typed slot for each identifier, string or number, which later edits fill piece by piece. This gives $16{,}141$ productions over $156$ nonterminal types. Edit Flows insert the tokens of the same bodies one at a time, starting from the empty body. The two operation sets share the Transformer backbone, the prompt encoding, $300{,}000$ training steps, batch size $256$ and learning rate $3\times10^{-4}$. The three sizes have $32.0$M, $94.8$M and $266.8$M parameters for grammar productions and $32.7$M, $96.2$M and $263.6$M for single tokens. Each network call expands every nonterminal with a fixed probability $q$; the five columns of \cref{tab:grammar} use $q=1$, $0.7$, $0.5$, $0.35$ and $0.25$. We sample at temperature $1$ from $2{,}000$ held-out prompts and count a function as compiled when the Python compiler accepts the prompt followed by the generated body.

\paragraph{Edit Flows compile less often as the functions grow longer.} \Cref{tab:pylen} groups the samples of the $95$M models by the length of the generated body. Edit Flows with $255$ calls compile $92\%$ of the bodies shorter than $32$ tokens and $34\%$ of those with at least $256$, while grammar productions compile $99\%$ and $74\%$. At temperature $0.3$, the overall rate of Edit Flows rises from $66.6\%$ to $85.1\%$, but the mean length falls from $136$ to $65$ tokens, against $107$ for the held-out bodies, and the rate within each range of length changes little. A lower temperature thus raises the compile rate mainly through shorter functions.

\begin{table}[h]
\caption{\textbf{Compile rate by length of the generated body.} Share of the $2{,}000$ samples in each range of length and the percentage of them that compile, for the $95$M models.}
\label{tab:pylen}
\centering\small\setlength{\tabcolsep}{5pt}
\begin{tabular}{llrrrrr}
\toprule
 & & \multicolumn{5}{c}{tokens in the generated body} \\
\cmidrule(lr){3-7}
Operation set & & $<32$ & $32$--$63$ & $64$--$127$ & $128$--$255$ & $\ge256$ \\
\midrule
\ours grammar productions, $15$ calls & share (\%) & 18 & 26 & 28 & 18 & 10 \\
\ours  & compile (\%) & \best{99} & \best{98} & \best{94} & \best{88} & \best{74} \\
single tokens, $255$ calls & share (\%) & 9 & 17 & 29 & 34 & 11 \\
 & compile (\%) & 92 & 88 & 72 & 56 & 34 \\
single tokens, $255$ calls, temperature $0.3$ & share (\%) & 32 & 31 & 28 & 9 & 1 \\
 & compile (\%) & 96 & 91 & 79 & 54 & 22 \\
\bottomrule
\end{tabular}
\end{table}

\paragraph{Syntax errors on HumanEval prompts.} We also sample ten functions for each of the $164$ prompts of HumanEval \citep{chen2021codex}, which are not drawn from our corpus, and count the samples that contain a syntax error. With the largest models, this share is $6.0\%$ for grammar productions with the sampler of the first column of \cref{tab:grammar}, compared with $65.1\%$, $42.1\%$ and $26.8\%$ for Edit Flows with $15$, $63$ and $255$ calls. The two smaller models give $6.2\%$ and $5.6\%$ for grammar productions and $40.7\%$ and $31.5\%$ for Edit Flows with $255$ calls.

\begin{figure}[h]
\centering
\begin{tikzpicture}
\begin{groupplot}[group style={group size=3 by 1,horizontal sep=0.9cm},
  width=5.7cm,height=3.7cm,xmode=log,log basis x=2,xmin=12,xmax=80,xtick={16,32,64},xticklabels={16,32,64},
  ymin=0.19,ymax=0.35,ytick={0.20,0.25,0.30,0.35},yticklabels={0.20,0.25,0.30,0.35},
  tick label style={font=\scriptsize},label style={font=\scriptsize},title style={font=\scriptsize,yshift=-4pt},
  xlabel={network calls},xlabel style={yshift=3pt},ylabel style={yshift=-4pt},
  every axis plot/.append style={line width=0.8pt,mark size=1.3pt},grid=major,grid style={gray!18}]
\nextgroupplot[title={(a) $32$M},ylabel={unigram TV ($\downarrow$)},
  legend cell align=left,legend style={at={(0.975,0.965)},anchor=north east,font=\tiny,fill=white,fill opacity=0.8,text opacity=1,draw opacity=1,draw=gray!45,line width=0.3pt,inner sep=1.2pt,row sep=-2pt,nodes={inner sep=1.2pt}}]
\addplot[oursblue,mark=*] coordinates {(14.7,0.216)(21.6,0.222)(30.8,0.224)(44.6,0.226)(62.7,0.224)};\addlegendentry{Ours}
\addplot[pathgreen,mark=triangle*] coordinates {(15,0.328)(22,0.303)(31,0.284)(45,0.263)(63,0.252)};\addlegendentry{Edit Flows}
\nextgroupplot[title={(b) $95$M}]
\addplot[oursblue,mark=*] coordinates {(14.7,0.219)(21.9,0.216)(31.2,0.220)(44.7,0.219)(61.8,0.228)};
\addplot[pathgreen,mark=triangle*] coordinates {(15,0.316)(22,0.294)(31,0.277)(45,0.268)(63,0.249)};
\nextgroupplot[title={(c) $265$M}]
\addplot[oursblue,mark=*] coordinates {(14.8,0.209)(21.6,0.214)(31.1,0.207)(45.5,0.221)(63.7,0.231)};
\addplot[pathgreen,mark=triangle*] coordinates {(15,0.330)(22,0.301)(31,0.276)(45,0.254)(63,0.242)};
\end{groupplot}
\end{tikzpicture}
\caption{\textbf{Token statistics of the generated Python functions.} Total variation distance between the unigram distributions of $300$ compiled samples and of the held-out bodies, against the number of network calls, for the three model sizes.}
\label{fig:pytv}
\end{figure}
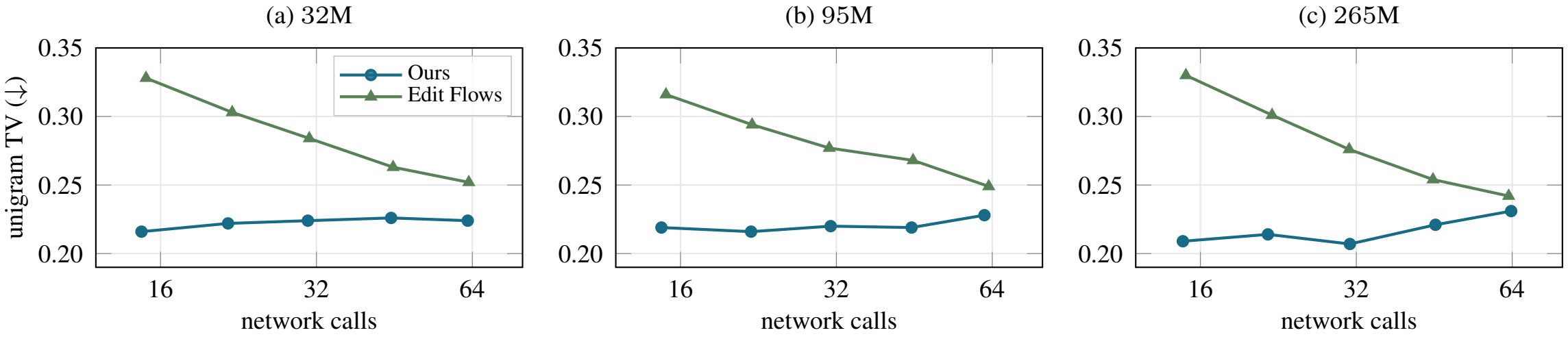

\paragraph{Token statistics.} We compare the token frequencies of the compiled samples with those of the held-out bodies by the total variation distance between the two unigram distributions (\cref{fig:pytv}). Grammar productions reach $0.21$ to $0.22$ at $15$ calls and stay at this level with more calls. Edit Flows start at $0.32$ to $0.33$ at $15$ calls and decrease to $0.24$ to $0.25$ at $63$ calls.

\subsection{Molecular graphs}
\label{app:mol}
\begin{figure}[!t]
\centering
\resizebox{.62\textwidth}{!}{\begin{tikzpicture}
\begin{groupplot}[group style={group size=2 by 1,horizontal sep=1.15cm},
  width=4.75cm,height=3.55cm,xmode=log,log basis x=10,
  tick label style={font=\scriptsize},label style={font=\scriptsize},title style={font=\scriptsize,yshift=-4pt},
  xlabel={sampling steps},xlabel style={yshift=3pt},ylabel style={yshift=-4pt},
  every axis plot/.append style={line width=0.8pt,mark size=1.3pt},grid=major,grid style={gray!18}]
\nextgroupplot[title={(a) QM9: valid outputs (\%)},ymin=0,ymax=105,xmin=0.8,xmax=700,
  legend to name=resultslegend,legend columns=4,legend cell align=left,legend style={font=\tiny,draw=gray!45,line width=0.3pt,inner sep=1.5pt,/tikz/every even column/.append style={column sep=5pt}}]
\addplot[oursblue,mark=*] coordinates {(1,100)(2,100)(4,100)(8,100)(15.6,100)(25,100)};\addlegendentry{Ours}
\addplot[maskred,mark=square*] coordinates {(1,26.8)(2,24.9)(4,53.0)(8,82.0)(16,94.6)(32,98.0)(50,98.9)(64,99.0)(500,99.3)};\addlegendentry{DeFoG}
\addplot[pathgreen,mark=triangle*] coordinates {(8,31.7)(16,56.9)(32,74.3)(64,84.4)};\addlegendentry{Edit Flows, SMILES}
\addplot[pathpurple,mark=diamond*,densely dashed] coordinates {(8,100)(16,100)(32,100)(64,100)};\addlegendentry{Edit Flows, SELFIES}
\nextgroupplot[title={(b) QM9: FCD ($\downarrow$)},ymode=log,ymin=0.08,ymax=20,xmin=0.8,xmax=700]
\addplot[oursblue,mark=*,forget plot] coordinates {(1,3.304)(2,1.720)(4,0.759)(8,0.274)(15.6,0.136)(25,0.131)};
\addplot[maskred,mark=square*,forget plot] coordinates {(1,5.359)(2,5.147)(4,3.084)(8,1.996)(16,1.025)(32,0.451)(50,0.266)(64,0.203)(500,0.133)};
\addplot[pathgreen,mark=triangle*] coordinates {(8,0.548)(16,0.132)(32,0.105)(64,0.087)};
\addplot[pathpurple,mark=diamond*,densely dashed] coordinates {(8,1.725)(16,0.532)(32,0.276)(64,0.165)};
\end{groupplot}
\node[anchor=south] at ([xshift=0.575cm,yshift=0.42cm]group c1r1.north east) {\pgfplotslegendfromname{resultslegend}};
\end{tikzpicture}}
\caption{\textbf{Validity and FCD on QM9 by number of steps.} Every output of the alignment form is a valid molecule from one step on, and its FCD at sixteen steps ($0.136$) is at the level that DeFoG reaches at 100 steps ($0.144$).}
\label{fig:results}
\end{figure}
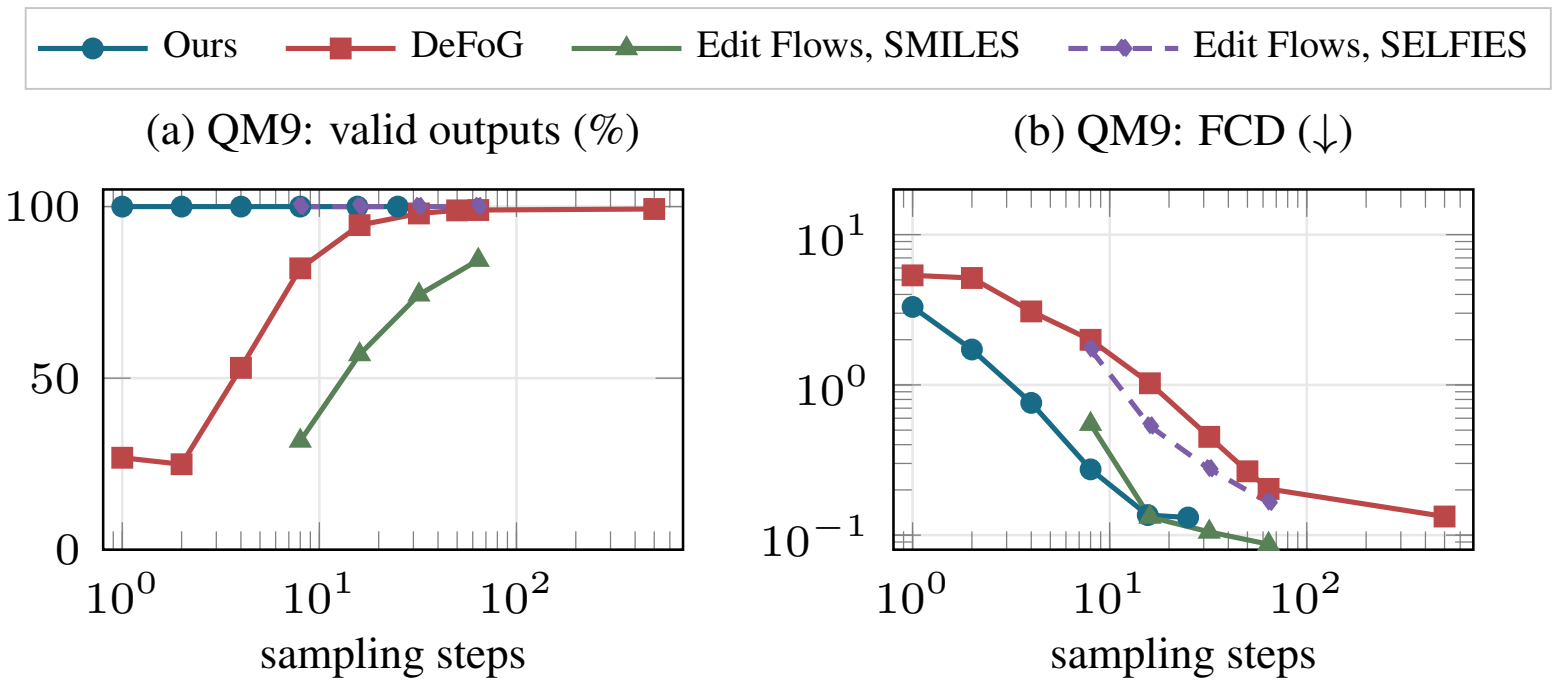

We evaluate two constructions on molecular graphs. The rate form of \cref{sec:ops} grows a molecule from the empty graph by operations that preserve valences. The alignment form of \cref{sec:joint} represents a molecule as a perfect matching of half-edges and edits it by 2-switches. \Cref{fig:results} shows validity and FCD on QM9 by number of steps (values in \cref{tab:qm9}).

\paragraph{Alignment form.} The ground set consists of atom slots with four half-edges each, a pool of hydrogens and a pool of voids: pairs between two slots are bonds, pairs with the hydrogen pool are hydrogens, and the number of pairs with the void pool determines the element of a slot or its absence. Inserting or deleting an atom, changing an element and changing a bond are then all 2-switches on one matching.

\paragraph{Decoding.}
The decoder returns the most likely complete valid state under the per-site predictions: one value for every pending site (the bond order of a pair of slots, the hydrogens and the voids of a slot), with the half-edges of every slot accounted for and the applied sites kept. This is an integer programme; Gumbel noise added to the log-probabilities turns its solution into an approximate sample (perturb-and-MAP). Connectivity is imposed by cut constraints that are added when a solution has several components: every component must have a bond that leaves it. The decoder solves its integer programme by an exact branch and bound. %

\paragraph{Rate form.}
\rev{The flow of Theorem~\ref{thm:shortest} also generates molecules directly, in the formulation of Edit Flows. The network predicts one rate per operation, and the sampler takes Euler steps without a decoder or atom slots. The state is a connected molecular graph, and the source is the empty graph. The operations create the first atom, attach a new atom to an existing atom by a bond of order one, two or three, or raise the order of a bond by one, two or three in a single edit. An operation is not available if it would exceed a valence. The distance from the empty graph to a molecule is one plus the number of its bonded pairs of atoms. At each step, the conditional path selects uniformly at random among the operations that lead towards the target molecule, and thereby follows a shortest path. The model is not given the number of atoms.}

\rev{In a sampling step, each available operation is selected independently with a probability given by its predicted rate. The selected operations are applied one at a time in a uniformly random order. An operation is skipped if the operations applied before it have made it unavailable, for example when two new bonds would together exceed the valence of an atom. Every state of the sampler is therefore a valid molecule, and no correction is applied to the output. The skipped fraction of the selected operations is small and decreases with the number of steps: from $1.0\%$ at 64 steps to $0.1\%$ at 500 steps on QM9, and from $1.5\%$ at 50 steps to $0.2\%$ at 500 steps on both MOSES and ZINC250k.}

\paragraph{Unconditional generation.}
Table~\ref{tab:moses} reports the MOSES benchmark \citep{polykovskiy2020moses} with 25,000 molecules; FCD, SNN and Scaf are computed against the scaffold test split, as in the published rows. The model has 16.2M parameters, the size of DeFoG's, and is trained for 800,000 steps at batch 256, fewer than half of the steps of DeFoG. At 50 steps every molecule is valid and the FCD is below every published row; at 100 steps it falls to \pmv{0.88}{0.01} and at 200 steps to \pmv{0.77}{0.00}. The published rows are DiGress \citep{vignac2023digress}, Cometh-PC \citep{siraudin2024cometh} and DeFoG \citep{qin2025defog}.
\begin{table}[!ht]
\caption{MOSES, scaffold test split: validity, novelty and filters (\%), FCD ($\downarrow$), SNN and Scaf ($\uparrow$). Valid$\times$Novel is the product of the two columns, the share of all samples that are valid and novel. Published rows from \citet{qin2025defog}; ours: the alignment form and the rate form, mean over three training seeds (SD $\le0.4$ for novelty and filters, $0.001$ for SNN).}
\label{tab:moses}
\centering\scriptsize\setlength{\tabcolsep}{1pt}
\begin{tabular*}{\columnwidth}{@{\extracolsep{\fill}}lrrrrrrrr@{}}
\toprule
Model & Steps & Valid & Novel & Valid$\times$Novel & Filters & FCD & SNN & Scaf \\
\midrule
DiGress & 500 & 85.7 & \second{95.0} & 81.4 & 97.1 & 1.19 & 0.52 & 14.8 \\
Cometh-PC & 500 & 90.5 & 92.6 & 83.8 & \best{99.1} & 1.27 & 0.54 & \second{16.0} \\
DeFoG & 500 & \second{92.8} & 92.1 & 85.5 & \second{98.9} & 1.95 & 0.55 & 14.4 \\
DeFoG & 50 & 83.9 & \best{96.9} & 81.3 & 96.5 & 1.87 & 0.50 & \best{23.5} \\
\midrule
Ours, alignment & 50 & \best{100} & 94.8 & \best{94.8} & 95.1 & \pmv{1.17}{0.02} & 0.495 & \pmv{13.6}{1.5} \\
Ours, alignment & 100 & \best{100} & 94.1 & \second{94.1} & 96.6 & \pmv{0.88}{0.01} & 0.509 & \pmv{13.4}{1.3} \\
Ours, alignment & 200 & \best{100} & 93.3 & 93.3 & 97.2 & \pmv{0.77}{0.00} & 0.518 & \pmv{12.3}{0.9} \\
Ours, rates & 100 & \best{100} & 86.2 & 86.2 & 97.2 & \pmv{0.81}{0.02} & 0.540 & \pmv{11.2}{1.0} \\
Ours, rates & 200 & \best{100} & 84.4 & 84.4 & 98.0 & \second{\pmv{0.63}{0.01}} & \second{0.552} & \pmv{10.8}{0.6} \\
Ours, rates & 500 & \best{100} & 83.5 & 83.5 & 98.5 & \best{\pmv{0.58}{0.02}} & \best{0.560} & \pmv{10.2}{0.4} \\
\bottomrule
\end{tabular*}
\end{table}

\begin{table}[!ht]
\caption{QM9 (heavy atoms, implicit hydrogens), unconditional generation by number of steps: valid and unique in \%, FCD $\downarrow$ (over valid outputs); 10,000 molecules. $\dagger$: run by us with the same metric code. DeFoG is its released checkpoint in the authors' configuration, mean $\pm$ SD over three sampling seeds, and reproduces its published 50- and 500-step values. Edit Flows is trained on the strings of the same molecules with our parameter budget and an empty source (mean over three training seeds). Ours is given in the alignment form, which generates atoms, elements, bonds and hydrogens, and in the rate form of Table~\ref{tab:qm9var}. Validity follows DeFoG (the largest fragment sanitizes); all of our molecules are also connected. Budgets of 16 and 32 steps use 15.6 and 25.0 steps on average.}
\label{tab:qm9}
\centering\scriptsize
\setlength{\tabcolsep}{3.5pt}
\begin{tabular}{@{}lrccc@{}}
\toprule
Model & Steps & Valid & Unique & FCD \\
\midrule
DeFoG$^\dagger$ \citep{qin2025defog} & 32 & 98.2 & 95.8 & \pmv{0.43}{0.03} \\
DeFoG$^\dagger$ & 50 & 98.9 & 95.9 & \pmv{0.26}{0.00} \\
DeFoG$^\dagger$ & 100 & \second{99.2} & 96.2 & \pmv{0.144}{0.007} \\
DeFoG$^\dagger$ & 500 & 99.1 & 96.2 & \pmv{0.148}{0.007} \\
\midrule
Edit Flows$^\dagger$, SMILES & 32 & 74.3 & \second{98.0} & \pmv{0.105}{0.007} \\
Edit Flows$^\dagger$, SELFIES & 32 & \best{100.0} & 97.6 & \pmv{0.28}{0.02} \\
\midrule
Ours, alignment & 1 & \best{100.0} & \best{99.9} & \pmv{3.30}{0.01} \\
Ours, alignment & 8 & \best{100.0} & 97.4 & \pmv{0.27}{0.01} \\
Ours, alignment & 16 & \best{100.0} & 96.8 & \pmv{0.136}{0.002} \\
Ours, alignment & 32 & \best{100.0} & 96.4 & \pmv{0.131}{0.006} \\
Ours, rates & 64 & \best{100.0} & 97.3 & \pmv{0.098}{0.002} \\
Ours, rates & 100 & \best{100.0} & 96.9 & \second{\pmv{0.086}{0.008}} \\
Ours, rates & 200 & \best{100.0} & 96.9 & \best{\pmv{0.073}{0.001}} \\
\bottomrule
\end{tabular}
\end{table}

Table~\ref{tab:zinc} applies the same construction, with element labels on the atom slots, to ZINC250k under the setting of \citet{jo2022gdss}: 10,000 molecules, validity without correction, NSPDK and FCD against the test set. The model has 6.9M parameters and is trained for 300,000 steps. Every molecule is valid at every number of steps. At 50 steps both forms have a lower NSPDK and FCD than DeFoG at 50 steps and a lower FCD than the diffusion models at 1,000 steps, and the rate form reaches an FCD of $1.02$ at 500 steps.
\begin{table}[h]
\caption{ZINC250k, unconditional generation: validity without correction (\%), NSPDK and FCD ($\downarrow$). Published rows as reported by their authors (DiGress as re-run by \citet{jo2024grum}); ours: the alignment-based and the rate form (Table~\ref{tab:zincvar}), mean $\pm$ SD over three seeds.}
\label{tab:zinc}
\centering\small
\begin{tabular}{@{}lrrrr@{}}
\toprule
Model & Steps & Valid & NSPDK & FCD \\
\midrule
GDSS \citep{jo2022gdss} & 2000 & 97.01 & 0.0190 & 14.66 \\
DiGress \citep{vignac2023digress} & 1000 & 94.99 & 0.0021 & 3.48 \\
GruM \citep{jo2024grum} & 1000 & \second{98.65} & 0.0015 & 2.26 \\
DeFoG \citep{qin2025defog} & 50 & 96.65 & 0.0022 & 2.12 \\
\midrule
Ours, alignment & 50 & \best{100} & \pmv{0.0014}{0.0001} & \pmv{2.07}{0.04} \\
Ours, rates & 50 & \best{100} & \pmv{0.0018}{0.0001} & \pmv{1.30}{0.01} \\
Ours, rates & 100 & \best{100} & \second{\pmv{0.0007}{0.0000}} & \second{\pmv{1.05}{0.01}} \\
Ours, rates & 500 & \best{100} & \best{\pmv{0.0003}{0.0000}} & \best{\pmv{1.02}{0.01}} \\
\bottomrule
\end{tabular}
\end{table}

\paragraph{Comparison with token-level Edit Flows.}
\rev{We compare this flow with token-level Edit Flows on SMILES strings on QM9, MOSES and ZINC250k. Both methods use a large number of sampling steps, so the comparison starts at 50 steps (64 on QM9). We train all models on the same molecules with a batch size of 256 and the same number of training steps for both methods. On QM9, we train for 150,000 steps with 6.9M parameters for our model and 7.4M parameters for Edit Flows. On MOSES, we train for 800,000 steps with 16.2M and 16.9M parameters, respectively. On ZINC250k, we train for 300,000 steps with 7.0M and 7.4M parameters, respectively. We train each model with three seeds. Edit Flows is our implementation, trained with the rate coefficient of \citet{havasi2025editflows}. At 50 steps on MOSES and ZINC250k, some of its Euler probabilities are negative, and we clamp them at zero. Every output of our flow is a valid, connected molecule at every number of steps. The number of network calls per valid molecule is the number of network calls divided by the valid fraction, and FCD is computed on the valid molecules (Table~\ref{tab:qm9var}). On QM9, we also train Edit Flows on SELFIES strings. In this case, every output is valid, and the FCD is between $0.12$ and $0.17$, which is higher than that of Edit Flows on SMILES strings and of our flow at every number of steps.}

On MOSES, the learning rate of Edit Flows is chosen on validation among $10^{-4}$, $3\cdot10^{-4}$ and $10^{-3}$ ($3\cdot10^{-4}$). RDKit parses \pmv{58.4}{0.4}\% of its 25,000 outputs at 50 steps and \pmv{81.2}{0.5}\% at 200. \rev{We also train the same Edit Flows model on SELFIES strings, with the same setting and three seeds. Every output then decodes to a valid molecule. However, the samples are far from the data: at 50 and 500 steps the FCD is \pmv{7.02}{0.05} and \pmv{3.98}{0.13}, and \pmv{68.9}{0.2}\% and \pmv{80.4}{0.7}\% of the molecules pass the filters.}

\begin{table}[!t]
\caption{\rev{Comparison of the rate form on molecular graphs with token-level Edit Flows on strings, on (a) QM9, (b) ZINC250k under the setting of \citet{jo2022gdss} and (c) MOSES against the scaffold test split. Valid is the percentage of valid molecules, measured without correction, Calls is the number of network calls per valid molecule, and a lower FCD is better. We generate 10,000 molecules on QM9 and ZINC250k and 25,000 on MOSES and report the mean and standard deviation over three training seeds. All models are trained by us. Edit Flows uses one network call fewer than its number of steps.}}
\label{tab:qm9var}\label{tab:mosesvar}\label{tab:zincvar}
\centering\scriptsize
\setlength{\tabcolsep}{3pt}
\begin{minipage}[t]{0.5\textwidth}\centering
(a) QM9\\[2pt]
\begin{tabular}{@{}lrccc@{}}
\toprule
Model & Steps & Valid & Calls & FCD \\
\midrule
Edit Flows, SMILES & 64 & \pmv{84.4}{0.3} & \pmv{75}{0} & \best{\pmv{0.087}{0.008}} \\
Edit Flows, SMILES & 100 & \pmv{88.1}{0.5} & \pmv{112}{1} & \best{\pmv{0.081}{0.004}} \\
Edit Flows, SMILES & 200 & \pmv{91.0}{0.6} & \pmv{219}{2} & \pmv{0.087}{0.002} \\
Edit Flows, SMILES & 500 & \pmv{91.4}{0.5} & \pmv{546}{3} & \pmv{0.081}{0.001} \\
\midrule
Edit Flows, SELFIES & 64 & \best{\pmv{100.0}{0.0}} & 63 & \pmv{0.165}{0.011} \\
Edit Flows, SELFIES & 100 & \best{\pmv{100.0}{0.0}} & 99 & \pmv{0.145}{0.009} \\
Edit Flows, SELFIES & 200 & \best{\pmv{100.0}{0.0}} & 199 & \pmv{0.119}{0.007} \\
Edit Flows, SELFIES & 500 & \best{\pmv{100.0}{0.0}} & 499 & \pmv{0.116}{0.006} \\
\midrule
Ours & 64 & \best{\pmv{100.0}{0.0}} & 64 & \pmv{0.098}{0.002} \\
Ours & 100 & \best{\pmv{100.0}{0.0}} & 100 & \pmv{0.086}{0.008} \\
Ours & 200 & \best{\pmv{100.0}{0.0}} & 200 & \best{\pmv{0.073}{0.001}} \\
Ours & 500 & \best{\pmv{100.0}{0.0}} & 500 & \best{\pmv{0.074}{0.001}} \\
\bottomrule
\end{tabular}
\end{minipage}\hfill
\begin{minipage}[t]{0.46\textwidth}\centering
(b) ZINC250k\\[2pt]
\begin{tabular}{@{}lrccc@{}}
\toprule
Model & Steps & Valid & Calls & FCD \\
\midrule
Edit Flows & 50 & \pmv{51.2}{0.1} & \pmv{96}{0} & \pmv{1.40}{0.01} \\
Edit Flows & 100 & \pmv{65.3}{1.0} & \pmv{152}{2} & \pmv{1.32}{0.01} \\
Edit Flows & 200 & \pmv{73.2}{0.9} & \pmv{272}{3} & \pmv{1.28}{0.01} \\
Edit Flows & 500 & \pmv{73.6}{0.8} & \pmv{678}{7} & \pmv{1.30}{0.02} \\
\midrule
Ours & 50 & \pmv{100.0}{0.0} & 50 & \best{\pmv{1.30}{0.01}} \\
Ours & 100 & \pmv{100.0}{0.0} & 100 & \best{\pmv{1.05}{0.01}} \\
Ours & 200 & \pmv{100.0}{0.0} & 200 & \best{\pmv{1.03}{0.01}} \\
Ours & 500 & \pmv{100.0}{0.0} & 500 & \best{\pmv{1.02}{0.01}} \\
\bottomrule
\end{tabular}

\vspace{5pt}
(c) MOSES\\[2pt]
\begin{tabular}{@{}lrccc@{}}
\toprule
Model & Steps & Valid & Calls & FCD \\
\midrule
Edit Flows & 50 & \pmv{58.4}{0.4} & \pmv{84}{1} & \best{\pmv{0.79}{0.01}} \\
Edit Flows & 100 & \pmv{73.1}{0.7} & \pmv{135}{1} & \best{\pmv{0.73}{0.03}} \\
Edit Flows & 200 & \pmv{81.2}{0.5} & \pmv{245}{2} & \pmv{0.67}{0.02} \\
Edit Flows & 500 & \pmv{79.5}{1.1} & \pmv{628}{9} & \pmv{0.69}{0.03} \\
\midrule
Ours & 50 & \pmv{100.0}{0.0} & 50 & \pmv{1.38}{0.02} \\
Ours & 100 & \pmv{100.0}{0.0} & 100 & \pmv{0.81}{0.02} \\
Ours & 200 & \pmv{100.0}{0.0} & 200 & \best{\pmv{0.63}{0.01}} \\
Ours & 500 & \pmv{100.0}{0.0} & 500 & \best{\pmv{0.58}{0.02}} \\
\bottomrule
\end{tabular}
\end{minipage}
\end{table}

\paragraph{Runtime.} For the alignment form, with one H100 and 32 CPU workers, 10,000 molecules take \rev{\pmv{3.1}{0.2}, \pmv{4.9}{0.0} and \pmv{8.2}{0.1}} seconds at 8, 16 and 32 steps (three checkpoints), without model loading and metrics; DeFoG takes \rev{\pmv{16.3}{0.1}, \pmv{31.7}{0.1} and \pmv{62.5}{0.2}} seconds at 50, 100 and 200 steps on the same node (three sampling seeds). \rev{Both networks run in single precision.} At matching FCD (Table~\ref{tab:wall}) our flow is \rev{$6.4$} times faster at sixteen steps than DeFoG at 100, and \rev{$5.3$} times faster at eight steps than DeFoG at 50. \rev{For the rate form, we measure runtime on a single H100 GPU of a node that runs no other job, with 100 sampling steps, both networks in single precision, and three measurements per method. Generating 25,000 samples on MOSES takes \pmv{218}{0} seconds with our flow and \pmv{447}{10} seconds with Edit Flows. Generating 10,000 samples on ZINC250k takes \pmv{76}{0} and \pmv{271}{8} seconds, respectively. The time per valid molecule is 8.7 milliseconds for our flow and 24 milliseconds for Edit Flows on MOSES, and 7.6 and 41 milliseconds, respectively, on ZINC250k.}

\paragraph{Operation set.}
\rev{Table~\ref{tab:qm9ops} compares this operation set with a restricted one, in which a bond is created with order one and raised by one, with no other change. The distance from the empty graph to a molecule is then one plus the sum of its bond orders. The mean number of edits on the training set is 11.92 instead of 10.42 on QM9, and 32.33 instead of 25.88 on ZINC250k. The restricted set has a higher FCD from 50 to 200 steps on QM9 and at every number of steps on ZINC250k, where the difference is largest at 50 steps, $1.59$ against $1.30$.}

\begin{table}[H]
\caption{\rev{Comparison of two operation sets for the rate form on QM9 and ZINC250k with the same network trunk and training budget. The number of edits is the mean distance from the empty graph to the molecules of the training set. For each number of steps, we compute FCD ($\downarrow$) on 10,000 molecules and report the mean and standard deviation over three training seeds. Every output is valid for both operation sets.}}
\label{tab:qm9ops}\label{tab:zincops}
\centering\scriptsize
\setlength{\tabcolsep}{3.5pt}
\begin{tabular}{@{}llcccccc@{}}
\toprule
Dataset & Operations & Edits & 50 & 64 & 100 & 200 & 500 \\
\midrule
QM9 & Bonds of order one, raised by one & 11.92 & \pmv{0.135}{0.007} & \pmv{0.117}{0.000} & \pmv{0.095}{0.003} & \pmv{0.077}{0.004} & \best{\pmv{0.072}{0.002}} \\
 & Bonds of any order in one edit & 10.42 & \best{\pmv{0.117}{0.013}} & \best{\pmv{0.098}{0.002}} & \best{\pmv{0.086}{0.008}} & \best{\pmv{0.073}{0.001}} & \pmv{0.074}{0.001} \\
\midrule
ZINC250k & Bonds of order one, raised by one & 32.33 & \pmv{1.594}{0.040} & \pmv{1.361}{0.008} & \pmv{1.161}{0.008} & \pmv{1.061}{0.014} & \pmv{1.045}{0.005} \\
 & Bonds of any order in one edit & 25.88 & \best{\pmv{1.296}{0.011}} & \best{\pmv{1.184}{0.021}} & \best{\pmv{1.049}{0.011}} & \best{\pmv{1.025}{0.007}} & \best{\pmv{1.024}{0.009}} \\
\bottomrule
\end{tabular}
\end{table}

\paragraph{Decoder.} Token-level flows lose validity as steps decrease: DeFoG falls from $99.1\%$ valid outputs at 500 steps to $82.0\%$ at eight. Table~\ref{tab:wall} asks whether the quality of our flow at few steps is an effect of this decoder, by giving DeFoG a valence-exact final decode: its independent draw from the last-step marginals is replaced by an integer programme of the same kind as ours, with one value per site and bond orders at an atom bounded by the valence of its element. Its validity becomes $100\%$ and its FCD does not improve, so the decoder does not explain the quality of our flow at few steps.
\begin{table}[h]
\caption{QM9: FCD of DeFoG by number of steps, plain and with a valence-exact final decode, and of ours. Mean $\pm$ SD, three seeds.}
\label{tab:wall}
\centering\small
\begin{tabular}{@{}lrrr@{}}
\toprule
 & Steps & FCD & FCD, decoded \\
\midrule
DeFoG & 8 & \pmv{1.921}{0.018} & \pmv{2.097}{0.014} \\
DeFoG & 16 & \pmv{1.013}{0.019} & \pmv{1.031}{0.041} \\
DeFoG & 32 & \pmv{0.425}{0.034} & \pmv{0.434}{0.034} \\
DeFoG & 50 & \pmv{0.257}{0.002} & \pmv{0.261}{0.002} \\
DeFoG & 100 & \pmv{0.144}{0.007} & \pmv{0.146}{0.009} \\
\midrule
Ours & 8 & \pmv{0.274}{0.014} & \\
Ours & 16 & \pmv{0.136}{0.002} & \\
Ours & 32 & \pmv{0.131}{0.006} & \\
\bottomrule
\end{tabular}
\end{table}

\paragraph{Applied flags and state.} Table~\ref{tab:molabl} changes one component of the fixed-formula model at a time, with the same architecture, 150,000 training steps and metric code. The two masked rows keep the network and the valence-exact decoder and mask whole atom pairs, the sites of token-level graph flows; their states are not molecules. They lose most of the distribution quality, and giving that model the hydrogen count of the formula, which our state carries, recovers a third to a half of it. Removing the applied flags costs a factor of 1.5 to 2.5 from two steps on; decoding every site independently in one step leaves almost no valence-exact molecule: $0.0\%$ of the outputs with FCD $4.20\pm0.07$ when the labels are sampled, and $1.1\%$ with FCD $8.41\pm0.02$ when each site takes its most likely label.

\begin{table}[h]
\caption{QM9, fixed-formula model: FCD ($\downarrow$) by number of steps for one change at a time. Every output of every row is valence-exact. Mean $\pm$ SD over three training seeds.}
\label{tab:molabl}
\centering\scriptsize
\setlength{\tabcolsep}{4pt}
\begin{tabular}{@{}lrrrrr@{}}
\toprule
Change & 1 & 2 & 4 & 8 & 16 \\
\midrule
Ours & \second{\pmv{2.19}{0.01}} & \best{\pmv{0.73}{0.02}} & \best{\pmv{0.33}{0.01}} & \best{\pmv{0.128}{0.004}} & \best{\pmv{0.099}{0.002}} \\
Masked diffusion on atom pairs, hydrogen count given & \pmv{2.36}{0.01} & \pmv{1.50}{0.01} & \pmv{0.90}{0.01} & \pmv{0.51}{0.02} & \pmv{0.32}{0.01} \\
Masked diffusion on atom pairs & \pmv{2.43}{0.01} & \pmv{1.65}{0.01} & \pmv{1.17}{0.01} & \pmv{0.79}{0.03} & \pmv{0.58}{0.01} \\
Without applied flags & \best{\pmv{2.14}{0.02}} & \second{\pmv{1.07}{0.02}} & \second{\pmv{0.61}{0.02}} & \second{\pmv{0.32}{0.01}} & \second{\pmv{0.240}{0.002}} \\
\bottomrule
\end{tabular}
\end{table}

\subsection{Reaction prediction}
A state is a matching of half-edges over the atoms of the reactant mixture, and an edit is one 2-switch, which conserves the atoms and the half-edges of every atom. The reactants are the source of the flow. \Cref{tab:rxn} reports top-1 accuracy on USPTO-MIT in the mixed setting \citep{jin2017wln}.

\begin{table}[H]
\caption{Forward reaction prediction (USPTO-MIT, mixed setting): top-1 exact match (\%). AR sequence models write the product one token per network call. Ours: 22.7M parameters, no pretraining or augmentation, three seeds.}
\label{tab:rxn}
\centering\scriptsize\setlength{\tabcolsep}{1.5pt}
\begin{tabular*}{\columnwidth}{@{\extracolsep{\fill}}llr@{}}
\toprule
Method & Kind & Top-1 \\
\midrule
Molecular Transformer \citep{schwaller2019moltransformer} & AR sequence & 88.6 \\
Graph2SMILES \citep{tu2022graph2smiles} & AR sequence & \best{90.3} \\
\midrule
MEGAN \citep{sacha2021megan} & AR graph edits & 86.3 \\
MAELLE \citep{xuanvu2026maelle} & discrete flow & 87.2 \\
Neural Petri Flow \citep{escrig2026npf} & AR transitions & 87.7 \\
\midrule
Ours, two steps & edit flow & \second{\pmv{88.81}{0.02}} \\
\bottomrule
\end{tabular*}
\end{table}

\label{app:rxn}
\paragraph{Construction.} A slot is a heavy atom of the reactant mixture, reactants and reagents together, in the order of the canonical SMILES without atom maps; the network has no positional input, and atom maps are used only to build the training target. Each slot holds as many half-edges as the largest valence of its element in the training set, paired with other slots (bonds), with a pool of hydrogens or with a pool of voids, as in Appendix~\ref{app:mol}. Elements are never edited, which conserves the atoms; a change of charge or of oxidation state is a 2-switch with the void pool, and the formal charge is read off the state. The sites are the target pairs that are not source pairs, paired so that the number of 2-switches is minimal. This state represents the recorded product of $99.96\%$ of the reactions of every split; the others count as errors. The product may be placed on any slots of the right elements, and the training target is the placement that needs the fewest switches, which leaves $76.4\%$ of the training reactions with a single switch. A membership head reads out which molecules of the final mixture are the product.

\paragraph{Setting.} A graph transformer over slots with pair features (12 layers, width 384, 22.7M parameters, no time input) is trained for 300,000 steps with the objective of Section~\ref{sec:method}. All of the 39,990 final states per seed and all intermediate states are valence-exact. Top-1 is \pmv{91.29}{0.07}\% on the reactions with one switch. On the quarter of the reactions that need several switches, one round, which applies them in parallel, predicts \pmv{78.2}{0.1}\%, and the second raises this to \pmv{80.69}{0.23}\%.

\paragraph{Edit Flows.}
Token-level Edit Flows \citep{havasi2025editflows} is trained on the same pairs as SMILES strings, from the reactants to the products, with a Transformer of the size of ours (22.7M parameters), 300,000 steps at batch 128 and the learning rate chosen on validation among $10^{-4}$, $3\cdot10^{-4}$, $6\cdot10^{-4}$ and $10^{-3}$ ($6\cdot10^{-4}$). On the 40,000 test reactions and three seeds, its best top-1 accuracy over the tested numbers of steps and samplers is \pmv{11.93}{0.14}\%. At 128 Euler steps, \pmv{39.6}{2.0}\% of its outputs are not valid molecules, whereas every state of our flow conserves the atoms and their half-edges.

\subsection{Spanning trees}
\label{app:tree}
\paragraph{Construction.} The benchmark has 200 trees with 64 nodes, split into 128, 32 and 40 \citep{bergmeister2024hspectre}. A state is a spanning tree of the complete graph, the source is a uniformly random spanning tree, and the sites are the target edges that are not source edges. Applying a site inserts its edge and removes, from the cycle that it closes, the source edge of lowest priority that is not a target edge (Proposition~\ref{prop:greedy}); the priorities are a random order of the source edges and are an input of the network. The network predicts for every pair of nodes whether it is a target edge. The decoder draws a spanning tree that contains the applied edges, exactly, from the maximum-entropy law with the predicted edge marginals (Proposition~\ref{prop:maxent}): this law weights a tree by the product of its edge weights, with weights fitted to the marginals by the matrix-tree theorem.

\paragraph{Setting.} A graph transformer with 6 layers and 1.1M parameters is trained for 15,000 steps, and the checkpoint with the lowest validation loss is sampled. The metrics are computed with the code of \citet{qin2025defog} under their setting: five runs of 40 graphs against the 40 test graphs, with the ratio averaged over the degree, spectrum and wavelet statistics. Table~\ref{tab:tree} gives the mean over runs, and its SD over three training seeds. Every intermediate and final state is a tree.
\begin{table}[h]
\caption{Tree benchmark: fraction of valid, unique and novel graphs (V.U.N., \%, $\uparrow$) and average ratio of the graph statistics to those of the training set (Ratio, $\downarrow$). Published rows as listed by \citet{qin2025defog}. Ours: mean $\pm$ SD over three training seeds.}
\label{tab:tree}
\centering\small
\begin{tabular}{@{}lrr@{}}
\toprule
Model & V.U.N. & Ratio \\
\midrule
DiGress \citep{vignac2023digress} & 90.0 & \best{1.6} \\
HSpectre \citep{bergmeister2024hspectre} & \best{100.0} & 4.0 \\
DeFoG, $5\%$ of its steps \citep{qin2025defog} & \pmv{73.5}{9.0} & \pmv{2.5}{1.0} \\
DeFoG \citep{qin2025defog} & \second{\pmv{96.5}{2.6}} & \best{\pmv{1.6}{0.4}} \\
\midrule
Ours, 1 step & \best{\pmv{100.0}{0.0}} & \pmv{2.17}{0.30} \\
Ours, 8 steps & \best{\pmv{100.0}{0.0}} & \second{\pmv{1.66}{0.21}} \\
\bottomrule
\end{tabular}
\end{table}

\paragraph{Rate form.} \rev{We also train the flow of Theorem~\ref{thm:shortest} on the Tree benchmark and compare it with token-level Edit Flows. Our flow starts from the empty graph. An operation creates the first node or attaches a new leaf to an existing node, so every state is a tree. Edit Flows is trained on bracket strings that represent the same trees, with a random choice of root and a random ordering of the children for each training example. Both models have about 1.0M parameters and are trained for 15,000 steps with three seeds, and we draw 1,200 samples for each number of steps. Every output of our flow is a valid tree. The valid fraction of Edit Flows is $35\%$ at 64 steps and $57\%$ at 500 steps (Table~\ref{tab:treevar}).}
\begin{table}[H]
\caption{\rev{Comparison of the rate form with token-level Edit Flows on bracket strings on the Tree benchmark. We report the percentage of valid trees, the number of network calls per valid tree, and the average ratio of the graph statistics to those of the training set ($\downarrow$), which is computed on the valid outputs. We draw 1,200 samples and report the mean and standard deviation over three training seeds.}}
\label{tab:treevar}
\centering\scriptsize
\setlength{\tabcolsep}{3.5pt}
\begin{tabular}{@{}lrccc@{}}
\toprule
Model & Steps & Valid & Calls & Ratio \\
\midrule
Edit Flows & 64 & \pmv{34.7}{1.4} & 184 & \pmv{6.6}{1.1} \\
Edit Flows & 100 & \pmv{43.7}{2.6} & 229 & \pmv{6.8}{1.2} \\
Edit Flows & 500 & \pmv{56.9}{3.5} & 879 & \pmv{6.0}{0.2} \\
\midrule
Ours & 64 & \best{\pmv{100.0}{0.0}} & 64 & \best{\pmv{3.52}{0.63}} \\
Ours & 100 & \best{\pmv{100.0}{0.0}} & 100 & \best{\pmv{3.00}{0.30}} \\
Ours & 500 & \best{\pmv{100.0}{0.0}} & 500 & \best{\pmv{2.71}{0.38}} \\
\bottomrule
\end{tabular}
\end{table}

\subsection{Sudoku}
\label{app:sudoku}
\paragraph{Published setting.} The network is an 8-layer, width-512 transformer (25.65M parameters) trained at batch 256.
Table~\ref{tab:sudoku} gives the comparison in the published setting: 48k training and 2k test puzzles with 40/35/30 givens, all 81 solution cells generated, three training seeds. Columns and boxes are not imposed in this comparison. The network is trained for 100,000 steps with weight decay $0.1$. Each step commits the cells whose confidence exceeds a threshold; the threshold is chosen for each split and number of steps on 2,000 validation puzzles held out from the training set.
\begin{table}[h]
\caption{Sudoku in the published setting: solve rate (\%, $\uparrow$) on the easy, medium and hard splits. Every row prints its number of network evaluations. Bold marks the best and underline the second-best result at each number of steps. Ours: mean $\pm$ SD over three training seeds. A dash marks a value that the publication does not report.}
\label{tab:sudoku}
\centering\scriptsize
\setlength{\tabcolsep}{1.4pt}
\begin{tabular}{@{}lrccc@{}}
\toprule
Model & Steps & Easy & Medium & Hard \\
\midrule
\multicolumn{5}{@{}l}{\textit{Few-step models}}\\
FMLM+ \citep{fmlmplus2026} & 1 & 67.4 & 29.9 & 4.1 \\
aFMLM \citep{afmlm2026} & 1 & \second{81.4} & \second{46.4} & \second{14.4} \\
DBTM \citep{dbtm2026} & 1 & 63.65 & 39.50 & 1.60 \\
DBTM \citep{dbtm2026} & 2 & \second{85.10} & \second{63.45} & 5.55 \\
FMLM+ \citep{fmlmplus2026} & 2 & --- & --- & \second{26.0} \\
FMLM+ \citep{fmlmplus2026} & 4 & 97.9 & 92.0 & 71.2 \\
DBTM \citep{dbtm2026} & 4 & \second{99.5} & \second{97.3} & \second{84.6} \\
DBTM \citep{dbtm2026} & 8 & \second{99.75} & \second{99.15} & \second{95.00} \\
FMLM+ \citep{fmlmplus2026} & 16 & 97.8 & 92.6 & 81.4 \\
DBTM \citep{dbtm2026} & 16 & \second{99.9} & \second{99.4} & \second{97.5} \\
\midrule
\multicolumn{5}{@{}l}{\textit{Ours, assignment within rows}}\\
Ours & 1 & \best{\pmv{96.6}{1.3}} & \best{\pmv{83.2}{2.7}} & \best{\pmv{48.9}{1.8}} \\
Ours & 2 & \best{\pmv{99.6}{0.0}} & \best{\pmv{97.6}{0.2}} & \best{\pmv{84.9}{0.6}} \\
Ours & 4 & \best{\pmv{99.7}{0.0}} & \best{\pmv{99.4}{0.1}} & \best{\pmv{93.9}{0.2}} \\
Ours & 8 & \best{\pmv{99.9}{0.0}} & \best{\pmv{99.5}{0.1}} & \best{\pmv{96.6}{0.2}} \\
Ours & 16 & \best{\pmv{100.0}{0.0}} & \best{\pmv{99.8}{0.1}} & \best{\pmv{98.1}{0.3}} \\
\bottomrule
\end{tabular}
\end{table}

\paragraph{In-place setting.} We keep the givens fixed and generate only the empty cells. The network is trained for 20,000 steps. Each hard puzzle has a unique solution, so the labels have zero total correlation given the puzzle, and the gain comes from imposing the admissibility constraints on imperfect predicted marginals. Starting from a masked diffusion model on the same network, the decoder raises the one-step solve rate from $11.1\%$ to $65.5\%$, and the valid states with their applied flags raise it to $77.1\%$ (\cref{tab:ablation}). The advantage does not depend on the decoder. When both models commit the most confident cells with no row assignment, our flow solves $33.1\%$ of the puzzles in one step and $81.9\%$ in two, compared with $11.1\%$ and $69.3\%$ for masked diffusion. When both sample the cells and their digits at random, it solves $51.2\%$ in sixteen steps, compared with $38.8\%$ for masked diffusion.

Training draws uniformly random valid row arrangements, retaining fixed givens for the in-place task. Each cell is independently flagged with probability $t$ and edited using its target solution. The transformer receives the arrangement, flags, and puzzle context. Per-cell predictions cover the remaining row digits, and cross-entropy is summed over pending cells. At decoding, iterative proportional fitting alternates rows, columns, and $3\times3$ boxes; a row assignment supplies the values to be applied. The normalization uses 30 sweeps at temperature one.

\begin{table}[H]
\caption{In-place hard Sudoku: solve rate (\%, $\uparrow$) by number of steps for our flow and masked diffusion on the same network. The row assignment returns the most likely digits that are distinct within each row; the normalization first rescales the predictions over rows, columns and boxes. Confidence only commits the most confident cells with their most likely digits; sampling draws cells and digits at random. Mean $\pm$ SD over three training seeds.}
\label{tab:ablation}
\centering\small\setlength{\tabcolsep}{4.5pt}
\begin{tabular}{@{}llrrrrr@{}}
\toprule
 Digits of a step & Model & 1 & 2 & 4 & 8 & 16 \\
\midrule
Row assignment with normalization & Ours & \best{\pmv{77.1}{0.9}} & \best{\pmv{93.0}{0.5}} & \best{\pmv{96.6}{0.2}} & \best{\pmv{97.8}{0.0}} & \best{\pmv{98.4}{0.3}} \\
 & Masked diffusion & \pmv{65.5}{1.8} & \pmv{91.5}{0.2} & \pmv{95.5}{0.2} & \pmv{96.9}{0.1} & \pmv{97.8}{0.2} \\
Row assignment & Ours & \best{\pmv{37.2}{2.6}} & \best{\pmv{82.1}{0.6}} & \best{\pmv{93.1}{0.1}} & \best{\pmv{96.8}{0.3}} & \best{\pmv{97.8}{0.3}} \\
 & Masked diffusion & \pmv{24.1}{3.0} & \pmv{74.3}{2.0} & \pmv{89.6}{1.0} & \pmv{94.7}{0.4} & \pmv{96.5}{0.5} \\
Confidence only & Ours & \best{\pmv{33.1}{2.0}} & \best{\pmv{81.9}{0.7}} & \best{\pmv{93.1}{0.2}} & \best{\pmv{96.7}{0.3}} & \best{\pmv{97.8}{0.3}} \\
 & Masked diffusion & \pmv{11.1}{1.6} & \pmv{69.3}{2.9} & \pmv{89.4}{1.1} & \pmv{94.7}{0.6} & \pmv{96.5}{0.5} \\
Sampling & Ours & \best{\pmv{15.7}{1.1}} & \best{\pmv{19.5}{1.1}} & \best{\pmv{30.3}{1.2}} & \best{\pmv{42.4}{1.7}} & \best{\pmv{51.2}{1.9}} \\
 & Masked diffusion & \pmv{4.0}{1.2} & \pmv{8.2}{1.5} & \pmv{17.8}{1.5} & \pmv{29.8}{2.2} & \pmv{38.8}{2.3} \\
\bottomrule
\end{tabular}
\end{table}

\section{Sequence Generation and Token Grouping}
\label{app:strings}
\label{app:single}
This section gives the models and the complete results of \cref{sec:strings} and \cref{sec:single}.

\subsection{Multi-token insertions in Edit Flows}
\paragraph{Pair insertions.} A state is the string formed by the nodes of the target that have been inserted. A node is one token, or the two tokens of a matched pair, which share one activation time, so every state is balanced. The label of a pair is the ordered pair of gaps $(g,h)$ it writes, scored by one attention head $s(g,h)=q(h_g)^{\!\top}k(h_h)/\sqrt{d}$ over the gap representations and, for parentheses, restricted to the gaps that can close: $h$ has the bracket depth of $g$ and precedes the first gap of depth $d(g)-1$. For ring closures, the same gap and every later gap are admissible. The rate factorizes as $\lambda(g,h)=\lambda_0(g)\,\mathrm{softmax}_h\,s(g,h)$, so the normalizing term of the loss is $\sum_g\lambda_0(g)$. The head adds one attention-sized matrix to the network, and across the evaluated lengths and batch sizes a forward and backward pass costs at most $1.084$ times the single-token cost (\cref{tab:cost}).

\paragraph{Fragments and bigrams.} Each dictionary is counted once on the first $200{,}000$ training strings (all $95{,}231$ on QM9) and contains no ring digits. Occurrences may overlap, and a span that separates a matched pair is not counted. The fragment dictionary holds the $32$ most frequent spans of two to four tokens. The random control draws $32$ spans of two to four tokens uniformly from the remaining ones that occur at least $20$ times. The bond dictionary holds the bigrams of a bond symbol and an atom that occur at least $1{,}000$ times, five on QM9 and nine on ZINC250k.

\begin{table}[H]
\caption{\textbf{Cost of the pair heads.} Time of a forward and backward pass with both pair heads divided by the time with the single-token head alone, at sequence length $L$ and batch size $B$ (one H100, median of ten runs). Long states concatenate ZINC250k molecules. Memory ratios are at most $1.08$.}
\label{tab:cost}
\centering\small\setlength{\tabcolsep}{6pt}
\begin{tabular*}{\columnwidth}{@{\extracolsep{\fill}}lrrrrrr@{}}
\toprule
$L$ & 64 & 128 & 256 & 512 & 1024 & 2040 \\
\midrule
$B=8$ & 1.065 & 1.084 & 1.073 & 1.061 & 0.981 & 1.062 \\
$B=32$ & 1.027 & 1.060 & 1.047 & 1.031 & 1.055 & 1.064 \\
\bottomrule
\end{tabular*}
\end{table}

\paragraph{Sampler.} All operation sets are sampled with $K$ calls at the times $t_j=j/K$ and the cubic scheduler of Edit Flows \citep{havasi2025editflows}. In call $j$, an operation with predicted rate $u$ is applied with probability $u\,(\kappa_{t_{j+1}}-\kappa_{t_j})/\kappa'_{t_j}$, clipped at one, which is the Euler step with the increment of the scheduler in place of the step size; at a clamped time $\tau$ the factor $1/\kappa'_{t_j}$ becomes $(1-\kappa_\tau)/\big((1-\kappa_{t_j})\kappa'_\tau\big)$. The last call uses the increment $1-\kappa_{t_{K-1}}$. The insertions at one gap are drawn from one categorical distribution, whose weights are renormalized when they sum to more than one, and the pair operations are drawn independently. A pair insertion and a fragment insertion selected at the same gap are both applied. The times passed to the network are clamped to $[10^{-4},0.9899]$. All insertions of one call refer to the gaps of the string before the call. If the insertions of a call would exceed the maximum length, the call leaves the string unchanged.

\paragraph{Training targets.} A target string is segmented greedily from left to right with the longest match, where fragments take precedence over pairs and pairs over single tokens. The tokens of one fragment share one activation time, as do the two symbols of a pair. Training draws $t\sim U[0,0.99)$ with the scheduler $\kappa_t=2t-1.5t^2+0.5t^3$.

\paragraph{Models and optimization.} QM9 and ZINC250k use a Transformer with six layers of width $256$ ($7.4$M parameters, $150{,}000$ and $300{,}000$ steps), and MOSES uses eight layers of width $336$ ($16.9$M parameters, $800{,}000$ steps). The largest operation set adds at most $75{,}000$ parameters on QM9 and ZINC250k and $98{,}000$ on MOSES to the single-token model. All models are trained with AdamW ($\beta=(0.9,0.98)$, weight decay $0.01$), batch size $256$, learning rate $3\times10^{-4}$ with $2{,}000$ steps of linear warmup and cosine decay to $10\%$, and gradient clipping at $1$, and are evaluated with the exponential moving average of the weights. We generate $10{,}000$ strings per budget and seed on QM9 and ZINC250k and $25{,}000$ on MOSES. A string is valid if RDKit parses it, which includes sanitization; on QM9 the largest fragment of a parsed string is kept. Invalid and empty outputs count in the denominator.

\paragraph{Distribution quality.} \Cref{tab:fcdmatched} reports the FCD, computed on all valid molecules of each model as in the standard benchmarks. On ZINC250k at $K=8$, the pair edits lower the FCD from $15.76$ to $6.72$ and fragments lower it further to $4.49$. On MOSES at $K=8$, the pair edits lower it from $13.14$ to $8.13$. On QM9 at $K=8$, the full operation set is level with single tokens ($0.410$ versus $0.401$), the pair operations alone give $0.496$, and fragments without the pair operations give the lowest value, $0.273$.

\begin{table}[!ht]
\caption{FCD ($\downarrow$) of the operation sets of \cref{tab:ladder} on the valid molecules of $10{,}000$ samples ($25{,}000$ on MOSES); one seed, first-order Euler sampler of Edit Flows with $K-1$ network calls.}
\label{tab:fcdmatched}
\centering\scriptsize\setlength{\tabcolsep}{3pt}
\begin{tabular}{@{}llrrrrr@{}}
\toprule
Dataset & Operation set & $K=8$ & $32$ & $100$ & $500$ \\
\midrule
QM9 & single tokens & 0.401 & 0.097 & 0.084 & 0.079 \\
 & + both pairs & 0.496 & 0.118 & \best{0.070} & \best{0.071} \\
 & + both, fragments & 0.410 & 0.096 & 0.086 & \best{0.071} \\
 & fragments only & \best{0.273} & \best{0.080} & \best{0.070} & 0.082 \\
\midrule
ZINC250k & single tokens & 15.76 & 1.53 & 1.29 & 1.31 \\
 & + both pairs & 6.72 & 1.49 & 1.20 & \best{1.17} \\
 & + both, fragments & \best{4.49} & \best{1.37} & \best{1.18} & \best{1.17} \\
\midrule
MOSES & single tokens & 13.14 & \best{0.94} & 0.72 & 0.94 \\
 & + both pairs & \best{8.13} & 1.30 & \best{0.69} & \best{0.73} \\
\bottomrule
\end{tabular}
\end{table}

\subsection{Joint prediction in masked diffusion}
The masked model of \cref{tab:dropin} pads every QM9 string to $48$ positions and predicts the padding symbol. All variants add a learned absolute position embedding to the backbone, and the sampler never writes the three reserved symbols. Every variant has the same $7.7$M parameters and contains both heads. The joint head concatenates the two representations of a pair and maps them by one linear layer to the $25^2=625$ ordered pairs of tokens. With a shared activation time, the second position of a pair copies the uniform draw of the first before it is compared with $\kappa_t$. The independent control uses the weights trained with shared activation, computes the two marginals of the joint prediction and draws the two tokens independently from them. Distant pairs join the positions $16b+i$ and $16b+i+8$ for $i=0,\dots,7$ and $b=0,1,2$. All variants are trained for $150{,}000$ steps with batch size $256$ and learning rate $3\times10^{-4}$. The sampler reveals each pending site with probability $(\kappa_{t_{j+1}}-\kappa_{t_j})/(1-\kappa_{t_j})$, reveals all remaining sites at the last call, and uses the scheduler above. We generate $10{,}000$ strings per budget for each of three training seeds. FCD is computed for each seed on its valid outputs against the $12{,}984$ test strings of QM9. At $K=8$, the FCD is \pmv{0.47}{0.02} for single positions, \pmv{0.28}{0.04} for adjacent pairs with a joint label, \pmv{0.27}{0.03} with shared activation, \pmv{1.01}{0.10} when the two tokens are drawn independently, and \pmv{0.36}{0.02} for distant pairs.

\subsection{Unconstrained Markov chain}
The data are sequences over three symbols of length $2+\mathrm{Binomial}(4,\tfrac12)$, drawn from a fixed first-order Markov chain with initial distribution $(0.61019,0.14180,0.24801)$ and transition matrix
\[
 \begin{pmatrix}0.82843&0.15443&0.01714\\0.00864&0.00213&0.98923\\0.63109&0.33358&0.03533\end{pmatrix}.
\]
We draw $50{,}000$ training strings and $50{,}000$ test strings once. Every model is a Transformer with four layers of width $192$ and eight heads ($1.86$M parameters), trained for $20{,}000$ steps. Both total variations compare $20{,}000$ generated strings with the empirical distribution of the test strings, and the bigram statistics include the start and the end of a string. The total correlations of \cref{sec:single} are computed by enumeration of all $1{,}089$ strings of length two to six, with every position pending and the absent label at positions beyond the end of the string. Six models share the trunk, training budget, scheduler, loss weight and number of network calls.
\begin{itemize}
\setlength{\itemsep}{1pt}\setlength{\parskip}{0pt}
\item \textbf{Token-level Edit Flows}: one edit inserts one symbol at one gap, the model predicts a rate per (gap, symbol), sampling takes Euler steps from the empty string.
\item \textbf{Masked diffusion}: the state is six positions, pending ones hold a mask, the label of a position is its symbol or \emph{absent}, one call labels many pending positions and their labels are drawn independently.
\item \textbf{Masked diffusion with one more operator}: the same state, the same input, the same number of calls, plus one operator that writes an \emph{adjacent} pair of pending positions with a joint label from a single head. Five overlapping adjacent pairs are offered.
\item \textbf{Three disjoint adjacent pairs} and \textbf{three pairs at distance three}: the same head, the same joint draw, and in both cases a perfect matching of the six positions into three disjoint pairs. Adjacency is the only difference between them.
\item \textbf{Explicit alignment}: the state is the realised partial string plus six slots with their flags, and applying a slot writes its symbol and shifts every later undetermined slot. The label space, the selection schedule and the independent draw are those of masked diffusion.
\end{itemize}
\Cref{tab:singlefull} reports the exact-string total variation of all six models.

\begin{table}[H]
\caption{Exact-string total variation to the source ($\downarrow$) by number of network calls; mean over three training seeds. The floor between a reference draw and the test set is $0.026$. Models as listed above.}
\label{tab:singlefull}
\centering\small\setlength{\tabcolsep}{3pt}
\begin{tabular}{@{}lccccccc@{}}
\toprule
$K$ & 1 & 2 & 4 & 8 & 16 & 32 & 64 \\
\midrule
Edit Flows, token-level & 1.0000 & .7483 & .1071 & .0762 & .0514 & .0401 & .0373 \\
Masked diffusion & .5798 & .3710 & .2061 & .1149 & .0655 & .0455 & .0400 \\
Explicit alignment (ours) & .5692 & .3697 & .2059 & .1133 & .0659 & .0457 & .0388 \\
\quad + a pair operator & \best{.3677} & \best{.1595} & \best{.0703} & \best{.0411} & \best{.0367} & \best{.0359} & .0398 \\
\quad three adjacent pairs & .3698 & .2307 & .1264 & .0742 & .0486 & .0393 & .0389 \\
\quad three distant pairs & .5784 & .3679 & .2076 & .1110 & .0655 & .0460 & .0412 \\
\bottomrule
\end{tabular}
\end{table}

\end{document}